\PassOptionsToPackage{numbers,sort,compress}{natbib}
\documentclass[final,3p]{elsarticle}

\newcommand*{\tightlist}{%
  \setlength{\itemsep}{0pt}%
  \setlength{\parskip}{0pt}%
}

\usepackage[numbers,sort,compress]{natbib}

\usepackage{graphicx}
\usepackage{float}
\usepackage[ruled,vlined]{algorithm2e}
\usepackage{amssymb}
\usepackage{amsthm}
\usepackage{caption}  
\usepackage{subcaption}  
\usepackage{listings}
\usepackage{booktabs}
\usepackage[utf8]{inputenc}
\usepackage[T1]{fontenc}
\usepackage{textgreek}
\usepackage{amsmath, amsfonts}  
\usepackage{times}
\usepackage{rotating}
\usepackage{changes} 
\usepackage{color, soul} 
\sethlcolor{yellow} 

\soulregister\cite7
\soulregister\ref7
\soulregister\citep7
\soulregister\citet7

\usepackage[hypertexnames=false,backref=false]{hyperref}

\usepackage{tikz}
\usetikzlibrary{shapes.geometric, arrows.meta, positioning, fit, calc, backgrounds, shadows}
\usepackage{helvet}

\definecolor{innerFill}{HTML}{F0F9FF}
\definecolor{innerStroke}{HTML}{0C4A6E}
\definecolor{blueNodeFill}{HTML}{0284C7}
\definecolor{outerFill}{HTML}{FFF7ED}
\definecolor{outerStroke}{HTML}{9A3412}
\definecolor{orangeNodeFill}{HTML}{EA580C}
\definecolor{evalBoxFill}{HTML}{FAF5FF}
\definecolor{evalBoxStroke}{HTML}{7E22CE}
\definecolor{stopFill}{HTML}{FEE2E2}
\definecolor{stopStroke}{HTML}{991B1B}

\graphicspath{{./figures/}}
\makeatletter
\def\input@path{{./contents/}}
\makeatletter
\@ifclasswith{elsarticle}{review}{
}{
    \renewcommand{\hl}[1]{#1}
}
\makeatother
\journal{Swarm and Evolutionary Computation}
\begin{document}

\begin{center}
\fbox{\parbox{0.95\textwidth}{
\textbf{Preprint Notice:} This is a preprint of an article published in \textit{Swarm and Evolutionary Computation}. The final authenticated version is available online at: \href{https://doi.org/10.1016/j.swevo.2026.102330}{https://doi.org/10.1016/j.swevo.2026.102330}

\vspace{0.3em}
\textbf{Citation:} A.H. Khatami, ``CMA-MAPPO: Integrating Covariance Matrix Adaptation Evolution Strategy with Multi-Agent Proximal Policy Optimization for enhanced exploration in sparse-reward environments,'' \textit{Swarm and Evolutionary Computation}, vol.\ 102, p.\ 102330, 2026. DOI: \href{https://doi.org/10.1016/j.swevo.2026.102330}{10.1016/j.swevo.2026.102330}
}}
\end{center}

\vspace{1em}

\begin{frontmatter}
\fntext[orcid]{ORCID: \href{https://orcid.org/0009-0006-9045-6635}{0009-0006-9045-6635}}
\title{CMA-MAPPO: Integrating Covariance Matrix Adaptation Evolution Strategy with Multi-Agent Proximal Policy Optimization for Enhanced Exploration in Sparse-Reward Environments}
\author[kn]{A. H. Khatami\corref{cor1}}
\ead{amirkhatami888@gmail.com}
\address[kn]{M.Sc. of Civil Engineering Faculty, 
K. N. Toosi University of Technology, 
470 Mirdamad Ave. West, Tehran, 19697, Tehran, Iran}
\cortext[cor1]{Corresponding author}

\begin{abstract}
    This paper introduces CMA-MAPPO, a novel hybrid multi-agent reinforcement learning framework that 
integrates Proximal Policy Optimization (PPO) with Covariance Matrix Adaptation Evolution Strategy (CMA-ES).
Designed to address the exploration challenges inherent in  sparse reward, dynamic environments, CMA-MAPPO
employs a  dual loop structure comprising an inner PPO loop for stable policy refinement and an outer CMA-ES curriculum 
loop for guided exploration.The PPO loop utilizes a shared neural policy with agent identity embeddings, 
supported by a dual critic architecture (local and  joint state critics), ensuring efficient
 credit assignment through centralized 
training with decentralized execution (CTDE).The outer CMA-ES loop optimizes the initial distribution 
of agent states every K epochs, fostering effective exploration of complex,  non stationary optimization landscapes.
To prevent distribution shift bias, a 70/30 task default to curriculum mix is implemented, with performance evaluated under the
true task distribution.We empirically evaluate CMA-MAPPO across six benchmark problems in  three dimensional with additional 
 higher dimensional evaluations up to $D=100$ (Appendix A)
optimization landscapes, including Deceptive Dynamic Landscape, GMPB Extreme  Multi Agent, and Noisy Schwefel Dynamic.
The results demonstrate CMA-MAPPO's superiority over eight baseline  algorithms Multi Agent Proximal Policy Optimization (MAPPO), Independent Proximal Policy Optimization (IPPO)
, MAPPO with Random Network Distillation (MAPPO-RND), ALP-GMM, GoExplore-Restart, MERL, CMA-ES, and Differential Evolution (DE)—based on comprehensive statistical analyses 
(Friedman test, p < 0.001) and performance comparisons.CMA-MAPPO achieves the best overall ranking (mean rank = 1.000)
and significantly outperforms evolutionary algorithms in multiple benchmarks, establishing 
it as a state of the art solution for  multi agent optimization in complex environments.These findings underscore
CMA-MAPPO's capacity to balance robust exploration with precise local optimization, making it a promising 
approach for dynamic,  multi agent systems in  real world applications.

\end{abstract}

\begin{highlights}
\item
\hl{CMA-MAPPO integrates CMA-ES curriculum with multi-agent PPO.}
\item
\hl{Adaptive initial state curriculum improves sparse reward exploration.}
\item
\hl{Safeguarded evaluation ensures unbiased performance reporting.}
\item
\hl{Proposed hybrid outperforms MAPPO and evolutionary baselines.}


\end{highlights}
\end{frontmatter}

\section{Introduction}\label{introduction}
Recent advancements in  reinforcement learning have made significant
strides in enabling autonomous agents to perform complex tasks across
various domains\cite{ref_01}.However, many  real world problems remain a challenge
due to the  sparse reward nature of the environments, where the feedback
from the environment is infrequent and delayed\cite{ref_02}. In such environments,
traditional  reinforcement learning algorithms often struggle with efficient exploration and
effective coordination among agents\cite{ref_02}. 
These challenges are exacerbated in
 multi agent systems, where multiple agents must collaborate or compete
to achieve individual or collective goals\cite{ref_01}.
To address these challenges, we propose CMA-MAPPO, a novel
hybrid framework that integrates Covariance Matrix Adaptation
Evolution Strategy (CMA-ES)\cite{ref_03}
 with  multi agent Proximal Policy Optimization (MAPPO)\cite{ref_04}. 
This combination leverages the strengths of
CMA-ES for exploration in complex optimization landscapes and
the stability and coordination of MAPPO in  multi agent
settings\cite{ref_05}. The CMA-MAPPO framework consists of two complementary
optimization loops: the inner Proximal Policy Optimization (PPO) loop\cite{ref_06}
for efficient policy
refinement and the outer CMA-ES loop for curriculum driven
exploration. This design enhances exploration and optimizes agent
performance in  sparse reward environments, where traditional reinforcement learning methods
often fail to make meaningful progress\cite{ref_02}.
Our approach addresses several critical issues in  multi agent
reinforcement learning, including  non stationarity,
partial observability, and the credit assignment
problem\cite{ref_07}. 
In contrast to previous methods, CMA-MAPPO explicitly
incorporates curriculum learning\cite{ref_08} via CMA-ES to adapt the
initial distribution of agent states. This ensures that exploration
focuses on  high potential areas of the search space, while PPO's
clipped objective function ensures stable and efficient
exploitation\cite{ref_06}. Additionally, the  selection based agent renewal
mechanism periodically removes the least performing agents, fostering
continued exploration and avoiding premature convergence.
The proposed CMA-MAPPO framework is particularly well suited for
 sparse reward optimization tasks, where exploration bottlenecks
significantly hinder agent learning \cite{ref_02}.
 In these environments, the agent's
ability to explore effectively and adapt to changing conditions is
paramount. By combining the robust policy optimization capabilities of
MAPPO with the global search capabilities of CMA-ES, CMA-MAPPO
significantly enhances both the efficiency of exploration and the
stability of learning, making it a promising solution for solving
complex  multi agent tasks\cite{ref_05}.
We evaluate the performance of CMA-MAPPO through extensive experiments
on six benchmark problems: Deceptive Landscape, GMPB
Extreme Multiagent, Noisy Schwefel Dynamic, Rapid
Peaks, Rotated Rastrigin Extreme, and Shifting Optima
Extreme Multiagent\cite{ref_09}.
 These benchmarks represent diverse challenges,
including deceptive landscapes, rapid environmental changes, and dynamic
agent interactions. We compare CMA-MAPPO against several
state of the art algorithms, including  multi agent Proximal Policy Optimization (MAPPO), Independent Proximal Policy Optimization (IPPO), MAPPO with Random Network Distillation (MAPPO-RND), ALP-GMM,
GoExplore-Restart, MERL, Covariance Matrix Adaptation Evolution Strategy (CMA-ES), and Differential Evolution (DE)\cite{ref_04,ref_10,ref_11,ref_12,ref_03}. Through these comparisons, we
demonstrate the superior performance of CMA-MAPPO in both  single agent
and  multi agent optimization settings.
The main contributions of this paper are as follows:
\begin{itemize}
\item
  \hl{A novel hybrid approach} combining  multi agent Proximal Policy Optimization (MAPPO) with Covariance Matrix Adaptation Evolution Strategy (CMA-ES), enabling
  efficient exploration and stable policy optimization in  sparse reward
  environments.
\item
  \hl{An innovative curriculum learning mechanism} that dynamically
  adapts the initial conditions of agent states, guiding exploration
  toward promising regions of the search space.
\item
  \hl{A selection-based agent renewal} strategy that ensures
  continued exploration by periodically replacing underperforming
  agents, fostering diversity and avoiding convergence to local optima.
\item
  \hl{Extensive empirical evaluation} demonstrating the
  effectiveness of CMA-MAPPO across a range of challenging benchmark
  problems, outperforming traditional RL methods and evolutionary
  algorithms.
\end{itemize}
This research fills an important gap in the field of  multi agent
reinforcement learning by combining evolutionary algorithms
with policy gradient methods in a unified framework that
addresses the exploration-exploitation dilemma in complex, dynamic
environments. The proposed CMA-MAPPO framework offers significant
theoretical insights into the integration of evolutionary strategies
with reinforcement learning and provides practical solutions for  real world applications in
areas such as robotics, autonomous systems, and  multi agent coordination
tasks.

\section{ Background and
Preliminaries}\label{background-and-preliminaries}
This section provides the foundational concepts essential for
understanding the proposed CMA-MAPPO framework. We review the
formulation of  multi agent reinforcement learning, the  Proximal
Policy Optimization algorithm, its extension to multi-agent
settings  (Multi Agent Proximal Policy Optimization), the CMA-ES, and key challenges in exploration within reinforcement
learning environments.
\subsection{Multi-Agent Reinforcement Learning
Formulation}\label{multi-agent-reinforcement-learning-formulation}
 Multi agent reinforcement learning (MARL) extends  single agent
reinforcement learning to scenarios involving multiple interacting
agents. In cooperative  multi agent systems, agents must coordinate their
actions to achieve shared or individual objectives\cite{ref_01}. The problem is often
modeled as a Decentralized Partially Observable Markov Decision
Process (Dec-POMDP), where each agent is assumed to have limited
visibility of the global state and must make decisions based on its own
observations\cite{ref_14}.
A Dec-POMDP is formally defined as a tuple $\langle \mathcal{D},
\mathcal{S}, \mathcal{A}, T, R, \mathcal{O}, Z, h, b_0 \rangle$, where
$\mathcal{D} = \{1, 2, \ldots, N\}$ denotes the set of $N$ agents,
$\mathcal{S}$ is the finite set of global states, $\mathcal{A} =
\times_{i \in \mathcal{D}} \mathcal{A}_i$ is the joint action space,
$T$ is the transition function, and $R$ is the shared reward function.
Each agent $i$ has an observation space $\mathcal{O}_i$, and the system
operates over a finite time horizon $h$\cite{ref_14}. The key challenge in Dec-POMDPs
arises from partial observability and  non stationarity due to concurrent
learning and actions by other agents\cite{ref_01}.
In cooperative settings, the objective is to maximize the expected
cumulative discounted reward:
\begin{equation}
J(\boldsymbol{\pi}) = \mathbb{E}_{\tau \sim \boldsymbol{\pi}}
\left[ \sum_{t=0}^{h} \gamma^t R(s_t, \mathbf{a}_t) \right]
\end{equation}
where $\boldsymbol{\pi} = \{\pi_1, \dots, \pi_N\}$ is the joint
policy, and $\gamma \in [0, 1)$ is the discount factor\cite{ref_01}.
The Centralized Training with Decentralized Execution (CTDE) paradigm 
addresses the challenges of Dec-POMDPs\cite{ref_01}. Under CTDE, agents have access 
to global state information during training but act based solely on local 
observations during execution, which enables effective coordination during 
learning and decentralized  decision making during deployment \cite{ref_01}.

\subsection{Proximal Policy Optimization (PPO)}\label{proximal-policy-optimization-ppo}
Proximal Policy Optimization (PPO) is a policy gradient method that strikes a balance 
between simplicity, sample efficiency, and stability, making it a popular choice for 
reinforcement learning tasks\cite{ref_06}. 
PPO optimizes a stochastic policy $\pi_\theta(a | s)$ parameterized 
by $\theta$ to maximize the expected return:
\begin{equation}
J(\theta) = \mathbb{E}_{\tau \sim \pi_\theta} \left[ \sum_{t=0}^{T} \gamma^t R(s_t, a_t) \right]
\end{equation}
The key innovation of PPO lies in the clipped surrogate
objective function, which constrains the magnitude of policy updates to
avoid overly large, destabilizing changes\cite{ref_06}:
\begin{equation}
L^{CLIP}(\theta) = \mathbb{E}_t
\left[ \min\left( r_t(\theta) \hat{A}_t, \text{clip}(r_t(\theta), 1-\epsilon, 1+\epsilon) \hat{A}_t \right) \right]
\end{equation}
where $r_t(\theta) =
\frac{\pi_{\theta}(a_t|s_t)}{\pi_{\theta_{\text{old}}}(a_t|s_t)}$ is the
probability ratio, and $\hat{A}_t$ is the advantage estimate. The
clipping mechanism ensures that the policy update remains within a
``trust region'' around the current policy, which prevents catastrophic
performance drops.
The Generalized Advantage Estimation (GAE) method is used to
compute the advantage function $\hat{A}_t$ with a bias variance
 trade off\cite{ref_15}, and the full PPO objective incorporates an entropy
regularization term to encourage exploration. PPO's robust performance
across diverse domains is attributed to these features, making it a
central component of the proposed CMA-MAPPO framework\cite{ref_02}.

\subsection{Multi-Agent Proximal Policy Optimization
(MAPPO)}\label{multi-agent-proximal-policy-optimization-mappo}
 Mult Agent Proximal Policy Optimization (MAPPO) extends PPO to
 Mult Agent settings by leveraging the CTDE paradigm for cooperative
tasks. In MAPPO, each agent maintains its own policy while sharing a
common value function. The actor network for each agent
$\pi_{\theta_i}(a_{t,i} | o_{t,i})$ maps from
local observations $o_{t,i}$ to actions $a_{t,i}$, and the critic
network, typically centralized, provides a joint value function
$V_{\phi}(\mathbf{s}_t)$ that estimates the expected return from the
global state $\mathbf{s}_t$\cite{ref_04}. The objective for each agent is formulated
as:
\begin{equation} L^{MAPPO}(\theta_i) = \mathbb{E}_t
\left[ \min\left(r_{t,i}(\theta_i) \hat{A}_t, \text{clip}(r_{t,i}(\theta_i), 1-\epsilon, 1+\epsilon) \hat{A}_t \right) \right]
\end{equation}
The advantage is computed using the centralized critic, which helps
mitigate the  non stationarity issues in  multi agent settings\cite{ref_01}.
MAPPO utilizes parameter sharing to reduce the number of
parameters that need to be learned, improving sample efficiency\cite{ref_16}. In
homogeneous environments,  agent identity embeddings can be added to
enable specialization while maintaining parameter sharing \cite{ref_17}. However,
despite its advantages, MAPPO faces challenges in  sparse reward
environments where exploration becomes more critical. These challenges
motivate the integration of exploration mechanisms, such as those
provided by evolutionary algorithms like CMA-ES \cite{ref_18}.

\subsection{Covariance Matrix Adaptation Evolution Strategy
(CMA-ES)}\label{covariance-matrix-adaptation-evolution-strategy-cma-es}
CMA-ES is a derivative free optimization algorithm designed for
continuous,  non linear, and  non convex optimization problems\cite{ref_19}. It is
particularly effective for optimizing black box functions where
gradients are unavailable or unreliable. The algorithm iteratively
updates the distribution of candidate solutions based on the covariance
matrix $\mathbf{C}$, mean vector $\mathbf{m}$, and step size $\sigma$,
which adaptively change based on the fitness landscape.
At each generation $g$, a population of candidate solutions is sampled
from a multivariate normal distribution
$\mathcal{N}(\mathbf{m}^{(g)}, \sigma^{(g)})$, and the best
solutions are selected for the next generation\cite{ref_03}. The covariance matrix
$\mathbf{C}^{(g+1)}$ is updated using information from the selected
solutions, allowing the algorithm to adapt to the underlying landscape.
This capability of CMA-ES to adapt the search distribution to the
landscape makes it ideal for exploring complex, multi-modal spaces where
traditional  gradient based methods may fail\cite{ref_03}.

\subsection{Exploration in Reinforcement
Learning}\label{exploration-in-reinforcement-learning}
Exploration is a fundamental challenge in reinforcement learning,
especially in  sparse reward environments where feedback is infrequent or
delayed. Efficient exploration is necessary for agents to discover
 high reward policies, but it must be balanced with exploitation to
maximize long term rewards\cite{ref_02}. In  sparse reward environments, exploration
techniques like intrinsic motivation, random network
distillation (RND), and curiosity driven exploration help
agents discover novel states by augmenting the extrinsic reward signal \cite{ref_10}.
In  multi agent settings, exploration is compounded by  non stationarity
and coordination requirements. Each agent must explore not only its
individual action space but also the joint action space, which can be
large and complex. Traditional methods like Hindsight Experience
Replay (HER) or goal conditioned methods have been used to
encourage exploration across diverse regions of the state space \cite{ref_20}.
Curriculum learning has emerged as a powerful strategy to guide
exploration by gradually increasing the difficulty of tasks\cite{ref_08}. In this
context, CMA-ES has been successfully integrated with
reinforcement learning to optimize the distribution of initial states,
allowing for effective exploration in complex landscapes\cite{ref_21}. This approach
is particularly effective in  sparse reward optimization tasks
where the initial state distribution significantly impacts exploration
and learning performance.
By combining MAPPO's strengths in  multi agent coordination with CMA-ES's
powerful exploration capabilities, the proposed CMA-MAPPO framework aims
to enhance the ability of agents to explore  sparse reward environments
efficiently, particularly in  multi agent settings where coordination and
credit assignment are critical\cite{ref_18}.

\section{Related Work}\label{related-work}
In this section, we review foundational and recent advancements in
  multi agent reinforcement learning algorithms, exploration
strategies, and hybrid approaches that integrate evolutionary methods
with reinforcement learning. These components are critical for
contextualizing the proposed CMA-MAPPO framework, which combines the
advantages of CMA-ES
for curriculum based exploration with the  Multi Agent Proximal Policy
Optimization architecture to address the challenges of
 sparse reward environments.

\subsection{Multi-Agent Reinforcement Learning
Algorithms}\label{multi-agent-reinforcement-learning-algorithms}
 Multi agent reinforcement learning extends traditional
 single agent  reinforcement learning to scenarios involving multiple autonomous agents
interacting within a shared environment. 
The challenges of  multi agent reinforcement learning include
 non stationarity, partial observability, and complex credit assignment,
which are exacerbated when agents must coordinate their actions to
achieve common goals\cite{ref_01}. 
Early approaches to  multi agent reinforcement learning relied on independent
learning methods such as Independent Q-Learning\cite{ref_22}, where each agent
treats others as part of the environment. However, this approach suffers
from instability and convergence issues due to the  non stationary
dynamics introduced by the simultaneous policy updates of multiple
agents.
To address these challenges, value based methods were developed,
including the use of value decomposition techniques like Value
Decomposition Networks and QMIX\cite{ref_23,ref_24}. These methods decompose
the joint action value function into individual agent contributions,
facilitating coordination in cooperative tasks. However, these
approaches are limited by their inability to model  non linear
interactions between agents in more complex scenarios.  Actor critic
methods, particularly the  Multi Agent Deep Deterministic Policy Gradient
and  Multi Agent Proximal Policy Optimization, offer a promising alternative\cite{ref_25,ref_04}. The  Multi Agent Deep Deterministic Policy Gradient extends the
Deep Deterministic Policy Gradient to  multi agent settings by
employing a centralized critic that observes global information during
training, while the agents follow decentralized policies during
execution.
In recent years,  Multi Agent Proximal Policy Optimization has emerged as a powerful variant of  Proximal
Policy Optimization for  multi agent settings.  Multi Agent Proximal Policy Optimization leverages
shared parameters for agents and uses a centralized critic for more
stable learning in cooperative settings. The method has shown strong
empirical performance, particularly in environments with sparse rewards,
by reducing variance and improving coordination among agents\cite{ref_04}.

\subsection{Centralized Training with Decentralized Execution
(CTDE)}\label{centralized-training-with-decentralized-execution-ctde}
 Centralized Training with Decentralized Execution is a prevalent
paradigm in  multi agent reinforcement learning, designed to handle the  non stationarity inherent in
 multi agent systems\cite{ref_01}. This approach enables centralized critics to access global
information during training, which facilitates the stabilization of
policy updates, while agents execute their policies based only on local
observations during deployment. This decoupling of training
and execution ensures that agents can scale to large environments while
maintaining the benefits of global coordination during learning.
The  centralized training with decentralized execution framework has been widely adopted in several successful  multi agent reinforcement learning
algorithms, such as QMIX and VDN\cite{ref_23,ref_24}. These methods factorize the joint
 action value function into individual agent contributions, thereby
improving scalability and addressing the credit assignment
problem. However, while this framework improves coordination and
sample efficiency, it is not without challenges. A critical issue is the
potential overfitting of the centralized critic to the training
distribution, which can lead to biases and poor generalization during
execution. To mitigate these issues, recent work has proposed
methods such as Centralized Advising and Decentralized Pruning (CADP) to
enhance the coordination of heterogeneous agents\cite{ref_26}.

\subsection{Parameter Sharing in
 Multi Agent Reinforcement Learning}\label{parameter-sharing-in-marl}
Parameter sharing has emerged as a key technique for improving the
scalability and efficiency of  multi agent reinforcement learning algorithms. By allowing multiple
agents to share a common neural network or policy parameters, parameter
sharing reduces the number of trainable parameters and accelerates the
learning process. This approach is particularly effective in
homogeneous environments where agents have similar roles and
observations.
However, in heterogeneous environments, where agents may have distinct
roles or sensory capabilities, indiscriminate parameter sharing can lead
to homogenized behaviors, reducing the expressiveness of policies and
hindering task performance\cite{ref_27}. To address this limitation, several
adaptive parameter sharing methods have been proposed. Dynamic Parameter
Sharing (DyPS) adjusts the sharing strategy during training, allowing
agents to learn specialized roles based on their behavior and
\cite{ref_28}. Additionally, agent specific
embeddings, such as identity vectors, have been introduced to enable
agents to specialize within a shared policy architecture, as seen in
 Multi Agent Proximal Policy Optimization(MAPPO)\cite{ref_04}.
Selective sharing methods, such as Agent Driven Modular Networks (ADMN),
enable more efficient parameter allocation by dynamically adjusting the
sharing strategy based on the agents' roles and task requirements\cite{ref_29}. These
methods improve performance in  large scale systems with heterogeneous
agents while retaining the benefits of parameter sharing.

\subsection{Exploration Strategies in  Multi-Agent Reinforcement Learning} \label{exploration-strategies-in-marl}
Effective exploration is one of the most challenging aspects of  multi-agent reinforcement learning(MARL),
particularly in  sparse reward environments where informative feedback is
rare\cite{ref_01}. Traditional exploration strategies, such as epsilon-greedy and
Boltzmann exploration, rely on random actions, which are inefficient in
large state spaces\cite{ref_02}. More sophisticated exploration strategies, such as
curiosity driven exploration, have been developed to address these
inefficiencies\cite{ref_30}.
Random Network Distillation (RND) is one such method that incentivizes
agents to explore novel states by augmenting the environment's reward
with intrinsic rewards based on the prediction error of a randomly
initialized neural network\cite{ref_10}. This technique has shown promise in
hard exploration tasks like Montezuma's Revenge. However, in
 multi agent systems, curiosity driven exploration faces challenges due
to the increased complexity of the joint state action space and the need
for coordinated exploration across agents.
Curriculum learning offers an alternative strategy by introducing tasks
in a staged manner, starting with easier tasks and gradually increasing
difficulty\cite{ref_08}. ALP-GMM (Absolute Learning Progress with Gaussian Mixture
Models) is a notable curriculum learning approach that adapts the
distribution of tasks based on the agents' learning progress, enabling
more focused exploration\cite{ref_11}. This method has been successfully
applied in continuous control tasks but requires careful hyperparameter
tuning to avoid inefficiencies in exploration. Hybrid approaches
that combine curriculum learning with curiosity driven exploration hold
promise for addressing the complementary limitations of both
strategies\cite{ref_31}.

\subsection{ Deep Reinforcement Learning and PPO in Scheduling and Industrial Processes}\label{sec:drl_scheduling}
 Deep reinforcement learning has recently been adopted for a range of complex production 
scheduling and industrial process optimization problems. For parallel machine scheduling, 
Li et al.\ propose a two stage  RNN based DRL framework that models the parallel machine scheduling 
problem with due dates and family setups as a Markov decision process, and trains an RNN agent to 
directly select the next job based on a variable length state representation~\cite{ref_60}. 
A follow up  transformer based DRL approach improves generalization and scalability in dynamic parallel 
machine scheduling with family setups by using attention mechanisms over jobs and machines~\cite{ref_61}. 
Nam et al.\ introduce a  simulation based DRL method for  multi objective identical parallel machine 
scheduling, coupling a deep RL agent with discrete event simulation to jointly optimize tardiness and 
energy related objectives~\cite{ref_62}. These works demonstrate that DRL can handle rich constraints, 
dynamic job arrivals, and  multi objective  trade offs in realistic shop floor environments.

 Building on this line of research, Zhang et al.\ develop a revised deep reinforcement 
learning algorithm for the parallel machine scheduling problem under  multi scenario due date constraints~\cite{ref_57}. 
This work addresses a critical challenge in storage chip manufacturing where scheduling must handle both 
strong and weak due date scenarios, representing different levels of deadline strictness. The authors 
propose an enhanced deep Q-network (DQN) formulation that adapts to  multi scenario constraints by 
incorporating scenario specific reward shaping and state representations. The revised algorithm 
demonstrates superior performance in handling dynamic job arrivals and varying due-date requirements, 
achieving significant improvements in makespan and tardiness metrics compared to traditional scheduling 
heuristics. The work highlights the importance of adaptive reward design in DRL for manufacturing 
scheduling, where different operational scenarios require different optimization priorities.

 In a closely related study focusing on sustainable manufacturing, Zhang et al.\ design a 
hybrid framework that combines Proximal Policy Optimization (PPO) with a population based variable 
neighborhood search (PVNS) algorithm to coordinate photo-etching and acid-etching processes in 
sustainable storage chip manufacturing~\cite{ref_58}. This work addresses the bi-level optimization 
challenge of jointly optimizing production efficiency and environmental performance in  multi stage
manufacturing processes. The PPO component learns  high level coordination policies for process 
scheduling and resource allocation, while the PVNS component performs  low level local search to refine 
process parameters. The hybrid PPO-PVNS framework significantly improves solution quality and 
generalization over pure metaheuristics, demonstrating the effectiveness of combining policy gradient 
methods with evolutionary search for complex industrial optimization. The work showcases how PPO's 
stability and sample efficiency can be leveraged in manufacturing contexts where process parameters 
must be optimized under environmental constraints, providing a practical example of RL-optimization 
hybridization in sustainable production systems.

 Recent work by Chen et al.\ further extends the integration of evolutionary strategies 
with reinforcement learning for  multi objective dynamic parallel machine scheduling~\cite{ref_59}. 
Their evolution strategies based reinforcement learning (ESRL) algorithm addresses the challenge of 
simultaneously optimizing makespan, total tardiness, and energy consumption under dynamic and uncertain 
environments. The algorithm leverages the exploration capabilities of evolution strategies to evolve 
effective policies for reinforcement learning in dynamic scheduling, while employing a multi-agent 
system with independent interaction and centralized training to generate scheduling policies 
simultaneously. The work demonstrates that hybrid evolutionary-RL approaches can effectively handle 
 multi objective  trade offs in manufacturing scheduling, achieving significant improvements over 
state of the art evolutionary algorithms and priority dispatching rules. This research reinforces 
the value of combining evolutionary exploration with policy gradient learning for complex industrial 
optimization problems.

 More broadly, PPO and other DRL methods have been leveraged in advanced manufacturing and 
communications applications.  DRL based PPO has been applied to UAV aerial base station trajectory 
planning, where the algorithm learns optimal flight paths to maximize coverage while minimizing 
energy consumption~\cite{ref_54}. In process control, PPO and SAC-based controllers have been 
developed for injection molding process parameter optimization, learning to adjust temperature, 
pressure, and timing parameters to optimize product quality~\cite{ref_55}.  DRL based resource 
management in RIS-aided NOMA systems demonstrates how PPO can optimize communication resource 
allocation in complex networked environments~\cite{ref_56}. These application oriented studies 
confirm that DRL and PPO are competitive tools for  high dimensional, stochastic decision making in 
industrial and networked systems, where traditional optimization methods struggle with uncertainty, 
 non stationarity, and complex constraints.

 While these works focus on highly structured scheduling or process control problems with 
discrete or  low dimensional action spaces and typically single agent formulations, CMA-MAPPO addresses 
a complementary class of tasks. In our setting, multiple homogeneous agents cooperate to optimize 
continuous decision variables in  non stationary, deceptive fitness landscapes, and PPO (in MAPPO form) 
is combined with an evolutionary curriculum over initial states. Thus, whereas the above DRL and PPO 
frameworks learn dispatching rules or process parameters for specific manufacturing flows, CMA-MAPPO 
targets generic continuous  multi agent optimization under sparse rewards, and uses CMA-ES to shape the 
initial state distribution rather than to refine individual scheduling or control solutions.

\subsection{Hybrid Evolutionary-RL Methods}\label{hybrid-evolutionary-rl-methods}
The integration of evolutionary algorithms with  reinforcement
learning has gained significant attention due to the complementary
strengths of these two paradigms\cite{ref_18}. Evolutionary algorithms excel at global exploration,
handling  non differentiable reward functions and maintaining population
diversity, while  reinforcement learning offers sample efficient local optimization through
 gradient based updates. Hybrid approaches that combine evolutionary algorithms 
with  reinforcement learning have
shown promising results in improving exploration efficiency and solving
complex optimization problems\cite{ref_32}.

 Recent work has also applied evolution  strategies based reinforcement learning directly 
to production scheduling. Chen et al.\ propose an evolution  strategies-based reinforcement learning 
algorithm for  multi objective dynamic parallel machine scheduling, where an ES component explores the 
solution space while the RL component learns to balance makespan, energy consumption, and other 
competing objectives in uncertain manufacturing environments~\cite{ref_59}. This reinforces the view 
that evolutionary search and reinforcement learning are complementary for handling dynamic, 
 multi objective industrial optimization problems.

CMA-ES is one of the
most successful evolutionary algorithms, known for its ability to adapt the covariance
matrix of a search distribution to efficiently explore the parameter
space. Recent work has focused on integrating CMA-ES with  reinforcement learning to
enhance exploration in challenging environments. This hybrid approach
typically uses CMA-ES for global exploration and  reinforcement learning for local
refinement.
a However, most existing hybrids either use CMA-ES (or related ES
variants) to evolve policy parameters with occasional  gradient based
refinement, or import CMA-style covariance adaptation directly into
the PPO policy update, rather than using CMA-ES to optimize the
task distribution itself for coordinated exploration\cite{ref_03}.
A number of recent methods combine  Proximal Policy Optimization style policy gradients with
CMA-ES or CMA-ES inspired covariance adaptation, but they differ fundamentally from our approach in both structural design and functional role. Hämäläinen et
al.\ \cite{ref_40} propose PPO-CMA, a  single agent  Proximal Policy Optimization method that keeps the standard
clipped-surrogate  Proximal Policy Optimization objective but replaces the usual isotropic
Gaussian exploration with a full covariance Gaussian whose mean and
covariance are trained in separate passes. Drawing on CMA-ES,
PPO-CMA expands the exploration covariance along directions with
positive advantage estimates and only shrinks it near an optimum,
leading to more robust exploration and reduced hyperparameter
sensitivity in continuous control locomotion tasks\cite{ref_40}. Critically, PPO-CMA operates within the action space, modifying the policy's action distribution directly, and is designed for  single agent settings rather than  multi agent coordination.
Shen et al.\ extend these ideas to  multi agent learning in MAPPO-CMA-ES,
where a CMA-ES style adaptive covariance update is added to  Multi Agent Proximal Policy Optimization to
mitigate premature variance collapse and overfitting in continuous action
 centralized training with decentralized execution benchmarks\cite{ref_41}. Similar to Hämäläinen et al.'s work, this method adapts the covariance structure of the action distribution within the policy network, operating at the level of action sampling rather than task distribution. Beyond covariance adaptation inside the
policy, Proximal Evolutionary Strategy\cite{ref_42} uses CMA-ES to
evolve  policy network parameters (weights and biases) while  Proximal Policy Optimization is employed both as a
surrogate model (via a performance lower bound) and as a gradient-based
local search operator.  Policy based optimization\cite{ref_43}
and PPO-ES\cite{ref_44} further explore the duality between  policy gradient
updates and evolution strategies by viewing  single step  Proximal Policy Optimization-like updates
as evolution strategies or by learning evolution strategy step size control with  Proximal Policy Optimization. These studies
demonstrate that  Proximal Policy Optimization and CMA-ES (or CMA-ES inspired updates) can be
combined effectively, but they operate either in the space of policy
parameters (network weights) or within the Gaussian action distribution of the policy, fundamentally modifying how actions are sampled or how the policy network itself is optimized.

Beyond hybrid evolutionary-RL methods, there is also a growing line of
research on hybrid intelligent systems that combine neural networks,
fuzzy logic, and metaheuristic optimization to improve robustness in
dynamic, safety critical domains. These approaches demonstrate how
integrating heterogeneous learning paradigms can enhance system stability
and adaptive capabilities in  non stationary environments. For instance,
Amiri et al.\cite{ref_39} propose an interval type-2 TSK fuzzy system
that aggregates the outputs of multiple neural classifiers through
voting mechanisms to jointly monitor UAV status and detect insulator
faults in transmission lines. This hybrid architecture couples
 learning based perception (via multiple neural network classifiers) with
an optimization driven fuzzy decision layer (interval type-2 TSK fuzzy
system), yielding improved accuracy and uncertainty handling in highly
 non stationary environments. The aggregation mechanism in their approach
stabilizes predictions by combining diverse neural network outputs,
thereby reducing the impact of individual classifier failures and
improving overall system robustness. Although their focus is supervised
fault diagnosis rather than reinforcement learning, the design principle
is conceptually aligned with CMA-MAPPO: heterogeneous learners (multiple
neural networks in their case, multiple agents with shared policy in
ours) are combined with an optimization layer (fuzzy aggregation in
their case, CMA-ES curriculum optimization in ours) to stabilize
decision making and adapt to changing conditions. Specifically, the
aggregation based stability mechanism in their hybrid system inspires
improvements in policy stability within CMA-MAPPO, where the centralized
critic and shared policy architecture provide similar stabilization
benefits. Moreover, their adaptive fuzzy system's ability to handle
uncertainty and  non stationarity through dynamic aggregation mirrors how
CMA-MAPPO's curriculum optimization adapts exploration strategies to
changing optimization landscapes, thereby enhancing adaptive exploration
capabilities in  sparse reward environments.

A recent comprehensive survey on evolutionary reinforcement learning (ERL) organizes
hybrid evolutionary-RL algorithms into three broad families:
EA-assisted optimization of RL, RL-assisted optimization of EA, and
synergistic co-optimization\cite{ref_49}. This taxonomy provides a useful framework for understanding the diverse approaches to combining evolutionary algorithms with reinforcement learning. Within the EA-assisted and
synergistic categories, several tightly coupled frameworks integrate
evolutionary search and  gradient based RL in policy space, representing some of the most successful hybrid approaches in the literature.
\paragraph{\hl{EA-assisted RL frameworks}}
Evolutionary Reinforcement Learning (ERL)\cite{ref_50} represents a seminal tightly integrated framework that maintains a population of actor networks updated by mutation and selection while simultaneously training a central off policy actor critic from the diverse evolutionary replay buffer. The key innovation is the bidirectional information exchange: periodically, the gradient trained actor is injected back into the population, and  high performing evolutionary actors contribute their experiences to the RL replay buffer. This creates a synergistic loop where evolution provides diverse exploration and RL provides sample efficient refinement, with both components continuously informing each other. 
ERL demonstrates that maintaining separate evolutionary and RL populations can yield better performance than either approach alone, particularly in complex continuous control tasks.
CEM-RL\cite{ref_48} extends the ERL paradigm by combining the cross entropy method (CEM) with TD3 (Twin Delayed Deep Deterministic Policy Gradient), creating an even tighter integration. Rather than maintaining separate populations, CEM-RL treats TD3 updates as informed mutations of elite policies, effectively using gradient information to guide evolutionary search. The cross entropy method samples from an elite distribution of policies, and TD3 updates serve as sophisticated mutation operators that leverage gradient information. This approach achieves a strong  trade off between stability and sample efficiency on continuous control benchmarks, demonstrating that evolutionary sampling and gradient updates can be seamlessly interleaved when properly designed.
Guided Evolutionary Strategies\cite{ref_52} represents another tightly integrated approach that blends surrogate gradients with evolutionary search. Rather than using gradients directly for policy updates, this method elongates the ES search distribution along a  low dimensional subspace spanned by recent gradient directions. This creates a biased but safe descent direction that can be passed to a first order optimizer, effectively using evolutionary search to explore in directions informed by gradient information while maintaining the robustness of  population based methods. The tight integration comes from the continuous adaptation of the search distribution based on gradient information, creating a hybrid that leverages both paradigms simultaneously.
These EA-assisted RL methods tightly interleave evolutionary sampling and gradient updates directly in policy or parameter space, representing some of the most successful tightly integrated frameworks in the hybrid EA-RL literature. They demonstrate that when evolutionary and RL components are designed to continuously inform each other, the resulting hybrid can outperform either component alone.

\paragraph{\hl{RL-assisted EA frameworks}}
On the RL-assisted EA side, several tightly integrated frameworks use reinforcement learning to control or enhance evolutionary algorithm search dynamics. EANT (Evolutionary Acquisition of Neural
Topologies)\cite{ref_51} represents a sophisticated nested framework that couples an outer evolutionary loop that incrementally grows
neural network structures with an inner CMA-ES optimizer that tunes
connection weights from reinforcement learning feedback. This creates a hierarchical search where evolution explores the space of network architectures while CMA-ES, guided by RL performance feedback, optimizes the weights for each candidate architecture. The tight integration comes from the continuous feedback loop: RL performance guides CMA-ES weight optimization, which in turn informs the evolutionary search about which architectural changes are promising. This nested approach realizes structural/parametric search without manual architecture design, demonstrating how RL can effectively guide evolutionary search at multiple levels.
LaTorre et al.\cite{ref_53} propose another tightly integrated RL-assisted EA framework that uses Q-learning within the Multiple
Offspring Sampling framework to adapt the offspring quota of several
evolutionary operators and metaheuristics online. Rather than using fixed operator selection probabilities, this approach learns a dynamic policy that adapts operator usage based on  long term performance. The Q-learning component effectively learns a mixed strategy over EAs that maximizes  long term performance rather than  short term fitness gains, creating a tight integration where RL continuously adapts the evolutionary search strategy based on observed outcomes. This represents a form of  meta learning where RL learns how to best use evolutionary operators, demonstrating that RL can effectively control EA search dynamics when properly integrated.

More recently, Zhang et al.\cite{ref_54} cast
the tuning of differential evolution  hyper parameter  distributions as a
Markov decision process and apply a variational  policy gradient  EM scheme
to learn problem adaptive hyper parameters for adaptive DE variants on
CEC benchmarks. This approach creates a tight integration where RL learns a policy over hyperparameter distributions, effectively using policy gradients to optimize how DE adapts its parameters. The variational EM framework allows for efficient learning of hyperparameter adaptation strategies, demonstrating that modern RL techniques can be effectively applied to control evolutionary algorithm adaptation mechanisms.

These RL-assisted EA approaches illustrate
how reinforcement learning can control the search dynamics of an
evolutionary algorithm itself, creating tightly integrated frameworks where RL continuously adapts EA behavior based on performance feedback. They complement EA-assisted RL methods that use evolution to guide policy learning, together forming a comprehensive landscape of hybrid approaches that leverage the complementary strengths of both paradigms.

A challenge in deploying  multi agent  reinforcement learning algorithms, especially in  sparse reward  environments, is the sensitivity of performance to hyperparameter selection. Manual hyperparameter tuning is often  time consuming and suboptimal, while grid search or random search methods are computationally expensive and may miss promising regions of the hyperparameter space. To address this challenge, recent research has explored the use of metaheuristic optimization algorithms for automated hyperparameter tuning, leveraging their global search capabilities and ability to balance exploration and exploitation. The Hippopotamus Optimization Algorithm (HO), introduced by Amiri et al.\cite{ref_45}, is a novel nature inspired metaheuristic that mimics the territorial and social behaviors of hippopotamuses in their natural habitat. The algorithm demonstrates notable proficiency in balancing exploration and exploitation phases, making it particularly suitable for hyperparameter optimization tasks where the search space is often  high dimensional and  non convex\cite{ref_46}. The HO algorithm employs a population based search strategy with mechanisms for territorial defense (local exploitation) and migration (global exploration), enabling effective navigation of complex hyperparameter landscapes. Hashjin et al.\cite{ref_46} further extend the Hippopotamus Optimization Algorithm to binary optimization problems, proposing Q2HO-MFTV, a binary variant designed for feature selection tasks. Q2HO-MFTV provides a comprehensive review of binary optimization techniques and demonstrates how the Hippopotamus Optimization Algorithm can be adapted to discrete search spaces, showcasing its versatility across both continuous and binary optimization domains. This extension highlights the algorithm's broad applicability and its potential for various optimization tasks beyond continuous parameter tuning, including discrete hyperparameter selection and feature engineering in machine learning pipelines. In the context of reinforcement learning, proper hyperparameter selection significantly impacts convergence speed, exploration efficiency, and final performance, particularly in sparse-reward environments where suboptimal hyperparameters can lead to premature convergence or insufficient exploration. By employing HO for hyperparameter optimization, we can systematically identify configurations that enhance both convergence and exploration performance across diverse optimization landscapes, thereby improving the robustness and generalizability of  multi agent reinforcement learning algorithms.

A closely related line of work applies data driven AI to fault
detection and isolation in large scale energy systems. Amiri
et al.\cite{ref_47} propose an innovative data driven AI approach for detecting and isolating faults in gas turbines at power plants, specifically addressing a 163~MW Siemens gas turbine system. Their hierarchical fault detection and isolation framework utilizes efficiency data and fundamental process quantities as inputs, employing two neural-fuzzy networks with a type-3 fuzzy structure trained by the Hippopotamus optimization algorithm. The system achieves remarkable accuracies of approximately 99.8\% for fault detection and 99.5\% for fault isolation with a compact set of trainable parameters\cite{ref_47}. This study demonstrates how coupling learning based models with metaheuristic optimization can yield robust, data driven fault diagnosis systems in non-stationary, safety critical industrial environments. The conceptual alignment with CMA-MAPPO is particularly relevant: both frameworks address optimization challenges in dynamic,  non stationary environments where traditional methods may struggle. In fault detection scenarios, CMA-MAPPO could be adapted to optimize sensor placement strategies, fault detection thresholds, or maintenance scheduling policies across multiple monitoring agents, where the sparse reward nature of rare fault events and the need for coordinated  multi agent monitoring align well with CMA-MAPPO's strengths in sparse reward,  multi agent optimization. The CMA-ES curriculum component could guide exploration of different fault scenarios and sensor configurations, while the PPO based policy learning ensures stable and coordinated decision making across multiple monitoring agents, making CMA-MAPPO a promising framework for real world engineering optimization and fault detection applications in power plants and other critical infrastructure systems.

Our proposed CMA-MAPPO framework advances the hybridization of CMA-ES
and  Multi Agent Proximal Policy Optimization  by tightly integrating CMA-ES within the  Proximal Policy Optimization  training loop,
thereby enabling coordinated exploration and exploitation in  multi agent 
systems.

The key structural and functional differences between our CMA-MAPPO and prior PPO + CMA-ES hybrids can be summarized as follows. 
Prior methods operate CMA-ES (or CMA-ES inspired mechanisms) in one of three spaces:
\begin{enumerate}
\item\hl{ \emph{Action space}}: PPO-CMA (Hämäläinen et al., 2018)\cite{ref_40}, a  single agent   Proximal Policy Optimization  method, and Shen et al.'s MAPPO-CMA-ES\cite{ref_41} adapt the covariance of the Gaussian action distribution inside the actor network, modifying how actions are sampled from the policy.
\item\hl{\emph{Policy parameter space:}} Proximal Evolutionary Strategy\cite{ref_42} uses CMA-ES to evolve policy network weights and biases directly, treating the policy network as the optimization target.
\item\hl{\emph{Optimizer parameter space:}}  Policy based optimization\cite{ref_43} and PPO-ES\cite{ref_44} apply CMA-ES style updates to optimizer hyperparameters or view PPO updates themselves as evolution strategies. In stark contrast, our CMA-MAPPO operates CMA-ES in a fundamentally different space: the space of initial agent states and environment parameters (task distribution space): This represents a paradigm shift from modifying how actions are sampled or how policies are optimized, to modifying which tasks or initial conditions the agents encounter during training.
\end{enumerate}

\paragraph{\hl{Key structural differentiators}}
CMA-MAPPO differs from prior integrations of PPO and CMA-ES in three verifiable ways. 
First, regarding where CMA-ES acts, prior methods apply CMA-ES to the action distribution (e.g., PPO-CMA, MAPPO-CMA-ES) or policy parameters (e.g., Proximal Evolutionary Strategy), whereas CMA-MAPPO applies it exclusively to the initial state distribution (curriculum space), leaving the action distribution and policy parameters untouched. Second, concerning what is preserved, 
the standard MAPPO inner loop (actor-critic updates, GAE advantage computation, PPO clipping) remains completely intact, ensuring that the stability and credit assignment benefits of MAPPO are preserved. Finally, as an evaluation safeguard,
all reported performance metrics are computed strictly under the true task distribution, with curriculum sampling completely disabled during evaluation, preventing train-test distribution mismatch. This three-way distinction is directly verifiable in the implementation and addresses concerns about both novelty and evaluation bias.

Functionally, this difference yields distinct advantages. Prior methods modify the policy's action distribution or the policy network itself, which can introduce distribution shift between training and evaluation, potentially compromising the stability benefits of PPO. Our approach, by contrast, keeps the standard  Multi-Agent Proximal Policy Optimization  actor critic update completely intact and uses CMA-ES exclusively in an outer loop to optimize a curriculum over initial agent states and dynamic environment parameters. The CMA-ES curriculum samples are mixed with the default task distribution during training (70\% default, 30\% curriculum) to provide structured exploration guidance, but are completely excluded during final evaluation, ensuring unbiased performance assessment under the true task distribution. This design allows our CMA-MAPPO to exploit CMA-ES for structured exploration in  sparse reward,  non stationary  multi agent optimization tasks, while preserving an unbiased estimate of performance under the true task distribution and maintaining the stability and credit assignment benefits of  Multi Agent Proximal Policy Optimization\cite{ref_04}. The curriculum learning approach is particularly effective in sparse reward environments where initial state choice and exploration bottlenecks dominate, as it guides agents toward more informative starting configurations without compromising the integrity of final performance evaluation.
In addition, unlike recent DRL and PPO frameworks designed for specific parallel machine 
scheduling or semiconductor manufacturing problems~\cite{ref_57,ref_58,ref_60,ref_61,ref_62}, 
CMA-MAPPO is formulated as a domain agnostic  multi agent optimizer for continuous benchmark landscapes, 
and the CMA-ES component operates purely at the level of initial state and environment parameter 
curricula rather than in the discrete scheduling or policy parameter space.

\hl{In Table \ref{tab:lit_review_summary}, we systematically compare the proposed CMA-MAPPO framework with representative 
hybrid and multi-agent reinforcement learning methods to identify the specific research gaps addressed by our work. 
As shown in the table, existing approaches typically address only subsets of the challenges inherent in sparse-reward multi-agent systems.
Specifically, methods such as PPO-CMA \cite{ref_40} and ERL \cite{ref_50} successfully integrate evolutionary strategies with RL but are 
limited to single-agent domains, failing to address the coordination challenges in multi-agent settings. Conversely, while MAPPO-CMA-ES \cite{ref_41} 
supports multi-agent learning, it utilizes evolutionary methods solely to adapt the action space covariance for policy variance, rather than leveraging 
curriculum learning to guide the initial state distribution. Similarly, although ALP-GMM \cite{ref_11} focuses on curriculum learning for sparse rewards,
 it lacks native multi-agent support.
Table \ref{tab:lit_review_summary} highlights the critical gap in the current landscape: the lack of a unified framework that combines multi-agent support 
with an initial state curriculum specifically designed for sparse-reward optimization. CMA-MAPPO fills this gap by uniquely integrating MAPPO with a 
CMA-ES-driven curriculum, 
ensuring robust exploration in complex multi-agent environments characterized by sparse and deceptive reward landscapes, 
where prior methods either lack coordination mechanisms or effective curriculum guidance}

\begin{table*}[htbp]
    \caption{ Comparison of CMA-MAPPO with related hybrid and multi-agent RL frameworks.}
    \label{tab:lit_review_summary}
    \centering
    \small
    \begin{tabular}{lcccc}
    \toprule
    \textbf{Algorithm}         & \textbf{Base RL}  & \textbf{Evolutionary Role}        & \textbf{Multi-Agent} & \textbf{Focus} \\
    \midrule
    PPO-CMA \cite{ref_40}      & PPO               & Action Space Covariance           & No                   & Continuous Control \\
    MAPPO-CMA-ES \cite{ref_41} & MAPPO             & Action Space Covariance           & Yes                  & Exploration Variance \\
    ERL \cite{ref_50}          & DDPG/TD3          & Population Injection              & No                   & Hybrid Optimization \\
    MERL \cite{ref_37}         & DDPG              & Evolutionary Population           & Yes                  & Multi-Objective \\
    ALP-GMM \cite{ref_11}      & PPO/SAC           & Curriculum (Teacher)              & No                   & Sparse Rewards \\
    \textbf{CMA-MAPPO }        & \textbf{MAPPO}    & \textbf{Initial State Curriculum} & \textbf{Yes}         & \textbf{Sparse Reward MARL} \\
    \bottomrule
    \end{tabular}
    \end{table*}

\section{Methodology of CMA-MAPPO}\label{methodology-of-cma-mappo}
This section outlines the methodology of the proposed CMA-MAPPO
algorithm, which integrates  Covariance Matrix Adaptation Evolution
Strategy(CMA-ES) with  Multi Agent Proximal Policy Optimization(MAPPO)
to address the exploration-exploitation  trade off in sparse-reward
environments. By combining  gradient based policy optimization with
derivative free curriculum learning, CMA-MAPPO offers a hybrid solution
that enhances exploration in continuous optimization landscapes.

\subsection{ Overview of the
Algorithm}\label{overview-of-the-algorithm}
In the context of  multi agent reinforcement learning (MARL), CMA-MAPPO
aims to solve a  multi agent continuous optimization problem, where $N$
agents collaboratively search for the global optimum of an objective
function ($f: \mathbb{R}^d \rightarrow \mathbb{R}$) within a bounded
search space ($\mathcal{X} = [\mathbf{x}_{\min}, \mathbf{x}_{\max}]^d$).
 Each agent $i$ maintains its own position
($\mathbf{x}_i \in \mathbb{R}^d$) and aims to minimize
$(f(\mathbf{x}_i))$.
The CMA-MAPPO algorithm operates through a two level optimization
framework:
\begin{enumerate}
\def\labelenumi{\arabic{enumi}.}
\item
  \hl{\emph{Inner Loop (Dependent  Multi Agent PPO)}}: Each agent is trained
  using MAPPO, which involves shared policy parameters and decentralized
  execution. The system utilizes agent identity embeddings, a
  dual critic architecture, and a centralized value network to maintain
  stability during credit assignment.
\item
  \hl{\emph{Outer Loop (CMA-ES Curriculum Learning)}}: Every (K) PPO
  epochs, the CMA-ES algorithm optimizes the distribution of the initial
  agent positions, allowing for adaptive curriculum learning that
  focuses exploration on promising regions of the search space.
\end{enumerate}

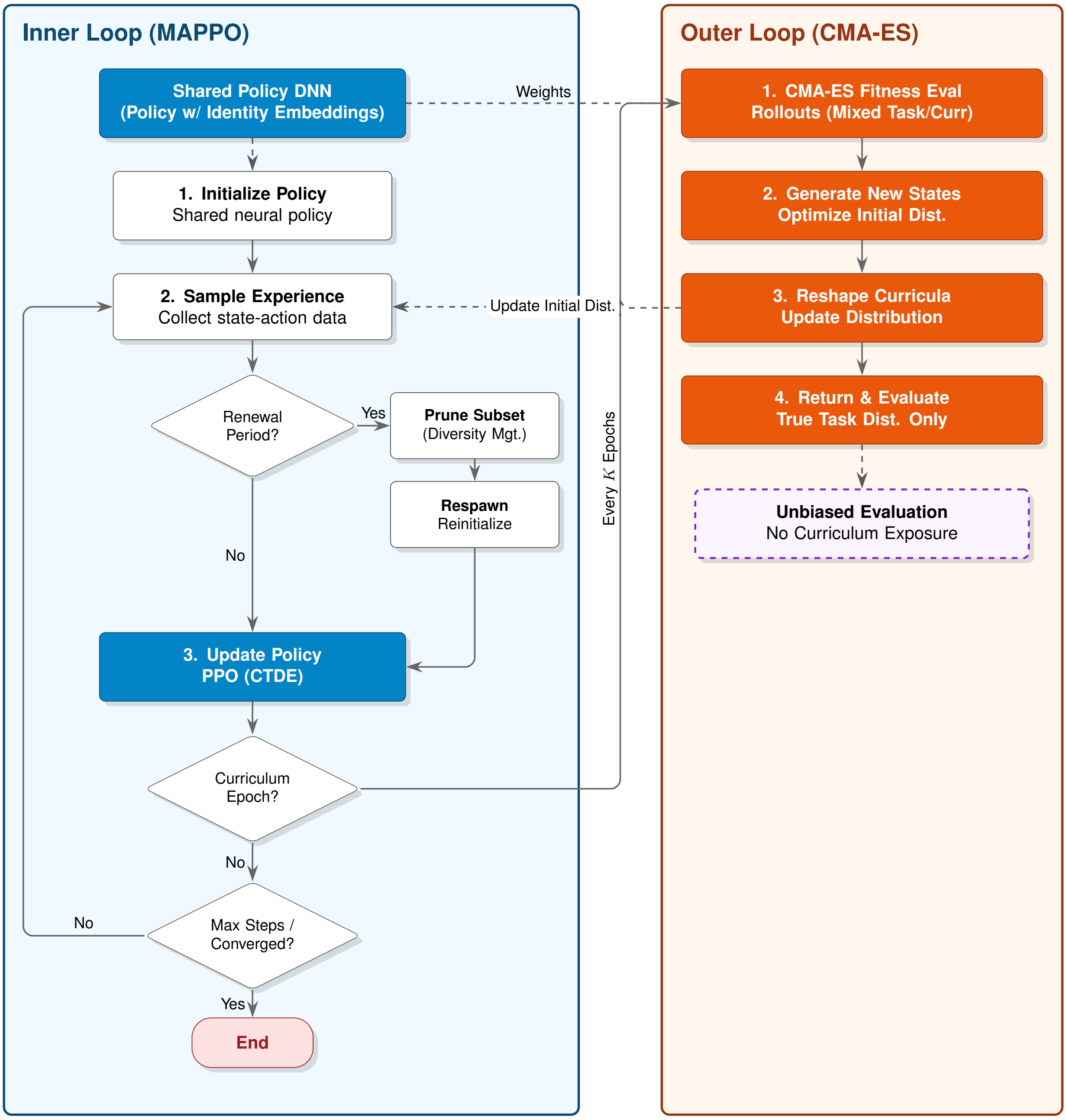
\begin{figure*}[htbp] 
\centering
\resizebox{\linewidth}{!}{ 
\begin{tikzpicture}[
    node distance=0.7cm and 0.8cm, 
    base/.style = {align=center, font=\sffamily\small, rounded corners=3pt, drop shadow={opacity=0.25}, inner sep=8pt},
    blueNode/.style = {base, rectangle, fill=blueNodeFill, draw=innerStroke, text=white, text width=5cm, minimum height=1.2cm, font=\sffamily\bfseries\small},
    whiteNode/.style = {base, rectangle, fill=white, draw=gray!60!black, text=black, text width=4.5cm, minimum height=1.2cm},
    decision/.style = {base, diamond, aspect=2, fill=white, draw=gray!80!black, text=black, text width=2.5cm, inner sep=1pt, font=\footnotesize},
    orangeNode/.style = {base, rectangle, fill=orangeNodeFill, draw=outerStroke, text=white, text width=6cm, minimum height=1.2cm, font=\sffamily\bfseries\small},
    evalBox/.style = {base, rectangle, fill=evalBoxFill, draw=evalBoxStroke, dashed, text=black, text width=5.5cm, minimum height=1cm, line width=1pt},
    stopNode/.style ={base, rounded corners=10pt, fill=stopFill, draw=stopStroke, text=stopStroke, font=\sffamily\bfseries\small, minimum width=2.2cm,  minimum height=0.9cm},
    line/.style = {draw, -{Stealth[length=3mm, width=2mm]}, thick, rounded corners=5pt, draw=gray!80!black},
    dashedline/.style = {draw, -{Stealth[length=3mm, width=2mm]}, thick, dashed, rounded corners=5pt, draw=gray!70!black}
]

    
    \node (SharedNet) [blueNode] {Shared Policy DNN\\(Policy w/ Identity Embeddings)};
    \node (I_Step1) [whiteNode, below=0.6cm of SharedNet] {\textbf{1. Initialize Policy}\\Shared neural policy};
    \node (I_Step2) [whiteNode, below=0.6cm of I_Step1] {\textbf{2. Sample Experience}\\Collect state-action data};
    \node (I_Dec_Renew) [decision, below=0.6cm of I_Step2] {Renewal\\Period?};
    
    \node (I_Prune) [whiteNode, right=0.6cm of I_Dec_Renew, anchor=west, text width=2.5cm, font=\footnotesize] {\textbf{Prune Subset}\\(Diversity Mgt.)};
    \node (I_Reinit) [whiteNode, below=0.4cm of I_Prune, text width=2.5cm, font=\footnotesize] {\textbf{Respawn}\\Reinitialize};
    
    \node (I_Step4) [blueNode, below=2.8cm of I_Dec_Renew] {\textbf{3. Update Policy}\\PPO (CTDE)};
    \node (I_Dec_Curr) [decision, below=0.6cm of I_Step4] {Curriculum\\Epoch?};

    \node (I_Dec_Term) [decision, below=0.7cm of I_Dec_Curr] {Max Steps /\\Converged?};
    \node (EndNode) [stopNode, below=0.5cm of I_Dec_Term] {End};

    
    \node (O_Step1) [orangeNode, right=5.0cm of SharedNet] {\textbf{1. CMA-ES Fitness Eval}\\Rollouts (Mixed Task/Curr)};
    
    \node (O_Step2) [orangeNode, below=0.6cm of O_Step1] {\textbf{2. Generate New States}\\Optimize Initial Dist.};
    \node (O_Step3) [orangeNode, below=0.6cm of O_Step2] {\textbf{3. Reshape Curricula}\\Update Distribution};
    \node (O_Step4) [orangeNode, below=0.6cm of O_Step3] {\textbf{4. Return \& Evaluate}\\True Task Dist. Only};
    \node (Unbiased) [evalBox, below=0.8cm of O_Step4] {\textbf{Unbiased Evaluation}\\No Curriculum Exposure};

    
    \coordinate (LoopLeft) at ($(I_Dec_Term.west) + (-2.2, 0)$);

    \begin{scope}[on background layer]
        \path let \p1=(SharedNet.north), \p2=(O_Step1.north) in coordinate (CommonTop) at (0, {max(\y1,\y2) + 0.8cm});
        \path let \p1=(EndNode.south), \p2=(Unbiased.south) in coordinate (CommonBottom) at (0, {min(\y1,\y2) - 0.5cm});

        \coordinate (InnerTopLimit) at (SharedNet |- CommonTop);
        \coordinate (InnerBottomLimit) at (SharedNet |- CommonBottom);
        \coordinate (OuterTopLimit) at (O_Step1 |- CommonTop);
        \coordinate (OuterBottomLimit) at (O_Step1 |- CommonBottom);

        \node (InnerBox) [draw=innerStroke, fill=innerFill, very thick, rounded corners, 
                          fit=(SharedNet) (I_Prune) (EndNode) (InnerTopLimit) (InnerBottomLimit) (LoopLeft), 
                          inner sep=10pt] {};
        \node[anchor=north west, font=\bfseries\large, text=innerStroke, inner sep=10pt] at (InnerBox.north west) {Inner Loop (MAPPO)};
        
        \node (OuterBox) [draw=outerStroke, fill=outerFill, very thick, rounded corners, 
                          fit=(O_Step1) (Unbiased) (OuterTopLimit) (OuterBottomLimit), 
                          inner sep=10pt] {};
        \node[anchor=north west, font=\bfseries\large, text=outerStroke, inner sep=10pt] at (OuterBox.north west) {Outer Loop (CMA-ES)};
    \end{scope}

    
    \coordinate (Gutter) at ($(InnerBox.east)!0.5!(OuterBox.west)$);

    \draw[dashedline] (SharedNet) -- (I_Step1);
    \draw[line] (I_Step1) -- (I_Step2);
    \draw[line] (I_Step2) -- (I_Dec_Renew);
    
    \draw[line] (I_Dec_Renew) -- node[above, font=\footnotesize] {Yes} (I_Prune);
    \draw[line] (I_Prune) -- (I_Reinit);
    \draw[line] (I_Reinit) |- (I_Step4);
    \draw[line] (I_Dec_Renew) -- node[left, font=\footnotesize] {No} (I_Step4);
    
    \draw[line] (I_Step4) -- (I_Dec_Curr);
    \draw[line] (I_Dec_Curr) -- node[left, font=\footnotesize] {No} (I_Dec_Term);
    
    \draw[line] (I_Dec_Term) -- node[left, font=\footnotesize] {Yes} (EndNode);
    
    \draw[line] (I_Dec_Term.west) -- node[above, font=\footnotesize] {No} (LoopLeft) |- (I_Step2.west);

    \draw[line] (O_Step1) -- (O_Step2);
    \draw[line] (O_Step2) -- (O_Step3);
    \draw[line] (O_Step3) -- (O_Step4);
    \draw[dashedline] (O_Step4) -- (Unbiased);

    
    \draw[dashedline] (SharedNet.east) -- node[pos=0.5, above, font=\footnotesize, inner sep=1pt,] {Weights} (O_Step1.west);

    \draw[line] (I_Dec_Curr.east) -| (Gutter) |- 
    node[pos=0.1, above, font=\footnotesize, inner sep=1pt,rotate=90] {Every $K$ Epochs} 
    (O_Step1.west);

    \draw[dashedline] (O_Step3.west) -- (O_Step3.west -| Gutter) 
    |- node[pos=0.5, left, fill=white, font=\footnotesize, inner sep=2pt] {Update Initial Dist.} 
    (I_Step2.east);

\end{tikzpicture}
}
\caption{Flowchart of the CMA-MAPPO dual-loop architecture. The inner loop (MAPPO) focuses on stable policy refinement and credit assignment via CTDE, while the outer loop (CMA-ES) adaptively optimizes the initial state distribution to foster guided global exploration. Information exchange occurs every $K$ epochs to refine the curriculum without biasing the final performance evaluation.}
\label{fig:cma-mappo-flowchart}
\end{figure*}

A  high level overview of the CMA-MAPPO  dual loop architecture is
depicted in Fig.~\ref{fig:cma-mappo-flowchart},
 which summarizes the
PPO inner loop, the CMA-ES curriculum outer loop, and their interaction.

\paragraph{\hl{Step by step overview of the  dual loop architecture}}
Figure~\ref{fig:cma-mappo-flowchart} provides a visual representation of the CMA-MAPPO algorithm, 
and the following paragraphs detail the step by step execution flow within each loop to complement the flowchart.

\paragraph{\hl{Inner Loop (PPO) - Detailed Steps}}
The inner loop executes continuously during training and consists of the following sequential steps: 
\begin{enumerate}
\item \hl{\emph{Initialization:}} Agents are initialized from a 70/30 mixture of the task default distribution (uniform random) and the CMA-ES 
curriculum distribution (if available). Each agent $i$ starts at position $\mathbf{x}_i^{(0)}$ and is assigned an 
identity embedding $\mathbf{e}_{\text{id}}(i)$. 
\item \hl{\emph{State Observation:}} At each time step $t$, each agent $i$ observes 
its local state $\mathbf{s}_i^t = [\mathbf{x}_i^t; f(\mathbf{x}_i^t)]$, consisting of its current position and fitness value, 
both normalized to $[-1, 1]$. 
\item \hl{\emph{Action Selection:}} The shared policy network $\pi_\theta$ takes as input the 
concatenation $[\mathbf{s}_i^t; \mathbf{e}_{\text{id}}(i)]$ and outputs action mean $\boldsymbol{\mu}_i^t$ and standard 
deviation $\sigma$. Each agent samples an action $\mathbf{a}_i^t \sim \mathcal{N}(\boldsymbol{\mu}_i^t, \sigma^2 \mathbf{I})$ from the policy.
\item \hl{\emph{Action Execution:}} Each agent executes its action, updating its position: $\mathbf{x}_i^{t+1} \leftarrow \mathbf{x}_i^t + \text{scale}(\mathbf{a}_i^t)$, where the action 
is scaled to the search space bounds. (5) \emph{Reward Computation}: The reward $r_i^t = -(f(\mathbf{x}_i^{t+1}) - f(\mathbf{x}_i^t))$ is computed as the negative fitness improvement, encouraging agents to find better solutions. (6) \emph{Experience Storage}: The experience tuple $(\mathbf{s}_i^t, \mathbf{a}_i^t, r_i^t, V_\psi(\mathbf{s}_1^t, \ldots, \mathbf{s}_N^t), \log \pi_\theta(\mathbf{a}_i^t | \mathbf{s}_i^t, \text{id}_i))$ is stored, including the joint state value estimate for advantage computation. (7) \emph{PPO Policy Update}: After collecting a batch of experiences, advantages are computed using Generalized Advantage Estimation (GAE) with the joint state critic $V_\psi$, and the shared  actor critic network is updated using the PPO clipped surrogate objective, value function loss, and entropy regularization. (8) \emph{Agent Renewal (Periodic)}: Every 5 iterations, agents are ranked by their current fitness, and the bottom 50\% are removed and reinitialized uniformly from the task default distribution to maintain exploration diversity.
\end{enumerate}
 
\paragraph{\hl{Outer Loop (CMA-ES Curriculum) - Detailed Steps}}
The outer loop executes periodically (every $K=3$ PPO epochs) and consists of the following sequential steps:
\begin{enumerate}
\item \hl{\emph{Trigger Check:}} At each PPO epoch, the algorithm checks if $\text{ppo\_epoch} \bmod K = 0$ to determine whether to update the curriculum. If not, the current curriculum distribution is reused. 
\item \hl{\emph{Candidate Generation:}} CMA-ES generates $\lambda$ candidate distribution parameters $\{\mathbf{m}_j\}_{j=1}^{\lambda}$ by sampling from its current search distribution $\mathcal{N}(\mathbf{m}^{(g)}, (\sigma^{(g)})^2 \mathbf{C}^{(g)})$, where each $\mathbf{m}_j$ represents a candidate mean for initial agent positions. 
\item \hl{\emph{Validation Rollouts:}} For each candidate $\mathbf{m}_j$, the algorithm samples $N$ test initial positions $\{\mathbf{x}_k^{\text{test}}\}_{k=1}^N \sim \mathcal{N}(\mathbf{m}_j, \sigma^2 \mathbf{I})$ and performs short validation rollouts (typically 5 steps) using the current policy $\pi_\theta$. The validation return $R_j$ is computed as the average negative fitness improvement over these rollouts. 
\item \hl{\emph{CMA-ES Update:}} CMA-ES updates its search distribution parameters (mean $\mathbf{m}^{(g)}$, step size $\sigma^{(g)}$, and covariance matrix $\mathbf{C}^{(g)}$) based on the validation returns $\{-R_j\}$ (negative because CMA-ES maximizes, while we minimize fitness). Higher validation returns indicate better candidate distributions for guiding exploration. 
\item \hl{\emph{Curriculum Distribution Update:}} The updated CMA-ES parameters $(\mathbf{m}^*, \sigma^*, \mathbf{C}^*)$ define the new curriculum distribution $\mathcal{N}(\mathbf{m}^*, (\sigma^*)^2 \mathbf{C}^*)$ that will be used for the next $K$ PPO epochs. 
\item \hl{\emph{Training Mixing:}} During the next $K$ PPO epochs, agent initializations are sampled from the 70/30 mixture: with probability 0.7 from the task default distribution (uniform), and with probability 0.3 from the updated curriculum distribution. This mixing ensures that the curriculum guides exploration without completely replacing the true task distribution.
\end{enumerate}
 
\paragraph{\hl{Information Flow Between Loops}}
The two loops interact through a feedback mechanism where the CMA-ES curriculum first provides initial agent positions that guide exploration toward promising regions identified through validation rollouts. 
Subsequently, the PPO inner loop optimizes agent policies based on experiences collected from these curriculum-guided initializations, learning to navigate the search space more effectively. 
The performance of agents trained under the current curriculum is then evaluated through validation rollouts, which inform the next CMA-ES update. 
This creates a synergistic cycle where the curriculum adapts to guide exploration based on the policy's current capabilities, while the policy learns to exploit the curriculum-provided exploration guidance. The flowchart in Figure~\ref{fig:cma-mappo-flowchart} visually represents this information flow, showing how curriculum updates (outer loop) influence agent initializations, which are then optimized by policy learning (inner loop), whose performance feedback guides future curriculum updates.
The interaction between the two loops is designed to balance exploration
and exploitation, with a hybrid distribution sampling strategy and
periodic agent renewal to ensure diversity in exploration.

\subsubsection{ Main Algorithm Pseudo Code}\label{main-algorithm-pseudo-code}
Algorithm~\ref{alg:cma-mappo-main} summarizes the complete CMA-MAPPO optimization 
procedure, which couples the inner  PPO based local search with the outer CMA-ES 
curriculum loop. The algorithm begins with a uniform initialization of all agents 
in the search space and a randomly initialized shared  actor critic  network with
agent identity embeddings. During each outer iteration, agents perform policy based 
local search under the current policy, followed by PPO updates using dual critics 
under the CTDE paradigm. Every few iterations, a selection step removes the least performing half of the population and
reinitializes them uniformly to maintain diversity. At a slower cadence, the
CMA-ES outer loop updates the distribution over initial agent positions based
on short validation rollouts, yielding an adaptive curriculum while preserving
unbiased evaluation under the true task distribution.

\begin{algorithm}[t]
\caption{ CMA-MAPPO: Main Optimization Algorithm. Couples inner PPO based local search with outer CMA-ES curriculum loop. Agents perform policy based search with shared  actor critic} (agent identity embeddings) and dual critics under CTDE. Selection removes bottom 50\% every 5 iterations. CMA-ES updates curriculum distribution every $K=3$ PPO epochs via validation rollouts, preserving unbiased evaluation.\label{alg:cma-mappo-main}
\KwIn{Objective function $f: \mathbb{R}^d \rightarrow \mathbb{R}$, search bounds $\mathcal{X} = [\mathbf{x}_{\min}, \mathbf{x}_{\max}]^d$, number of agents $N$, curriculum cadence $K=3$}
\KwOut{Best solution $\mathbf{x}^*$ and fitness $f(\mathbf{x}^*)$}
Initialize agents $\{\mathbf{x}_i^{(0)}\}_{i=1}^N$ uniformly in $\mathcal{X}$\;
Initialize shared actor-critic network $\pi_\theta$ with agent-ID embeddings\;
Initialize CMA-ES curriculum manager (if enabled)\;
$t \leftarrow 0$, $\text{ppo\_epoch} \leftarrow 0$\;
\While{$\text{ppo\_epoch} < E_{\text{max}}$}{
    \tcp{Inner Loop: PPO Search Phase}
    \For{$i = 1$ \KwTo $N$}{
        Observe state $\mathbf{s}_i^t = [\mathbf{x}_i^t; f(\mathbf{x}_i^t)]$\;
        Get action $\mathbf{a}_i^t \sim \pi_\theta(\cdot | \mathbf{s}_i^t, \text{id}_i)$\;
        Execute: $\mathbf{x}_i^{t+1} \leftarrow \mathbf{x}_i^t + \text{scale}(\mathbf{a}_i^t)$\;
        Evaluate: $f_i^{t+1} \leftarrow f(\mathbf{x}_i^{t+1})$\;
        Compute reward: $r_i^t \leftarrow -(f_i^{t+1} - f_i^t)$\;
        Store experience $(\mathbf{s}_i^t, \mathbf{a}_i^t, r_i^t, V_\psi(\mathbf{s}_1^t, \ldots, \mathbf{s}_N^t), \log \pi_\theta(\mathbf{a}_i^t | \mathbf{s}_i^t, \text{id}_i))$\;
    }
    \tcp{PPO Policy Update (see Algorithm~\ref{alg:ppo-inner-loop} for detailed procedure)}
    Compute advantages using joint-state critic: $A_i^t = \text{GAE}(\delta_i^t, \gamma, \lambda)$ (see Algorithm~\ref{alg:gae-computation})\;
    Update shared network: $\theta, \phi, \psi \leftarrow \arg\min L^{\text{total}}(\theta, \phi, \psi)$\;
    $\text{ppo\_epoch} \leftarrow \text{ppo\_epoch} + 1$\;
    \tcp{Selection Phase (every 5 iterations, based on iteration counter $t$)}
    \If{$t \bmod 5 = 0$}{
        Rank agents by fitness: $\text{rank} \leftarrow \text{argsort}(f_1^t, \ldots, f_N^t)$\;
        Remove bottom 50\%: $\{\mathbf{x}_i^t\}_{i \in \text{bottom\_50\%}} \leftarrow \text{uniform\_sample}(\mathcal{X})$\;
    }
    \tcp{Outer Loop: CMA-ES Curriculum Update (every $K$ PPO epochs)}
    \If{curriculum enabled $\land$ $\text{ppo\_epoch} \bmod K = 0$}{
        Generate candidate distributions: $\{\mathbf{m}_j\}_{j=1}^{\lambda} \leftarrow \text{CMA-ES.ask}()$\;
        \For{$j = 1$ \KwTo $\lambda$}{
            Sample test positions: $\{\mathbf{x}_k^{\text{test}}\}_{k=1}^N \sim \mathcal{N}(\mathbf{m}_j, \sigma^2 \mathbf{I})$\;
            Evaluate via validation rollout: $R_j \leftarrow \text{validate}(\{\mathbf{x}_k^{\text{test}}\}, f, \text{steps}=5)$\;
        }
        Update CMA-ES: $\text{CMA-ES.tell}(\{\mathbf{m}_j\}, \{-R_j\})$\;
        Update curriculum distribution: $(\mathbf{m}^*, \sigma^*) \leftarrow \text{CMA-ES.get\_best}()$\;
    }
    Update global best: $\mathbf{x}^* \leftarrow \arg\min_i f(\mathbf{x}_i^t)$\;
    $t \leftarrow t + 1$\;
}
\Return{$\mathbf{x}^*, f(\mathbf{x}^*)$}
\end{algorithm}

\subsection{Dependent Multi-Agent PPO (MAPPO
Core)}\label{dependent-multi-agent-ppo-mappo-core}
The core of the CMA-MAPPO algorithm is based on the MAPPO framework,
which integrates several key components to enhance training efficiency
and stability.

\subsubsection{Shared Policy Architecture with Agent-Identity 
Embeddings}\label{shared-policy-architecture-with-agent-identity-embeddings}

Each agent $i$ follows a policy
$\pi_\theta(\mathbf{a}_i \mid \mathbf{s}_i, \text{id}_i)$ that depends
on its local state $\mathbf{s}_i$ and a \emph{learnable} agent identity
embedding $\mathbf{e}_{\text{id}}(i) \in \mathbb{R}^{16}$. The identity
function $\mathbf{e}_{\text{id}}(\cdot)$ maps the discrete agent index
$i$ to an embedding vector; this mapping from indices to embedding slots
is fixed for the duration of training, while the embedding vectors
themselves are trainable parameters that are updated jointly with the
policy network via backpropagation during PPO optimization.

\paragraph{\hl{Identity embeddings training mechanism and role}}
The identity embeddings are implemented as a learnable embedding layer (PyTorch \texttt{nn.Embedding}) 
with $N$ embedding slots, where $N$ is the number of agents. Each agent $i$ is assigned a fixed embedding 
slot (agent index $i$ always maps to embedding slot $i$), but the  16 dimensional embedding
 vector $\mathbf{e}_{\text{id}}(i) \in \mathbb{R}^{16}$ stored in each slot is a trainable 
 parameter initialized randomly (typically from a uniform or normal distribution) and 
 updated via gradient descent during PPO training. Specifically, the embedding vectors 
 are part of the policy network parameters $\theta$ and are updated jointly with the 
 actor network weights through the PPO clipped surrogate objective $L^{\text{CLIP}}(\theta)$ and 
 the total loss $L^{\text{total}}(\theta, \phi, \psi)$ (see Section~\ref{ppo-objective-function-and-training}). 
 The gradients flow back through the embedding layer during backpropagation, allowing each agent's embedding 
 to adapt based on its role and performance in the optimization task.
\paragraph{\hl{Effect of identity embeddings on specialization and performance}}
The trainable nature of identity embeddings enables agents to develop specialized behaviors over the course of 
training. Initially, embeddings are randomly initialized, so agents start with similar behaviors. As training 
progresses, the embedding vectors adapt to encode agent specific information that helps differentiate their roles: 
some agents may learn to explore different regions of the search space, others may specialize in responding to 
specific types of landscape changes, and still others may focus on fine tuning solutions in promising areas. 
This specialization emerges naturally through the gradient based updates, as agents that consistently perform 
well in certain contexts receive positive advantages, causing their embeddings to evolve in directions that 
reinforce those behaviors. The  16 dimensional embedding space provides sufficient capacity for meaningful 
differentiation while remaining computationally efficient. Empirical results demonstrate that identity embeddings 
significantly improve performance compared to a purely shared policy without embeddings: they enable coordinated 
exploration where different agents cover complementary regions of the search space, reduce premature convergence 
by maintaining behavioral diversity, and improve adaptation to dynamic landscapes by allowing agents to specialize 
in different response patterns. The ablation study (implicit in comparisons with IPPO, which uses separate policies 
per agent) suggests that identity embeddings provide a favorable trade off between the sample efficiency of parameter 
sharing and the specialization benefits of independent policies.
The input to the shared actor network is the concatenation of the
agent's local state and its identity embedding,
$\mathbf{x}_{\text{actor}} = [\mathbf{s}_i; \mathbf{e}_{\text{id}}(i)]$,
where $\mathbf{s}_i = [\mathbf{x}_i; f(\mathbf{x}_i)]$ denotes the
normalized agent state, consisting of its position $\mathbf{x}_i$ and
fitness value $f(\mathbf{x}_i)$, both scaled to the range $[-1, 1]$.
The multi layer perceptron (MLP) underlying $\pi_\theta$ uses
$\mathbf{e}_{\text{id}}(i)$ to condition the action distribution on
which agent is acting, enabling role specialization under parameter
sharing: different agents can adopt complementary behaviours while
sharing the same network weights.

Intuitively, the identity embeddings act as a symmetry breaking
mechanism in homogeneous populations: without them, a purely shared
policy tends to converge to nearly identical behaviours across agents,
which limits coordinated exploration and division of labour. In line
with prior work on parameter sharing and agent identifiers in
multi agent reinforcement learning~\cite{ref_17,ref_27,ref_28}, the
learned identity embeddings allow CMA-MAPPO to retain the
sample efficiency benefits of a shared policy while still enabling
agents to specialize to different regions of the search space or to
different response patterns to the dynamic landscape. The trainable nature 
of these embeddings means that specialization emerges adaptively during training, 
with each agent's embedding evolving to encode information about its effective role 
in the collective optimization process.

The shared policy network ($\pi_\theta$) processes
($\mathbf{x}_{\text{actor}}$) through a multi layer perceptron (MLP) to
generate action means ($\boldsymbol{\mu}_i$). Actions are sampled from a
Gaussian distribution:
$[\mathbf{a}_i \sim \mathcal{N}(\boldsymbol{\mu}_i, \sigma^2 \mathbf{I})]$
where ($\sigma$) is a learnable standard deviation parameter. This setup
allows parameter sharing across agents while enabling individual
specialization via the identity embedding.
\subsubsection{Centralized Training with Decentralized Execution
(CTDE)}\label{centralized-training-with-decentralized-execution-ctde-mappo}
MAPPO employs the CTDE paradigm, which decouples the training process
from execution. This approach involves the use of two value functions:

\begin{enumerate}
\def\labelenumi{\arabic{enumi}.}
\tightlist
\item
  \hl{\emph{Local Critic}}: ($V_\phi(\mathbf{s}_i)$) provides per agent
  value estimates for decentralized execution.
\item
  \hl{\emph{Joint-State Critic}}: ($V_\psi(\mathbf{s}_1, \mathbf{s}_2, \ldots, \mathbf{s}_N)$) computes centralized value estimates for
  training.
\end{enumerate}
The joint-state critic takes the concatenation of the states from all
agents as input:
\begin{equation}
\mathbf{x}_{\text{joint}} = [\mathbf{s}_1; \mathbf{s}_2; \ldots; \mathbf{s}_N] \in \mathbb{R}^{N(d+1)}
\end{equation}
During training, advantages are computed using the joint-state critic,
which helps improve credit assignment and stability in the learning
process:
\begin{equation}
A_i^t = \sum_{k=0}^{\infty} (\gamma \lambda)^k \delta_i^{t+k}
\end{equation}
where ($\delta_i^t = r_i^t + \gamma V_\psi(\mathbf{s}_1^{t+1}, \ldots, \mathbf{s}_N^{t+1}) - V_\psi(\mathbf{s}_1^t, \ldots, \mathbf{s}_N^t)$) is 
the temporal difference error, and ($\gamma = 0.99$) is the discount factor.

Identity embeddings are used only in the actor network; both the local
critic $V_\phi(\mathbf{s}_i)$ and the joint-state critic
$V_\psi(\mathbf{s}_1, \ldots, \mathbf{s}_N)$ operate on state inputs
without identity features. This preserves permutation symmetry on the
value function side and avoids unnecessary over parameterization of the
critics.

\subsubsection{PPO Objective Function and
Training}\label{ppo-objective-function-and-training}
The policy optimization is based on the clipped PPO objective, which
includes terms for value function loss and entropy regularization:

\begin{equation}
L^{\text{CLIP}}(\theta) = \mathbb{E}_t\left[\min\left(r_t(\theta) A_t, \text{clip}(r_t(\theta), 1-\epsilon, 1+\epsilon) A_t\right)\right]
\end{equation}
\begin{equation}
L^{\text{VF}}(\phi) = \mathbb{E}_t\left[\left(V_\phi(\mathbf{s}_t) - V_{\text{target}}(\mathbf{s}_t)\right)^2\right]
\end{equation}
\begin{equation}
L^{\text{ENT}}(\theta) = \mathbb{E}_t\left[-\log \pi_\theta(\mathbf{a}_t | \mathbf{s}_t, \text{id}_t)\right]
\end{equation}
The total loss function is a combination of these terms:
\begin{equation}
L^{\text{total}}(\theta, \phi) = L^{\text{CLIP}}(\theta) - c_1 L^{\text{VF}}(\phi) + c_2 L^{\text{ENT}}(\theta)
\end{equation}
where ($c_1 = 0.5$) and ($c_2 = 0.01$) are the value function and entropy
coefficients, respectively\cite{ref_17,ref_04,ref_01,ref_06}.
\subsubsection{ Parameter Sharing and
Dependence}\label{parameter-sharing-and-dependence}
CMA-MAPPO achieves agent specialization while maintaining parameter
sharing through agent identity embeddings. The shared policy network
allows agents to leverage common features while adapting their behaviors
based on individual characteristics. The architecture ensures both
efficient exploration and decentralized execution.
\subsubsection{Training Procedure}\label{training-procedure}
Training proceeds in mini batch updates using Proximal Policy Optimization 
(PPO) with the Adam optimizer. In each iteration, multiple epochs of stochastic gradient 
descent are performed over shuffled mini batches of collected trajectories, which promotes
 stable policy improvement while balancing exploration and exploitation.

\subsubsection{ Inner Loop PPO Algorithm}\label{inner-loop-ppo-algorithm}
 Algorithm~\ref{alg:ppo-inner-loop} summarizes the  inner loop MAPPO procedure used in CMA-MAPPO. 
 It shows how agents perform local search with a shared policy and identity embeddings, how the  dual critic
  CTDE architecture is trained with PPO, and how selection based agent renewal maintains exploration diversity.

\begin{algorithm}[t]
\small
\caption{ Inner Loop:  Multi Agent PPO with Dual Critics. $N$ agents perform parallel local search with shared
 actor $\pi_\theta$ using agent identity embeddings.  Dual critic architecture ($V_\phi$ and $V_\psi$) trained 
 under CTDE via PPO. Selection based agent renewal (bottom 50\% every 5 iterations) maintains diversity.}
\label{alg:ppo-inner-loop}
\KwIn{Current agent positions $\{\mathbf{x}_i\}_{i=1}^N$, shared actor $\pi_\theta$ (with ID embeddings), 
local critic $V_\phi$, joint critic $V_\psi$, objective $f$}
\KwOut{Updated parameters $\theta, \phi, \psi$}

\tcp{Step 1: Parallel agent search (data collection)}
\For{$t = 1$ \KwTo $T_{\text{rollout}}$}{
  \For{$i = 1$ \KwTo $N$}{
    Build local state $\mathbf{s}_i^t = [\text{norm}(\mathbf{x}_i^t); \text{norm}(f(\mathbf{x}_i^t))]$\;
    Look up agent embedding $\mathbf{e}_i = \text{embedding\_lookup}(i)$\;
    $\mathbf{z}_i^t \gets [\mathbf{s}_i^t; \mathbf{e}_i]$ \tcp*{Actor input with ID embedding}
    $\boldsymbol{\mu}_i^t \gets \pi_\theta(\mathbf{z}_i^t)$, \quad $\mathbf{a}_i^t \sim \mathcal{N}(\boldsymbol{\mu}_i^t, \sigma^2 \mathbf{I})$\;
    $\mathbf{x}_i^{t+1} \gets \text{clip}(\mathbf{x}_i^t + \text{scale}(\mathbf{a}_i^t), \mathbf{x}_{\min}, \mathbf{x}_{\max})$\;
    $f_i^{t+1} \gets f(\mathbf{x}_i^{t+1})$, \quad $r_i^t \gets -(f_i^{t+1} - f_i^t)$\;
  }
  Form joint state $\mathbf{s}^{t} = [\mathbf{s}_1^t; \ldots; \mathbf{s}_N^t]$\;
  Compute joint-state value $v^t = V_\psi(\mathbf{s}^{t})$ and $v^{t+1} = V_\psi(\mathbf{s}^{t+1})$ \tcp*{Joint-state critic for CTDE}\;
  \For{$i = 1$ \KwTo $N$}{
    Store transition $(\mathbf{s}_i^t, \mathbf{a}_i^t, r_i^t, v^t, \log \pi_\theta(\mathbf{a}_i^t|\mathbf{s}_i^t, \text{id}_i))$ in buffer $\mathcal{B}_i$ \tcp*{$v^t$ is joint-state value from $V_\psi$}\;
    \If{$f_i^{t+1} < f_i^t$}{ $\mathbf{x}_i^t \gets \mathbf{x}_i^{t+1}$, \quad $f_i^t \gets f_i^{t+1}$ }
  }
}

\tcp{Step 2: PPO update with CTDE and dual critics}
Collect all transitions $\mathcal{D} \gets \bigcup_i \mathcal{B}_i$\;
Compute returns $R_i^t$ and advantages $A_i^t$ using GAE with the joint critic $V_\psi$ (CTDE) (see Algorithm~\ref{alg:gae-computation})\;
\For{epoch $e = 1$ \KwTo $E_{\text{ppo}}$}{
  Sample mini batch $\mathcal{M} \subset \mathcal{D}$\;
  \For{each $(\mathbf{s}_i^t, \mathbf{a}_i^t, R_i^t, A_i^t, \log \pi_{\theta_{\text{old}}}) \in \mathcal{M}$}{
    $r_i(\theta) \gets \dfrac{\pi_\theta(\mathbf{a}_i^t|\mathbf{s}_i^t,\text{id}_i)}{\pi_{\theta_{\text{old}}}(\mathbf{a}_i^t|\mathbf{s}_i^t,\text{id}_i)}$\;
    PPO clip loss $L_i^{\text{CLIP}} = \min(r_i(\theta) A_i^t, \text{clip}(r_i(\theta), 1-\epsilon, 1+\epsilon) A_i^t)$ where $\epsilon = 0.2$\;
    Value loss $L_i^{\text{VF}} = (V_\phi(\mathbf{s}_i^t) - R_i^t)^2$\;
    Entropy $H_i = - \log \pi_\theta(\mathbf{a}_i^t|\mathbf{s}_i^t,\text{id}_i)$\;
  }
  Total loss:
  \[
    L = -\frac{1}{|\mathcal{M}|}\sum_i L_i^{\text{CLIP}}
        + c_1 \frac{1}{|\mathcal{M}|}\sum_i L_i^{\text{VF}}
        - c_2 \frac{1}{|\mathcal{M}|}\sum_i H_i
  \]
  where $c_1 = 0.5$ and $c_2 = 0.01$\;
  Update $\theta, \phi, \psi \gets \theta, \phi, \psi - \alpha \nabla_{\theta,\phi,\psi} L$ using Adam optimizer\;
}

\tcp{Step 3: Selection based agent renewal (every $K_{\text{sel}}$ iterations)}
\If{$\text{iteration} \bmod K_{\text{sel}} = 0$}{
  Rank agents by current fitness $\{f_i\}_{i=1}^N$ (ascending)\;
  $N_{\text{keep}} \gets \lfloor 0.5 N \rfloor$ \tcp*{Keep top 50\%}
  \For{$i = N_{\text{keep}}+1$ \KwTo $N$}{
    $\mathbf{x}_i \sim \text{Uniform}(\mathcal{X})$, \quad $f_i \gets f(\mathbf{x}_i)$\;
    Clear buffer $\mathcal{B}_i$\;
  }
}
\end{algorithm}

\subsubsection{Generalized Advantage Estimation (GAE) Computation}\label{gae-computation}
 Algorithm~\ref{alg:gae-computation} details the GAE procedure used to compute advantages for PPO updates. This procedure uses the joint-state critic $V_\psi$ under the CTDE paradigm to compute temporal difference errors and then applies exponential weighting to form advantages.

\begin{algorithm}[t]
\small
\caption{ Generalized Advantage Estimation (GAE) with Joint-State Critic. Computes advantages for PPO using joint-state critic $V_\psi$ under CTDE. Applies exponential weighting ($\gamma=0.99$, $\lambda=0.95$) to temporal difference errors.}
\label{alg:gae-computation}
\KwIn{Trajectory $\{(\mathbf{s}_1^t, \ldots, \mathbf{s}_N^t, r_i^t, \mathbf{s}_1^{t+1}, \ldots, \mathbf{s}_N^{t+1})\}_{t=1}^T$ for agent $i$, joint-state critic $V_\psi$, discount $\gamma = 0.99$, GAE parameter $\lambda = 0.95$}
\KwOut{Advantages $\{A_i^t\}_{t=1}^T$ and returns $\{R_i^t\}_{t=1}^T$}
$t \gets T$\;
\While{$t \geq 1$}{
  Form joint state $\mathbf{s}_{\text{joint}}^t = [\mathbf{s}_1^t; \ldots; \mathbf{s}_N^t]$\;
  Form next joint state $\mathbf{s}_{\text{joint}}^{t+1} = [\mathbf{s}_1^{t+1}; \ldots; \mathbf{s}_N^{t+1}]$ (or zeros if $t = T$)\;
  Compute TD error: $\delta_i^t = r_i^t + \gamma V_\psi(\mathbf{s}_{\text{joint}}^{t+1}) - V_\psi(\mathbf{s}_{\text{joint}}^t)$\;
  \If{$t = T$}{
    $A_i^T = \delta_i^T$\;
  }{
    $A_i^t = \delta_i^t + \gamma \lambda A_i^{t+1}$ \tcp*{Recursive GAE computation}
  }
  Compute return: $R_i^t = A_i^t + V_\psi(\mathbf{s}_{\text{joint}}^t)$\;
  $t \gets t - 1$\;
}
\end{algorithm}

\subsubsection{Agent Initialization with Curriculum Mixing}\label{agent-initialization}
 Algorithm~\ref{alg:agent-initialization} details the agent initialization procedure that implements the 70/30 mixing of 
 task default and curriculum distributions. This procedure is called at the start of each training episode and when agents are renewed.

\begin{algorithm}[t]
\small
\caption{ Agent Initialization with 70/30 Curriculum Mixing. Initializes positions from 70/30 mixture of default (uniform) and CMA-ES 
curriculum distributions. During evaluation, $\rho_{\text{curriculum}} = 0$ for unbiased evaluation.}
\label{alg:agent-initialization}
\KwIn{Number of agents $N$, search bounds $\mathcal{X}$, curriculum distribution $\mathcal{N}(\mathbf{m}^*, (\sigma^*)^2 \mathbf{C}^*)$ (if 
available), mixing ratio $(\rho_{\text{default}}, \rho_{\text{curriculum}}) = (0.7, 0.3)$, evaluation mode flag}
\KwOut{Initial agent positions $\{\mathbf{x}_i^{(0)}\}_{i=1}^N$}
\If{evaluation mode}{
  $\rho_{\text{curriculum}} \gets 0$, \quad $\rho_{\text{default}} \gets 1$ \tcp*{Disable curriculum during evaluation}
}
\For{$i = 1$ \KwTo $N$}{
  Sample $u \sim \mathcal{U}(0,1)$\;
  \eIf{$u < \rho_{\text{curriculum}}$ \textbf{and} curriculum distribution available}{
    \tcp{Sample from curriculum distribution}
    $\mathbf{x}_i^{(0)} \sim \mathcal{N}(\mathbf{m}^*, (\sigma^*)^2 \mathbf{C}^*)$\;
  }{
    \tcp{Sample from task default distribution (uniform)}
    $\mathbf{x}_i^{(0)} \sim \mathcal{U}(\mathbf{x}_{\min}, \mathbf{x}_{\max})$\;
  }
  Clip to bounds: $\mathbf{x}_i^{(0)} \gets \text{clip}(\mathbf{x}_i^{(0)}, \mathbf{x}_{\min}, \mathbf{x}_{\max})$\;
}
\end{algorithm}

\subsection{CMA-ES for Curriculum and
Exploration}\label{cma-es-for-curriculum-and-exploration}
The outer loop of CMA-MAPPO employs CMA-ES to optimize the distribution
of initial agent positions, effectively guiding the exploration of the
search space. The use of CMA-ES enables adaptive curriculum learning,
which iteratively refines the initial conditions to improve performance
in sparse reward environments.

\paragraph{Training vs.\ evaluation distributions}
During training, CMA-MAPPO samples agent initial positions from a fixed
mixture of the task's default initial state distribution
$p_{\text{task}}(\mathbf{x}_0)$ and the curriculum distribution
$p_{\text{CMA}}(\mathbf{x}_0; \mathbf{m}^{(g)}, \sigma^{(g)}\mathbf{C}^{(g)})$
maintained by CMA-ES:
\begin{equation}
p_{\text{train}}(\mathbf{x}_0)
= \rho_{\text{default}} \, p_{\text{task}}(\mathbf{x}_0)
+ \rho_{\text{curriculum}} \, p_{\text{CMA}}(\mathbf{x}_0; \mathbf{m}^{(g)}, \sigma^{(g)}\mathbf{C}^{(g)}),
\end{equation}

with $(\rho_{\text{default}}, \rho_{\text{curriculum}}) = (0.7, 0.3)$.

At evaluation time, CMA-ES is disabled and all agents are initialized
\emph{exclusively} from the true task distribution,
\begin{equation}
p_{\text{eval}}(\mathbf{x}_0) = p_{\text{task}}(\mathbf{x}_0),
\end{equation}

for CMA-MAPPO and all baseline methods. Thus, the curriculum
distribution is used only to guide exploration during training and never
for computing the reported performance metrics, avoiding any train test mismatch.

\paragraph{\hl{Preventing train test distribution mismatch}}
A critical concern in curriculum learning is the potential for train test distribution mismatch, where policies trained on 
a curriculum distribution may fail to generalize to the true task distribution. CMA-MAPPO addresses this concern through 
multiple design safeguards:
\begin{enumerate}
\item \emph{Strict separation}: The curriculum distribution is completely disabled during evaluation, 
ensuring that all reported performance metrics are computed under the true task distribution. This is implemented programmatically 
by setting a flag that disables curriculum sampling during the evaluation phase, forcing all agent initializations to use the uniform 
task distribution. 
\item \emph{70/30 mixing ratio}: During training, the majority (70\%) of initializations come from the true task distribution, 
ensuring that the policy remains strongly connected to the target distribution and does not overfit to curriculum specific initial conditions. 
\item \emph{Unbiased evaluation protocol}: All performance comparisons, statistical tests, and final rankings reported in 
Section~\ref{results-and-analysis} are computed exclusively under the true task distribution, with curriculum sampling explicitly 
disabled. This evaluation protocol is identical for CMA-MAPPO and all baseline methods, ensuring fair comparison. 
\item \emph{Sensitivity analysis validation}: The sensitivity analysis in Section~\ref{sec:ratio-sensitivity} demonstrates that 
CMA-MAPPO's performance improvements persist across different curriculum mixing ratios (10/90 to 90/10) when evaluated under the 
true task distribution, confirming that the benefits are not artifacts of distribution mismatch. These safeguards ensure that 
CMA-MAPPO's reported performance gains reflect genuine improvements in policy learning and exploration efficiency, rather than 
evaluation bias from using a different distribution at test time.
\end{enumerate}

\paragraph{\hl{Rationale for the 70/30 ratio and sensitivity analysis}}
The choice of $(\rho_{\text{default}}, \rho_{\text{curriculum}}) = (0.7, 0.3)$ balances two competing objectives: 
\begin{enumerate}
\item  providing sufficient curriculum guidance to improve exploration in sparse-reward environments, while 
\item  maintaining strong connection to the true task distribution to prevent overfitting to curriculum specific initial conditions. 
\end{enumerate}
A ratio too heavily weighted toward the curriculum (e.g., 50/50 or 30/70) risks distribution shift and potential overfitting to
curriculum generated states, while a ratio too heavily weighted toward the default (e.g., 90/10) may provide insufficient exploration 
guidance. The 70/30 ratio was selected based on preliminary experiments and aligns with common practices in curriculum learning literature 
where a majority of training samples come from the true distribution. To validate that this choice is not arbitrary and to assess sensitivity, 
we conduct a comprehensive sensitivity analysis across nine mixing ratios (10/90, 20/80, ..., 90/10) at dimension $D=30$, as 
detailed in Section~\ref{sec:ratio-sensitivity}. The results demonstrate that while performance varies with the mixing ratio, 
the 70/30 setting provides robust performance across diverse benchmark problems, and importantly, \emph{all reported results are
evaluated exclusively under the true task distribution regardless of the training ratio}, ensuring no distribution mismatch bias 
in evaluation. This evaluation safeguard is a critical design feature that distinguishes CMA-MAPPO from methods that evaluate under 
the curriculum distribution, which could artificially inflate reported performance.

\subsubsection{ Initial Condition
Distribution}\label{initial-condition-distribution}
CMA-ES maintains a multivariate Gaussian distribution
($\mathcal{N}(\mathbf{m}^{(g)}, \sigma^{(g)} \mathbf{C}^{(g)})$) over the initial agent positions, where
($\mathbf{m}^{(g)}$) is the mean, ($\sigma^{(g)}$) is the step
size, and ($\mathbf{C}^{(g)}$) is the covariance matrix\cite{ref_03}. This
distribution is updated over generations to guide the agents towards
promising regions in the search space.
\subsubsection{ CMA-ES Outer Loop}\label{cma-es-outer-loop}
The CMA-ES outer loop updates the mean, covariance, and step size based
on the performance of candidate positions. The distribution is refined
over time, focusing exploration on areas that yield improved fitness.
The update equations for CMA-ES are \cite{ref_03}:
\begin{equation}
\mathbf{m}^{(g+1)} = \mathbf{m}^{(g)} + c_m \sum_{i=1}^{\mu} w_i (\mathbf{x}_{i:\lambda}^{(g+1)} - \mathbf{m}^{(g)})
\end{equation}
\begin{equation}
\mathbf{C}^{(g+1)} = (1-c_1-c_\mu)\mathbf{C}^{(g)} + c_1\mathbf{p}_c^{(g+1)}(\mathbf{p}_c^{(g+1)})^{T} + c_\mu \sum_{i=1}^{\mu} w_i \mathbf{y}_{i:\lambda}^{(g+1)}(\mathbf{y}_{i:\lambda}^{(g+1)})^{T}
\end{equation}
\begin{equation}
\sigma^{(g+1)} = \sigma^{(g)} \exp\left(\frac{c_\sigma}{d_\sigma}\left(\frac{|\mathbf{p}_\sigma^{(g+1)}|}{\mathbb{E}[|\mathcal{N}(\mathbf{0}, \mathbf{I})|]} - 1\right)\right)
\end{equation}
\subsubsection{ Return Then Explore
Mechanism}\label{return-then-explore-mechanism}
The curriculum learning mechanism in CMA-ES follows the ``return, then
explore'' principle, where the agents first improve their fitness in a
return phase, and then explore new areas of the search space. This helps
mitigate the challenges posed by sparse rewards and optimizes
exploration without sacrificing performance.
\subsubsection{ Integration with PPO
Training}\label{integration-with-ppo-training}
The integration of CMA-ES with PPO occurs every ($K = 3$) PPO epochs,
ensuring that the curriculum updates occur in sync with the policy
training. This balanced approach enables efficient curriculum adaptation
while maintaining training stability.

\subsubsection{ Outer Loop CMA-ES Curriculum Algorithm}
\label{outer-loop-cma-es-curriculum-algorithm}

Algorithm~\ref{alg:cma-es-curriculum} summarizes the  outer loop CMA-ES curriculum procedure. 
It adapts a Gaussian distribution over initial agent positions using short validation rollouts 
of the current policy, and then mixes curriculum and default initial states in a 30/70 ratio. 
This mechanism is used only during training; all final results are reported under the default task distribution.

\begin{algorithm}[t]
\small
\caption{ Outer Loop: CMA-ES Curriculum for Initial State Distribution. Adapts Gaussian distribution over initial agent 
positions via validation rollouts every $K=3$ PPO epochs. Mixed with default distribution (70/30) during training; evaluation uses default only.}
\label{alg:cma-es-curriculum}
\KwIn{Policy $\pi_\theta$, objective $f$, CMA-ES state (mean $\mathbf{m}$, step size $\sigma$, covariance $\mathbf{C}$), cadence $K$, mix ratio $(\rho_{\text{default}}, \rho_{\text{curriculum}}) = (0.7, 0.3)$}
\KwOut{Updated curriculum distribution $\mathcal{N}(\mathbf{m}^*, (\sigma^*)^2 \mathbf{C}^*)$}
\tcp{Trigger curriculum update every $K$ PPO epochs}
\If{$\text{ppo\_epoch} \bmod K \neq 0$}{
  \Return{Reuse current curriculum distribution}
}

\tcp{Step 1: Initialize CMA-ES (first use only)}
\If{CMA-ES not initialized}{
  $\mathbf{m} \leftarrow \text{center}(\mathcal{X})$; \quad
  $\sigma \leftarrow (\mathbf{x}_{\max} - \mathbf{x}_{\min}) / 6$; \quad
  $\mathbf{C} \leftarrow \mathbf{I}$\;
  Initialize CMA-ES with $(\mathbf{m}, \sigma, \mathbf{C})$\;
}

\tcp{Step 2: Propose candidate curriculum centers}
Generate $\lambda$ candidates $\{\mathbf{m}_j\}_{j=1}^{\lambda} \leftarrow \text{CMA-ES.ask}()$\;

\tcp{Step 3: Score candidates via short validation rollouts (see Algorithm~\ref{alg:validation-rollout})}
\For{$j = 1$ \KwTo $\lambda$}{
  Sample $N$ initial positions from candidate Gaussian\;
  \Indp
    $\sigma_{\text{test}} \leftarrow 0.15 \times (\mathbf{x}_{\max} - \mathbf{x}_{\min})$\;
    $\{\mathbf{x}_k^{\text{init}}\}_{k=1}^N \sim \mathcal{N}(\mathbf{m}_j, \sigma_{\text{test}}^2 \mathbf{I})$\;
    $\{\mathbf{x}_k^{\text{init}}\} \leftarrow \text{clip}(\cdot, \mathbf{x}_{\min}, \mathbf{x}_{\max})$\;
  \Indm
  Run validation rollout (see Algorithm~\ref{alg:validation-rollout} for details):\;
  \Indp
    For each agent $k$, track initial fitness $f_k^{\text{init}}$ and best fitness $f_k^{\text{best}}$ over $T_{\text{val}}$ steps using policy $\pi_\theta$\;
    Define candidate score $R_j = \frac{1}{N} \sum_{k=1}^N -\bigl(f_k^{\text{best}} - f_k^{\text{init}}\bigr)$\;
  \Indm
}

\tcp{Step 4: CMA-ES update (ask tell)}
$\text{CMA-ES.tell}(\{\mathbf{m}_j\}, \{-R_j\})$ \tcp*{Higher $R_j$ $\Rightarrow$ better curriculum}
Retrieve updated parameters $(\mathbf{m}^*, \sigma^*, \mathbf{C}^*)$ from CMA-ES\;

\tcp{Step 5: Updated curriculum distribution available for agent initialization}
\tcp{The updated distribution $\mathcal{N}(\mathbf{m}^*, (\sigma^*)^2 \mathbf{C}^*)$ is now available for use in agent initialization. 
Agent initializations during the next $K$ PPO epochs will use Algorithm~\ref{alg:agent-initialization} to sample from the 70/30 mixture 
of default and curriculum distributions.}

\tcp{Step 6: Unbiased evaluation safeguard}
\tcp{Final performance in all reported tables/figures is computed \emph{only} under the default (uniform) task distribution, 
without curriculum sampling.}
\Return{$\mathcal{N}(\mathbf{m}^*, (\sigma^*)^2 \mathbf{C}^*)$}
\end{algorithm}

\subsubsection{Validation Rollout Procedure}\label{validation-rollout-procedure}

 Algorithm~\ref{alg:validation-rollout} details the validation rollout procedure used to evaluate candidate curriculum distributions. 
 This procedure performs short rollouts using the current policy to assess how well a candidate distribution guides exploration.

\begin{algorithm}[t]
\small
\caption{ Validation Rollout for Candidate Curriculum Evaluation. Evaluates candidate distributions via short rollouts ($T_{\text{val}}=5$). 
Computes average negative fitness improvement as candidate score; higher scores indicate better exploration guidance.}
\label{alg:validation-rollout}
\KwIn{Candidate mean $\mathbf{m}_j$, policy $\pi_\theta$, objective $f$, number of agents $N$, rollout length $T_{\text{val}} = 5$, 
search bounds $\mathcal{X}$, test std $\sigma_{\text{test}} = 0.15 \times (\mathbf{x}_{\max} - \mathbf{x}_{\min})$}
\KwOut{Validation return $R_j$ (higher is better)}
\For{$k = 1$ \KwTo $N$}{
  Sample initial position: $\mathbf{x}_k^{\text{init}} \sim \mathcal{N}(\mathbf{m}_j, \sigma_{\text{test}}^2 \mathbf{I})$\;
  Clip to bounds: $\mathbf{x}_k^{\text{init}} \gets \text{clip}(\mathbf{x}_k^{\text{init}}, \mathbf{x}_{\min}, \mathbf{x}_{\max})$\;
  Evaluate initial fitness: $f_k^{\text{init}} \gets f(\mathbf{x}_k^{\text{init}})$\;
  $f_k^{\text{best}} \gets f_k^{\text{init}}$, \quad $\mathbf{x}_k \gets \mathbf{x}_k^{\text{init}}$\;
}
\For{$t = 1$ \KwTo $T_{\text{val}}$}{
  \For{$k = 1$ \KwTo $N$}{
    Build state: $\mathbf{s}_k^t = [\text{norm}(\mathbf{x}_k); \text{norm}(f(\mathbf{x}_k))]$\;
    Get embedding: $\mathbf{e}_k = \text{embedding\_lookup}(k)$\;
    Get action: $\mathbf{a}_k^t \sim \pi_\theta(\cdot | [\mathbf{s}_k^t; \mathbf{e}_k])$\;
    Update position: $\mathbf{x}_k \gets \text{clip}(\mathbf{x}_k + \text{scale}(\mathbf{a}_k^t), \mathbf{x}_{\min}, \mathbf{x}_{\max})$\;
    Evaluate: $f_k^{\text{current}} \gets f(\mathbf{x}_k)$\;
    \If{$f_k^{\text{current}} < f_k^{\text{best}}$}{
      $f_k^{\text{best}} \gets f_k^{\text{current}}$\;
    }
  }
}
Compute average negative fitness improvement:
\[
R_j = \frac{1}{N} \sum_{k=1}^N -\bigl(f_k^{\text{best}} - f_k^{\text{init}}\bigr)
\]
\tcp{Higher $R_j$ means better fitness improvement, indicating a better candidate}
\end{algorithm}

\subsubsection{Implementation Details and Safeguards}\label{implementation-details-and-safeguards}
The CMA-MAPPO implementation includes several design choices intended to ensure
reproducibility and to avoid evaluation bias.
\paragraph{\hl{Agent identity embeddings}}
Each agent $i$ is assigned a learnable  16 dimensional embedding
$\mathbf{e}_{\text{id}}(i) \in \mathbb{R}^{16}$ that is concatenated with its
normalized local state before being passed to the shared policy network. The embeddings are implemented as trainable parameters
 (using a PyTorch \texttt{nn.Embedding} layer) that are updated jointly with the policy network via backpropagation during PPO 
 optimization. The mapping from agent index to embedding slot is fixed (agent $i$ always uses embedding slot $i$), but the embedding 
 vectors themselves are initialized randomly and adapt during training to encode agent specific information. This allows a single set
  of policy parameters to express specialized behaviours for
different agents, combining the efficiency of parameter sharing with agent level
diversity. The trainable embeddings enable agents to develop differentiated roles over the course of training, with each agent's 
embedding evolving to reflect its effective contribution to the collective optimization process.
\paragraph{\hl{ Dual critic architecture}}
We maintain two value functions with distinct roles: (i) a local critic
$V_\phi(\mathbf{s}_i)$ used at execution time to provide per agent value
estimates for decentralized decision-making, and (ii) a joint-state critic
$V_\psi(\mathbf{s}_1,\ldots,\mathbf{s}_N)$ that conditions on the concatenated
states of all agents and is used only during training. Advantages are computed
using the joint critic, which improves credit assignment and training stability,
while the local critic supports decentralized execution.
\paragraph{\hl{70/30 curriculum mix}}
To mitigate distribution shift bias, agent initial positions during training are
sampled from a fixed mixture of the task default distribution and the
curriculum distribution produced by CMA-ES. Concretely, with probability
$\rho_{\text{default}} = 0.7$ an agent is initialized uniformly in
$[\mathbf{x}_{\min}, \mathbf{x}_{\max}]^d$, and with probability
$\rho_{\text{curriculum}} = 0.3$ it is initialized from the current Gaussian
curriculum $\mathcal{N}(\mathbf{m}^*, (\sigma^*)^2 \mathbf{C}^*)$. This design
allows the curriculum to guide exploration without replacing the true task
distribution.
\paragraph{\hl{Unbiased evaluation}}
All performance metrics reported in Section~\ref{results-and-analysis} are
computed exclusively under the true task distribution, i.e., with agents
initialized uniformly at random in the search space. The CMA-ES curriculum is
used only during training to improve exploration and is never used when
reporting final results, thereby preventing evaluation bias due to altered
initial state distributions.
\paragraph{\hl{Selection based agent renewal}}
To avoid premature convergence and maintain population diversity, every
$K_{\text{sel}} = 5$ outer iterations we rank agents by their current fitness
and reinitialize the bottom 50\% from the uniform task distribution. This
simple renewal mechanism is particularly important in deceptive landscapes,
where purely local search may otherwise become trapped in suboptimal regions.
\paragraph{\hl{Validation rollouts for curriculum updates}}
Candidate curriculum distributions are evaluated using short validation rollouts
of length $T_{\text{validation}} = 5$, starting from positions sampled from the
candidate Gaussian. The average negative fitness improvement over these
rollouts is used as the objective for CMA-ES. This procedure rewards
distributions that quickly lead to better solutions, while keeping the
additional computational overhead limited.

\subsection{Computational Complexity and Scalability of CMA-MAPPO}
\label{subsec:complexity}

The use of CMA-ES in the outer loop introduces computational overhead that must be analyzed to assess the 
practical viability of CMA-MAPPO, especially in environments with many agents or  high dimensional state spaces. 
This subsection provides an analysis of the training cost and scalability characteristics of CMA-MAPPO, addressing 
both theoretical complexity bounds and empirical observations.

\subsubsection{Asymptotic Time and Space Complexity}

Let $N$ denote the number of agents, $d$ the dimensionality of the continuous
search space, $T_{\text{train}}$ the number of optimization steps per PPO
iteration, and $K$ the curriculum cadence (number of PPO iterations between two
CMA-ES updates). Let $\lambda$ be the CMA-ES population size and
$T_{\text{val}}$ the length of the short validation rollouts used to evaluate
candidate curricula.

The total computational cost of CMA-MAPPO decomposes into two parts:

\begin{enumerate}
\item \hl{\emph{Inner Loop (MAPPO):}}
In each PPO iteration, the shared actor critic network processes trajectories
from all $N$ agents over $T_{\text{train}}$ steps. Denoting by
$C_{\text{net}}(d)$ the cost of a forward backward pass through the
actor critic network (which depends on the input dimension $d$), the per iteration
cost of the inner loop is
\[
    \mathcal{O}\big(N \, T_{\text{train}} \, C_{\text{net}}(d)\big).
\]
This term is identical in structure to standard MAPPO, and dominates the
overall runtime for the problem sizes considered in this work.

\item \hl{\emph{Outer Loop (CMA-ES Curriculum):}}
Every $K$ PPO iterations, CMA-ES operates on a  low dimensional vector of
curriculum parameters that controls the distribution of initial agent
positions. The internal linear algebra operations of CMA-ES (mean, covariance,
and step size updates) have complexity
\[
    \mathcal{O}\big(\lambda d^2\big)
\]
per outer iteration, due to the covariance matrix update in $d$ dimensions.
In addition, each of the $\lambda$ candidate curricula is evaluated via a
short validation rollout, which requires
\[
    \mathcal{O}\big(\lambda \, N \, T_{\text{val}} \, C_{\text{net}}(d)\big)
\]
operations. Since these evaluations are performed only every $K$ PPO
iterations, the average additional cost per PPO iteration is
\[
    \mathcal{O}\big( \tfrac{1}{K} \lambda \, N \, T_{\text{val}} \, C_{\text{net}}(d) \big)
    \quad + \quad
    \mathcal{O}\big( \tfrac{1}{K} \lambda d^2 \big).
\]
\end{enumerate}

The combined complexity per PPO iteration is therefore
\[
\mathcal{O}\big(N \, T_{\text{train}} \, C_{\text{net}}(d)\big)
+
\mathcal{O}\big( \tfrac{1}{K} \lambda \, N \, T_{\text{val}} \, C_{\text{net}}(d) \big)
+
\mathcal{O}\big( \tfrac{1}{K} \lambda d^2 \big),
\]
where the first term corresponds to standard MAPPO and the latter two terms
capture the additional cost introduced by the CMA-ES curriculum. For the
settings used in our experiments (moderate $\lambda$, small $T_{\text{val}}$,
and $K=3$), the PPO inner loop remains the dominant contributor to runtime.

In terms of space complexity, the main additional cost over MAPPO is the storage
of the CMA-ES covariance matrix $\mathbf{C}^{(g)} \in \mathbb{R}^{d \times d}$,
which requires $\mathcal{O}(d^2)$ memory. For the dimensions considered in this
study ($d \leq 100$), this memory overhead is negligible compared to the
parameters of the actor critic networks.

\subsubsection{Scaling with the Number of Agents}

The reviewer specifically inquired about scalability in environments with more
agents. In CMA-MAPPO, the dependence on $N$ is dominated by the MAPPO inner
loop, which processes $N$ agent trajectories and thus scales linearly with the
number of agents. The CMA-ES component, in contrast, operates on a shared
curriculum vector and its internal linear algebra cost is independent of $N$.
The only $N$-dependent part of the outer loop comes from the validation
rollouts, which use $N$ parallel agents to evaluate each candidate curriculum.

Let $S_{\text{PPO}} = N \, T_{\text{train}}$ denote the number of environment
steps per PPO iteration, and let $S_{\text{CMA}} = \lambda \, N \,
T_{\text{val}}$ denote the number of environment steps used by CMA-ES every $K$
iterations. The fraction of environment interactions allocated to curriculum
evaluation is then
\[
    \frac{S_{\text{CMA}}}{K \, S_{\text{PPO}}}
    = \frac{\lambda \, N \, T_{\text{val}}}{K \, N \, T_{\text{train}}}
    = \frac{\lambda \, T_{\text{val}}}{K \, T_{\text{train}}}.
\]
Importantly, this ratio does \emph{not} depend on $N$. For fixed $\lambda$,
$T_{\text{val}}$, and $K$, increasing the number of agents increases the cost of
both MAPPO and the curriculum rollouts proportionally, so that the relative
overhead of CMA-ES remains approximately constant as $N$ grows.

\subsubsection{Scaling with Problem Dimension and Empirical Training Cost}

The dependence on the search space dimension $d$ arises in two places: the
actor critic networks (through their input dimensionality) and the CMA-ES
covariance update. The neural network cost $C_{\text{net}}(d)$ typically grows
approximately linearly with $d$, provided the hidden-layer sizes are kept
constant. The CMA-ES update introduces an additional $\mathcal{O}(\lambda d^2)$
term, which remains moderate for the range of dimensions considered in this
work.

To empirically assess the practical training cost at higher dimensions, we
evaluate CMA-MAPPO and all baselines on benchmark problems with
$d \in \{3, 10, 30, 50, 100\}$ and report the average  wall clock time per run
in Section~\ref{results-and-analysis} (see Table~\ref{tab:runtime_d3} for D=3 results). Across all benchmarks and dimensions, 
CMA-MAPPO incurs a moderate overhead
relative to MAPPO: the additional cost of the CMA-ES outer loop remains within
a small constant factor (typically 1.2--1.5$\times$) of the MAPPO runtime, and the growth in  wall clock time
with $d$ is consistent with the theoretical analysis above. The overhead remains manageable because: 
\begin{itemize}
\item CMA-ES updates occur infrequently(every $K=3$ PPO epochs), amortizing the cost over multiple PPO iterations; 
\item validation rollouts are short ($T_{\text{val}} \ll T_{\text{train}}$), minimizing the evaluation overhead; 
\item the curriculum parameter space is  low dimensional (typically $d$ parameters), keeping the CMA-ES covariance matrix operations efficient.
\end{itemize}
Regarding scalability with the number of agents, the computational overhead scales favorably. As derived above, the relative overhead ratio $\frac{\lambda \, T_{\text{val}}}{K \, T_{\text{train}}}$ is independent of $N$, meaning that doubling the number of agents doubles both the MAPPO cost and the CMA-ES validation cost proportionally, maintaining a constant relative overhead. This property is particularly advantageous for large scale  multi agent systems, as the curriculum optimization overhead does not grow disproportionately with the number of agents.
For  higher dimensional state spaces, the quadratic dependence on $d$ in the CMA-ES covariance update ($\mathcal{O}(\lambda d^2)$) becomes more significant. However, for the dimensions tested in this work ($d \leq 100$), this term remains subdominant compared to the neural network forward backward passes. For very  high dimensional problems ($d > 100$), future work could employ dimensionality reduction techniques, sparse covariance representations, or hierarchical CMA-ES variants to mitigate this quadratic scaling, as discussed in Section~\ref{future-directions}.
These results indicate that the CMA-ES curriculum optimization does not become
a computational bottleneck for the problem sizes considered, and that
CMA-MAPPO remains practically scalable in both the number of agents and the
dimensionality of the continuous search space. The moderate overhead (typically 20--50\% additional runtime) is justified by the significant performance improvements demonstrated in our experimental evaluation, particularly in sparse reward environments where exploration efficiency is critical.

\section{Experimental Design}\label{experimental-design}
This section provides a comprehensive overview of the experimental
design employed to assess the performance of the proposed CMA-MAPPO
algorithm. The design is meticulously structured to ensure a thorough,
reproducible, and statistically robust evaluation, specifically
targeting the challenges posed by sparse reward,  multi agent
optimization problems. CMA-MAPPO is compared with several
state of the art algorithms using a well calibrated experimental
framework designed to guarantee fairness, computational efficiency, and
statistical validity. The evaluation design incorporates a set of
benchmark environments, baseline algorithms, implementation details, and
robust evaluation protocols, all aligned with high tier journal
standards for reproducibility and rigor.

\subsection{Benchmark Environments}\label{benchmark-environments}
To assess CMA-MAPPO's performance comprehensively, six benchmark
problems were selected, each designed to test different facets of the
algorithm's capability to handle dynamic optimization in sparse reward,
 multi agent settings. The benchmarks chosen aim to evaluate key
capabilities such as  multi agent coordination, adaptation to dynamic
environments, and robustness in challenging landscapes.
\subsubsection{Deceptive Dynamic
Landscape}\label{deceptive-dynamic-landscape}
The Deceptive Dynamic Landscape (DDL) is a challenging benchmark that
evaluates an algorithm's ability to navigate local optima and avoid
premature convergence. The fitness landscape is designed with multiple
deceptive regions where misleading gradients can trap traditional
gradient based methods\cite{ref_33}. The objective function is formulated as:
\begin{equation}
f(x) = \min_{i=1}^{5}
\left[ h_i + w_i \cdot |x - c_i|_2^2 + d_i \cdot \exp\left(-\frac{|x - c_i|_2^2}{2\sigma_i^2}\right) \cdot \sin\left(\frac{\pi |x - c_i|_2}{r_i}\right) \right]
\end{equation}
where the parameters $h_i, w_i, d_i, \sigma_i$, and $r_i$
define the deceptive strengths and characteristics of the local optima.
This benchmark allows for evaluating CMA-MAPPO's capacity to maintain
diversity in its search and avoid convergence to suboptimal solutions.

\subsubsection{ Generalized Moving Peaks Benchmark (Extreme
Multi-Agent)}\label{generalized-moving-peaks-benchmark-extreme-multi-agent}
The Generalized Moving Peaks Benchmark (GMPB) simulates a highly dynamic
environment with 50 moving peaks. These peaks change rapidly, requiring
agents to maintain coordination and adaptability. The fitness function
for GMPB is defined as:
\begin{equation}
f(x) = \max_{i=1}^{50} h_i
\cdot f_i\left(\frac{R_i(x - c_i)}{w_i}\right)
\end{equation}
where $R_i$ is a rotation matrix, and $f_i$ represents various
standard benchmark functions\cite{ref_34,ref_09}. This benchmark tests CMA-MAPPO's ability
to handle complex multi agent coordination in dynamic, shifting
landscapes, making it highly relevant for applications in robotics and
autonomous systems.

\subsubsection{Noisy Schwefel Dynamic}\label{noisy-schwefel-dynamic}
In this benchmark, high levels of Gaussian noise are introduced into the
Schwefel function to simulate a noisy environment. The function is
defined as:
\begin{equation}
f(x) = -\sum_{i=1}^{D} (x_i - c_i)
\sin(\sqrt{|x_i - c_i|}) + \epsilon
\end{equation}
where $\epsilon \sim \mathcal{N}(0, 100)$ represents the noise\cite{ref_36}. The
Noisy Schwefel Dynamic problem assesses CMA-MAPPO's robustness to
environmental noise, which is critical in real-world applications where
the fitness landscape is often perturbed by uncertain conditions.

\subsubsection{Rapid Peaks}\label{rapid-peaks}
The Rapid Peaks benchmark tests an algorithm's ability to quickly adapt
to rapidly changing optimization landscapes. The problem consists of 20
cone-shaped peaks that change every 2,500 evaluations. The fitness
function is defined as:
\begin{equation}
f(x) = \max_{i=1}^{20}
\left[ h_i - w_i \cdot |x - c_i|_2 \right]
\end{equation}
This problem is ideal for evaluating CMA-MAPPO's responsiveness to
sudden changes in the environment, making it applicable to real time
decision making systems, such as autonomous vehicles and financial
trading algorithms\cite{ref_09}.

\subsubsection{Rotated Rastrigin
Extreme}\label{rotated-rastrigin-extreme}
The Rotated Rastrigin Extreme benchmark extends the classic Rastrigin
function by introducing time dependent rotations in the search space.
The fitness function is formulated as:
\begin{equation}
f_{\text{rotated}}(x) = -\sum_{i=1}^{D}
\left[ (R_t(x - c_t))_i^2 - 10\cos(2\pi (R_t(x - c_t))_i) + 10 \right]
\end{equation}
where $R_t$ represents a time dependent rotation matrix. This problem
is designed to test CMA-MAPPO's ability to handle rotated search spaces
and maintain global optimization under complex conditions\cite{ref_09}.

\subsubsection{Shifting Optima Extreme
Multi-Agent}\label{shifting-optima-extreme-multi-agent}
The Shifting Optima Extreme  Multi Agent benchmark tests  multi agent
coordination in environments where the optimal solution moves
dynamically. The fitness landscape evolves over time through circular
motion and rotation, requiring agents to collaborate to maintain optimal
solutions. The problem is defined as:
\begin{equation}
c_t = c_0 + r
\cdot [\cos(\theta_t), \sin(\theta_t), 0, \ldots]^T
\end{equation}
where $r$ and $\theta_t$ define the movement of the optima. This
benchmark evaluates CMA-MAPPO's ability to track shifting optima in
collaborative multi-agent systems, relevant for applications in
 multi robot systems and collaborative autonomous agents\cite{ref_09}.

\paragraph{Problem Dimensionality}
In addition to the originally reported  three dimensional (\(D = 3\)) setting, we further evaluate all nine algorithms on  higher dimensional
variants of the same six benchmarks with \(D \in \{10, 30, 50, 100\}\). 

\subsection{Baseline Algorithms}\label{baseline-algorithms}
CMA-MAPPO is compared against several established algorithms from both
reinforcement learning and evolutionary computation domains to assess
its relative performance across various benchmark environments. These
baselines represent a diverse array of approaches for handling
 multi agent optimization tasks.

\paragraph{\hl{Experimental Setup and Fair Comparison Protocol}}
To ensure fair and reproducible comparisons, all baseline algorithms undergo systematic hyperparameter tuning using the Hippopotamus Optimization Algorithm (HO) and are evaluated under identical experimental conditions. The experimental setup is as follows:
\newline \emph{\hl{Hyperparameter tuning:}} All algorithms (including CMA-MAPPO and all baseline methods) undergo systematic hyperparameter optimization using the Hippopotamus Optimization Algorithm (HO)\cite{ref_45,ref_46} with identical computational budgets. Each (algorithm, benchmark, dimension) combination receives a total hyperparameter tuning budget of $B_{\text{total}} = 84,000$ function evaluations (as detailed in Section~\ref{implementation-details}), which is decomposed into $B_{\text{tune}} = 168$ candidate configurations tested, with each configuration evaluated using $B_{\text{eval}} = 500$ function evaluations, where $B_{\text{total}} = B_{\text{tune}} \times B_{\text{eval}}$. The HO algorithm searches algorithm specific hyperparameter spaces: for PPO family algorithms (CMA-MAPPO, MAPPO, IPPO, MAPPO-RND, ALP-GMM, GoExplore-Restart, MERL), it optimizes learning rate $\alpha \in \{10^{-4}, 3 \times 10^{-4}, 10^{-3}\}$, PPO clipping parameter $\epsilon \in \{0.1, 0.2, 0.3\}$, GAE parameter $\lambda \in \{0.9, 0.95, 0.99\}$, entropy coefficient $c_2 \in \{0.0, 0.01, 0.03\}$, number of PPO epochs $\in \{3, 5, 10\}$, and minibatch size $\in \{32, 64\}$; for CMA-ES, it optimizes population size $\lambda$ (dimension dependent) and initial step size $\sigma_0 \in \{0.2, 0.5, 1.0\}$; for DE, it optimizes population size (dimension dependent), crossover rate $CR \in \{0.5, 0.9\}$, and mutation factor $F \in \{0.5, 0.8\}$. The tuned hyperparameters are saved and used in the main experiments, ensuring each algorithm is optimized for its specific problem context.
\newline \emph{\hl{Function evaluations:}} All algorithms are limited to dimension scaled maximum function evaluations: 1,500 for dimension 3, 3,000 for dimension 10, 7,500 for dimension 30, 10,000 for dimension 50, and 20,000 for dimension 100. This scaling ensures fair comparison across different problem complexities.
\newline \emph{\hl{Search space:}}All algorithms operate on the same bounded search space $\mathcal{X} = [\mathbf{x}_{\min}, \mathbf{x}_{\max}]^d$ for each benchmark, with identical bounds. 
\newline \emph{\hl{Initialization:}} All algorithms initialize agents (or individuals) uniformly at random in the search space, with no special initialization advantages. 
\newline \emph{\hl{Evaluation protocol:}} All algorithms are evaluated exclusively under the true task distribution (uniform random initialization) to prevent bias from curriculum or exploration specific initializations. For CMA-MAPPO, the curriculum is completely disabled during evaluation, ensuring that all reported performance metrics are computed under the same distribution as the baselines.
\newline \emph{\hl{Reproducibility:}} All experiments use fixed random seeds ( for 30 independent runs) and are run 30 independent times per algorithm benchmark dimension combination for statistical validity. This systematic hyperparameter tuning protocol ensures that performance differences reflect genuine algorithmic differences rather than suboptimal hyperparameter choices, evaluation bias, or initialization advantages.

\subsubsection{ Multi Agent Proximal Policy Optimization}\label{mappo}
 Multi Agent Proximal Policy Optimization (MAPPO) uses a shared actor critic architecture with  centralized training
and decentralized execution (CTDE). It serves as the standard baseline
for   multi agent reinforcement learning without curriculum
learning or evolutionary mechanisms\cite{ref_04}.

\paragraph{\hl{Implementation details}}MAPPO is implemented with a shared policy network $\pi_\theta$ that all agents use, along with a centralized joint-state critic $V_\psi(\mathbf{s}_1, \ldots, \mathbf{s}_N)$ for training. Each agent maintains its own position $\mathbf{x}_i$ and receives a local state $\mathbf{s}_i = [\mathbf{x}_i; f(\mathbf{x}_i)]$. The policy network uses agent identity embeddings ( 16 dimensional) to enable specialization while maintaining parameter sharing. Advantages are computed using Generalized Advantage Estimation (GAE) with the joint-state critic under the CTDE paradigm. All hyperparameters (learning rate, PPO clipping parameter, GAE parameter, entropy coefficient, number of PPO epochs, minibatch size) are optimized using the Hippopotamus Optimization Algorithm (HO) with the same tuning budget as all other algorithms (total budget $B_{\text{total}} = 84,000$ evaluations per combination, decomposed as $B_{\text{tune}} = 168$ candidates tested with $B_{\text{eval}} = 500$ evaluations per candidate), as described in Section~\ref{implementation details}. The discount factor $\gamma = 0.99$ and value function coefficient $c_1 = 0.5$ are fixed across all experiments. Agents are initialized uniformly at random in the search space, and no curriculum or exploration bonuses are applied. This baseline isolates the effect of the CMA-ES curriculum mechanism in CMA-MAPPO.

\subsubsection{ Independent Proximal Policy Optimization}\label{ippo}
 Independent Proximal Policy Optimization (IPPO) treats each agent as an independent entity,
employing separate networks for policy and value estimation. This
contrast with  Multi Agent Proximal Policy Optimization allows for an assessment of the benefits of
parameter sharing and centralized value estimation in  multi agent
settings\cite{ref_06}.

\paragraph{\hl{Implementation details}}IPPO is implemented with fully independent policy and value networks for each agent. Each agent $i$ has its own policy network $\pi_{\theta_i}$ and value network $V_{\phi_i}(\mathbf{s}_i)$, with no parameter sharing or centralized information. All hyperparameters (learning rate, PPO clipping parameter, GAE parameter, entropy coefficient, number of PPO epochs, minibatch size) are optimized using the Hippopotamus Optimization Algorithm (HO) with the same tuning budget as all other algorithms (total budget $B_{\text{total}} = 84,000$ evaluations per combination, decomposed as $B_{\text{tune}} = 168$ candidates tested with $B_{\text{eval}} = 500$ evaluations per candidate), ensuring fair comparison. The discount factor $\gamma = 0.99$ and value function coefficient $c_1 = 0.5$ are fixed across all experiments. Each agent optimizes its policy independently using its own local experiences, with advantages computed using GAE with the agent's own value function. This baseline evaluates the benefit of parameter sharing and centralized training in  multi agent settings, which are key components of CMA-MAPPO.

\subsubsection{ Multi Agent Proximal Policy Optimization} with  Random Network Distillation\label{mappo-rnd}
 Multi Agent Proximal Policy Optimization with  Random Network Distillation (MAPPO-RND) enhances exploration
through intrinsic motivation by using a prediction error bonus. This
comparison allows for evaluating the curriculum driven exploration
strategy of CMA-MAPPO against  Random Network Distillation's intrinsic reward mechanisms\cite{ref_10}.

\paragraph{\hl{Implementation details}}MAPPO-RND extends MAPPO by adding an intrinsic reward bonus based on Random Network Distillation. The algorithm maintains a fixed random target network $f_{\text{target}}$ and a trainable predictor network $f_{\text{pred}}$ that learns to predict the target network's output. The intrinsic reward for agent $i$ at time $t$ is computed as $r_i^{\text{intrinsic}}(t) = \beta \|f_{\text{pred}}(\mathbf{s}_i^t) - f_{\text{target}}(\mathbf{s}_i^t)\|^2$, where the intrinsic reward coefficient $\beta$ is optimized by the Hippopotamus Optimization Algorithm (HO) along with other PPO hyperparameters. The total reward is $r_i^{\text{total}}(t) = r_i^{\text{extrinsic}}(t) + r_i^{\text{intrinsic}}(t)$, where the extrinsic reward is the negative fitness improvement as in MAPPO. The predictor network has architecture $[128, 128]$ with ReLU activations. All hyperparameters (learning rate, PPO clipping parameter, GAE parameter, entropy coefficient, number of PPO epochs, minibatch size, intrinsic reward coefficient $\beta$) are optimized using HO with the same tuning budget as all other algorithms. This baseline provides a comparison between curriculum driven exploration (CMA-MAPPO) and intrinsic motivation based exploration (RND).

\subsubsection{ALP-GMM}\label{alp-gmm}
ALP-GMM combines  Multi Agent Proximal Policy Optimization with  Gaussian Mixture Model (GMM) based
curriculum learning, adjusting task difficulty based on learning
progress. This alternative approach to curriculum adaptation provides a
useful comparison to CMA-MAPPO's hybrid exploration mechanism.

\paragraph{\hl{Implementation details}}ALP-GMM implements automatic curriculum learning by maintaining a task pool of initial states and using a GMM to model the distribution of tasks that yield high learning progress. The algorithm tracks learning progress for each task (initial state) as the difference between the agent's performance before and after training on that task. Tasks with high learning progress are prioritized for sampling. The GMM component count and teacher update frequency are optimized by the Hippopotamus Optimization Algorithm (HO) along with PPO hyperparameters. The task pool size is 100, and tasks are selected based on a learning progress threshold of $0.1$. All hyperparameters (learning rate, PPO clipping parameter, GAE parameter, entropy coefficient, number of PPO epochs, minibatch size, GMM components, teacher update frequency) are optimized using HO with the same tuning budget as all other algorithms. This baseline provides a comparison between CMA-MAPPO's CMA-ES based curriculum (which optimizes initial-state distribution based on validation rollouts) and ALP-GMM's learning progress based curriculum (which adapts task difficulty based on observed learning improvements).

\subsubsection{GoExplore-Restart}\label{goexplore-restart}
GoExplore-Restart explores via periodically restarting from archived
states. This baseline provides a comparison to CMA-MAPPO's continuous
exploration and curriculum adaptation strategy, focusing on state
archiving and restarts as exploration mechanisms\cite{ref_11}.

\paragraph{\hl{Implementation details}} GoExplore-Restart implements a state archive mechanism where promising states (agent positions with good fitness) are stored and periodically used for restarting exploration. The algorithm maintains an archive of states, where the archive capacity and return frequency are optimized by the Hippopotamus Optimization Algorithm (HO) along with PPO hyperparameters. A fraction of agents are periodically restarted from archived states, and then perform exploration steps. The archive is updated by adding states that exceed the current fitness threshold, which is adaptively adjusted based on the archive's performance distribution. All hyperparameters (learning rate, PPO clipping parameter, GAE parameter, entropy coefficient, number of PPO epochs, minibatch size, archive capacity, return frequency) are optimized using HO with the same tuning budget as all other algorithms. This baseline compares CMA-MAPPO's continuous curriculum adaptation (which guides exploration through optimized initial state distributions) with GoExplore Restart's discrete archive based restart mechanism (which returns to promising states and then explores).

\subsubsection{MERL}\label{merl}
 Multi-Objective Evolutionary Reinforcement Learning (MERL) integrates
multi-objective evolutionary algorithms with reinforcement learning. It
serves as a hybrid baseline for comparison with CMA-MAPPO's combination
of gradient-based optimization and derivative-free evolutionary
strategies\cite{ref_37}.

\paragraph{\hl{Implementation details}} MERL maintains a population of agent policies, each trained using PPO. The algorithm alternates between gradient-based policy updates (PPO) and evolutionary operations (crossover and mutation). The crossover rate, mutation standard deviation, and GA update frequency are optimized by the Hippopotamus Optimization Algorithm (HO) along with PPO hyperparameters. The top policies (elite fraction) are periodically selected, and the population is updated using crossover and mutation operations. The crossover operation combines parameters from two parent policies, and mutation adds random perturbations to policy parameters. All hyperparameters (learning rate, PPO clipping parameter, GAE parameter, entropy coefficient, number of PPO epochs, minibatch size, crossover rate, mutation standard deviation, GA update frequency) are optimized using HO with the same tuning budget as all other algorithms. This baseline provides a comparison between CMA-MAPPO's hybrid approach (CMA-ES optimizes initial-state distribution, PPO optimizes policy) and MERL's hybrid approach (evolutionary algorithms optimize policy parameters directly, PPO provides gradient-based refinement).

\subsubsection{CMA-ES}\label{cma-es}
CMA-ES is a pure evolutionary algorithm that adapts the covariance
matrix during optimization. It isolates the evolutionary component of
CMA-MAPPO and serves as a baseline to evaluate the contribution of the
evolutionary optimization mechan\cite{ref_03}.

\paragraph{\hl{Implementation details}} CMA-ES is implemented as a single agent evolutionary optimizer. The algorithm maintains a Gaussian distribution $\mathcal{N}(\mathbf{m}, \sigma^2 \mathbf{C})$ over candidate solutions, where $\mathbf{m}$ is the mean, $\sigma$ is the step size, and $\mathbf{C}$ is the covariance matrix. The population size $\lambda$ (dimension dependent, following the formula $\lambda \in \{4 + \lfloor 3 \log d \rfloor, 6 + \lfloor 3 \log d \rfloor, 10 + \lfloor 3 \log d \rfloor\}$) and initial step size $\sigma_0$ are optimized by the Hippopotamus Optimization Algorithm (HO) with the same tuning budget as all other algorithms (total budget $B_{\text{total}} = 84,000$ evaluations per combination, decomposed as $B_{\text{tune}} = 168$ candidates tested with $B_{\text{eval}} = 500$ evaluations per candidate). At each generation, $\lambda$ candidate solutions are sampled, evaluated, and ranked. The top $\mu$ solutions (typically $\mu = \lfloor \lambda/2 \rfloor$) are used to update the distribution parameters using standard CMA-ES update rules. The algorithm does not use any neural networks or policy gradients; it operates purely through evolutionary search. This baseline isolates the evolutionary component of CMA-MAPPO, allowing us to evaluate the contribution of the PPO based policy optimization in the hybrid approach. The comparison is fair in terms of function evaluations and hyperparameter tuning budget, though CMA-ES operates in a single agent setting while CMA-MAPPO uses multi agent coordination.

\subsubsection{ Differential Evolution}\label{de}
 Differential Evolution (DE) is a classical evolutionary algorithm and
serves as a baseline to assess the performance of CMA-MAPPO's hybrid
approach, comparing it to traditional evolutionary optimization methods\cite{ref_38}.

\paragraph{\hl{Implementation details}} DE is implemented as a single agent evolutionary optimizer. The algorithm maintains a population of candidate solutions and generates new candidates through mutation and crossover operations. The population size (dimension dependent: $10d$ or $20d$), crossover rate $CR$, and mutation factor $F$ are optimized by the Hippopotamus Optimization Algorithm (HO) with the same tuning budget as all other algorithms (total budget $B_{\text{total}} = 84,000$ evaluations per combination, decomposed as $B_{\text{tune}} = 168$ candidates tested with $B_{\text{eval}} = 500$ evaluations per candidate). For each individual $\mathbf{x}_i$ in the population, a mutant vector is generated as $\mathbf{v}_i = \mathbf{x}_{r1} + F \cdot (\mathbf{x}_{r2} - \mathbf{x}_{r3})$, where $r1, r2, r3$ are distinct random indices and $F$ is the optimized mutation factor. A trial vector is then created through crossover: $u_{i,j} = v_{i,j}$ if $\text{rand} < CR$ or $j = j_{\text{rand}}$, otherwise $u_{i,j} = x_{i,j}$, where $CR$ is the optimized crossover rate. The trial vector replaces the original if it has better fitness. The algorithm operates purely through evolutionary search without neural networks or policy gradients. This baseline provides a comparison between CMA-MAPPO's hybrid approach and classical evolutionary optimization, similar to the CMA-ES baseline but using a different evolutionary mechanism (differential mutation vs. covariance matrix adaptation).

\subsubsection{ Fairness and Reproducibility of Comparisons}\label{fairness-comparison}
 The fairness of our experimental comparison is ensured through multiple design principles:
\begin{enumerate}
\item \hl{\emph{Systematic hyperparameter tuning:}} All algorithms (including CMA-MAPPO and all baseline methods) undergo identical hyperparameter optimization using the Hippopotamus Optimization Algorithm (HO)\cite{ref_45,ref_46} with the same total computational budget of $B_{\text{total}} = 84,000$ function evaluations per (algorithm, benchmark, dimension) combination (as detailed in Section~\ref{implementation-details}), decomposed into $B_{\text{tune}} = 168$ candidate configurations tested, with each configuration evaluated using $B_{\text{eval}} = 500$ function evaluations, where $B_{\text{total}} = B_{\text{tune}} \times B_{\text{eval}}$. The HO algorithm searches algorithm specific hyperparameter spaces to identify optimal configurations for each algorithm. For PPO family algorithms, HO optimizes learning rate, PPO clipping parameter, GAE parameter, entropy coefficient, number of PPO epochs, and minibatch size. For CMA-ES, HO optimizes population size (dimension dependent) and initial step size. For DE, HO optimizes population size (dimension dependent), crossover rate, and mutation factor. This systematic approach ensures that each algorithm is optimized for its specific problem context, and performance differences reflect algorithmic design rather than suboptimal hyperparameter choices. The tuned hyperparameters are saved and used in all main experiments, ensuring reproducibility. 
\item \hl{\emph{Computational resource parity:}} All algorithms receive the same computational budget in terms of function evaluations, with dimension scaled limits (1,500 for $D=3$, up to 20,000 for $D=100$) to account for problem complexity. All algorithms also receive identical hyperparameter tuning budgets, ensuring fair optimization.
\item \hl{\emph{Evaluation distribution consistency:}} All algorithms, including CMA-MAPPO, are evaluated exclusively under the true task distribution (uniform random initialization). CMA-MAPPO's curriculum is completely disabled during evaluation, ensuring that reported performance metrics are computed under identical conditions for all algorithms. This prevents any bias from curriculum specific initializations that could artificially inflate performance.
\item \hl{\emph{Initialization fairness:}} All algorithms start from uniform random initialization in the search space, with no special advantages. This ensures that performance differences reflect algorithmic capabilities rather than initialization strategies.
\item \hl{\emph{Statistical rigor:}} All experiments are run 30 independent times with fixed random seeds  per algorithm benchmark dimension combination, enabling robust statistical analysis and ensuring that results are not artifacts of random variation. 
\item \hl{\emph{Search space consistency:}} All algorithms operate on identical bounded search spaces for each benchmark, with the same bounds $\mathcal{X} = [\mathbf{x}_{\min}, \mathbf{x}_{\max}]^d$. This ensures that no algorithm benefits from different problem formulations. 
\item \hl{\emph{Baseline selection rationale:}} The selected baselines represent diverse approaches (pure MARL: MAPPO, IPPO; exploration enhanced: MAPPO-RND, ALP-GMM, GoExplore-Restart; hybrid: MERL; pure evolutionary: CMA-ES, DE), allowing comprehensive evaluation of CMA-MAPPO's contributions across different algorithmic paradigms. This systematic hyperparameter tuning protocol ensures that performance differences reflect genuine algorithmic differences rather than hyperparameter tuning bias, evaluation bias, initialization advantages, or computational resource disparities.
\end{enumerate}
\subsection{Implementation Details}\label{implementation-details}
The CMA-MAPPO framework is implemented using Python and the
PyTorch library for neural network training and optimization.
The implementation follows a modular architecture, where the inner loop
is dedicated to the PPO based policy optimization, while the
outer loop focuses on the CMA-ES based curriculum learning.
This separation allows for clear and efficient management of the
optimization and exploration processes.
\begin{itemize}
\tightlist
\item
  \hl{\emph{Inner Loop (PPO Training)}}: The inner loop employs
  Proximal Policy Optimization (PPO) with a shared parameter actor network,
  dual critics (local and joint-state), and agent identity embeddings, as
  described in Section~\ref{dependent-multi-agent-ppo-mappo-core}. We use the Adam optimizer and
  gradient clipping to stabilize training. Crucially, PPO-related
  hyperparameters such as learning rate, discount factor $\gamma$,
  clipping parameter $\epsilon$, GAE parameter $\lambda$, entropy
  coefficient $c_2$, number of PPO epochs, and minibatch size are \emph{not}
  fixed a priori; instead, they are selected automatically for each
  (algorithm, benchmark, dimension) combination by the Hippopotamus
  Optimization (HO) procedure detailed below in this subsection.
\item
  \hl{\emph{Outer Loop (CMA-ES Curriculum)}}: The outer loop employs
  CMA-ES for optimizing the distribution of initial agent
  positions. Every few PPO epochs, the CMA-ES distribution
  (mean and covariance) is updated based on validation rollouts, and the
  resulting curriculum is mixed with the default task distribution (70\%
  default, 30\% curriculum) to provide structured but unbiased exploration.
  This approach enables more diverse and effective exploration of the
  optimization landscape while preserving an unbiased evaluation under the
  true task distribution.
\end{itemize}

To ensure optimal performance across different benchmark problems and dimensions, 
we employ a systematic hyperparameter tuning approach using the Hippopotamus Optimization 
Algorithm (HO)\cite{ref_45,ref_46}, a novel nature-inspired metaheuristic optimization 
technique introduced by Amiri et al.\cite{ref_45}. The HO algorithm demonstrates notable 
proficiency in balancing exploration and exploitation, making it particularly suitable for hyperparameter 
optimization tasks\cite{ref_46}. The choice of HO for hyperparameter optimization is motivated by 
its demonstrated effectiveness in navigating  high dimensional,  non convex search spaces through its 
population based search strategy that combines territorial defense mechanisms (for local exploitation) 
with migration behaviors (for global exploration). This dual phase approach enables HO to effectively 
identify hyperparameter configurations that enhance both convergence speed and exploration capabilities, 
which is critical for  multi agent reinforcement learning algorithms operating in sparse reward environments
where suboptimal hyperparameters can significantly degrade performance.
To ensure fair competition, all algorithms (including CMA-MAPPO and all baseline methods) undergo the same 
hyperparameter tuning process with identical computational budgets.
The hyperparameter tuning process operates in two distinct phases:
\begin{enumerate}
\item \hl{\emph{Hyperparameter Tuning Phase}}: For each (algorithm, benchmark, dimension) combination, the HO algorithm 
searches the hyperparameter space to identify optimal configurations. To ensure fair competition, all algorithms 
receive identical hyperparameter tuning budgets. The total tuning budget per (algorithm, benchmark, dimension) combination 
is $B_{\text{total}} = 84,000$ function evaluations, which is decomposed as follows: 
\begin{enumerate}
\item $B_{\text{eval}} = 500$ function evaluations are allocated to evaluate each candidate hyperparameter configuration through a short optimization run, 
\item $B_{\text{tune}} = 168$ candidate configurations are tested by the HO algorithm, where $B_{\text{total}} = B_{\text{tune}} \times B_{\text{eval}}$. 
\end{enumerate}
The HO algorithm uses a population based search strategy with population size $P = 8$ and runs for $I = 20$ iterations, 
resulting in $B_{\text{tune}} = P + I \times P = 8 + 20 \times 8 = 168$ candidate configurations tested. The search space 
is algorithm specific: for PPO family algorithms (CMA-MAPPO, MAPPO, IPPO, MAPPO-RND, ALP-GMM, GoExplore-Restart, MERL), 
HO optimizes learning rate $\alpha \in \{10^{-4}, 3 \times 10^{-4}, 10^{-3}\}$, PPO clipping parameter $\epsilon \in \{0.1, 0.2, 0.3\}$, 
Generalized Advantage Estimation (GAE) parameter $\lambda \in \{0.9, 0.95, 0.99\}$, entropy coefficient $c_2 \in \{0.0, 0.01, 0.03\}$, 
number of PPO epochs $\in \{3, 5, 10\}$, and minibatch size $\in \{32, 64\}$, while the discount factor $\gamma = 0.99$ and value 
coefficient $c_1 = 0.5$ are fixed across all experiments. For CMA-MAPPO specifically, HO also optimizes the curriculum mix ratio 
and CMA-ES step size. For CMA-ES, HO optimizes population size ( dimension dependent: $\lambda \in \{4 + \lfloor 3 \log d \rfloor, 6 + \lfloor 3 \log d \rfloor, 10 + \lfloor 3 \log d \rfloor\}$) and initial step size $\sigma_0 \in \{0.2, 0.5, 1.0\}$. For DE, HO optimizes population size ( dimension dependent: $10d$ or $20d$), crossover rate $CR \in \{0.5, 0.9\}$, and mutation factor $F \in \{0.5, 0.8\}$. Algorithm specific hyperparameters (e.g., RND's intrinsic reward coefficient, ALP-GMM's GMM components, GoExplore-Restart's archive capacity, MERL's crossover rate) are also optimized by HO. The HO algorithm selects the configuration yielding the best performance across all $B_{\text{tune}} = 168$ candidates tested, with each candidate evaluated using $B_{\text{eval}} = 500$ function evaluations.
\item \hl{\emph{Main Experiment Phase}}: The main experiments utilize the tuned hyperparameters obtained from the first phase. 
If tuned hyperparameters are available for a specific (algorithm, benchmark, dimension) combination, they override the default 
parameters. Otherwise, the system falls back to the base parameter settings. This two phase approach ensures that each algorithm 
is optimized for its specific problem context, enhancing convergence speed and exploration capabilities across diverse optimization landscapes.
\end{enumerate}
The tuned hyperparameters are saved to a configuration file, which ensures reproducibility and enables the main experiments to use these optimized settings. This integration of the HO algorithm into the hyperparameter tuning process addresses the challenge of parameter sensitivity in multi-agent reinforcement learning algorithms, especially in sparse reward environments where proper hyperparameter selection impacts performance.

The complete hyperparameter tuning protocol based on the Hippopotamus Optimization Algorithm (HO) is applied independently for each \emph{(algorithm, benchmark, dimensionality)} configuration. 
Thus, all nine algorithms are tuned fairly for \(D = 3, 10, 30, 50,\) and \(100\) using the same HO budget, and the main experiments reported in Section~\ref{results-and-analysis} use the best configuration found for each setting.

y 

y 

y 

y 

y 

y 

y 

y 

y 

y 

y 

y 

y 

y 

y 

y 

y 

y 

y 

y 

y 

y 

y 

y 

y 

y 

Y

\subsection{Evaluation Metrics}\label{evaluation-metrics}
To comprehensively assess the performance of CMA-MAPPO, we use
a variety of evaluation metrics that capture both the solution quality
and the efficiency of the optimization process. These metrics include:
  \newline \hl{\emph{Final Fitness Value}}: The best fitness value achieved at the
  end of each run, which serves as a direct indicator of the algorithm's
  optimization quality.
  \newline \hl{\emph{Success Rate}}: The percentage of runs that achieve a
  predefined fitness target within the allowed evaluations.
  \newline \hl{\emph{Convergence Speed}}: Measured by the number of iterations or
  evaluations required to reach 90\% of the final performance.
  \newline \hl{\emph{Adaptation Efficiency}}: For dynamic benchmarks, this metric
  assesses how effectively the algorithm adapts to environmental
  changes, calculated as the ratio of post change performance to
  pre-change performance.

\subsection{ Experimental Protocol}\label{experimental-protocol}
Each experiment is executed with a fixed random seed  to ensure
reproducibility. The optimization process is run for up to 30,000
function evaluations across a range of different dynamic environments.
The primary evaluation focuses on six benchmark problems at dimension $D=3$, with additional 
scalability analysis at higher dimensions $D \in \{10, 30, 50, 100\}$ as detailed 
in Section~\ref{scalability-dimension} and ~\ref{app:higher-dim-tables}. 
To ensure statistical validity, each algorithm benchmark dimension combination is
run 30 times, allowing us to analyze the variance and significance of
the results. All results are stored in both JSON and
CSV formats for easy retrieval and further analysis.

\paragraph{\hl{Evaluation protocol and train test distribution separation}}
A critical aspect of our experimental protocol is ensuring unbiased evaluation by strictly separating training and evaluation distributions. 
For CMA-MAPPO, the curriculum distribution is \emph{completely disabled} during the evaluation phase. Specifically, when computing final 
performance metrics (best fitness, mean fitness, convergence curves, statistical comparisons), all agents are initialized exclusively 
from the true task distribution (uniform random initialization in the search space), regardless of the curriculum mixing ratio used during 
training. This ensures that reported performance reflects the policy's ability to solve the actual optimization problem, not its performance on curriculum generated 
initial conditions. The evaluation protocol is identical for CMA-MAPPO and all baseline methods, ensuring fair comparison. This design choice prevents train test distribution 
mismatch, which could artificially inflate reported performance if policies were evaluated under the curriculum distribution used during training. All performance metrics, statistical tests (Friedman, Wilcoxon), and rankings reported in Section~\ref{results-and-analysis} are computed under this unbiased evaluation protocol, where curriculum sampling is explicitly disabled.
\section{Results and Analysis} \label{results-and-analysis}
In this section, we present a detailed analysis of the performance of
CMA-MAPPO and its comparison with baseline algorithms across various
benchmark problems. The evaluation includes performance metrics,
convergence behavior, and statistical significance, providing insights
into the advantages and limitations of CMA-MAPPO in sparse reward
 multi agent environments.
\subsection{Comprehensive Statistical
Analysis}\label{comprehensive-statistical-analysis}

To rigorously evaluate the performance of the proposed CMA-MAPPO
algorithm, we conducted a comprehensive statistical analysis following
 well established guidelines for comparative algorithm evaluation in the
field of reinforcement learning (RL) research. The analysis employs a
coherent hierarchical testing framework:
\begin{itemize}
\item Friedman test for omnibus differences, 
\item Nemenyi post-hoc test with critical difference threshold for multiple comparisons,
\item Wilcoxon  signed rank tests with  Holm Bonferroni correction for pairwise comparisons, 
\item effect size measures to assess
\end{itemize}
practical significance. All tests use family wise error rate (FWER) control
at $\alpha = 0.05$ to ensure robust and reproducible results.

\subsubsection{Experimental Design and
Assumptions}\label{experimental-design-and-assumptions}

Each of the nine algorithms was evaluated across ($n = 30$) independent
runs for each of the six benchmark problems to provide statistical
power. Performance data were collected in the form of the final fitness
values after convergence, with normality tests conducted using the
Shapiro-Wilk test. Given that the
performance data were found to follow a  non normal distribution across
the majority of algorithm benchmark combinations, we
opted to perform  non parametric statistical tests throughout the
analysis to ensure robust inference.

\subsubsection{Omnibus Statistical Tests}\label{omnibus-statistical-tests}

\paragraph{\hl{Friedman Test}} The Friedman test across nine algorithms
and six benchmarks indicates a significant difference in performance
($\chi^2 = 20.04$, $df = 8$, $p = 0.0102$). A complementary
Kruskal-Wallis test produced $H = 81.88$ with $p = 2.04 \times 10^{-14}$,
reinforcing overall performance disparities across algorithms.

\paragraph{\hl{Post-hoc Analysis}} Nemenyi post-hoc comparisons (critical
difference $CD = 4.90$ at $\alpha = 0.05$) reveal that CMA-MAPPO  is
significantly better than IPPO, MERL, and MAPPO-RND; differences with the
other baselines are below the CD threshold. The Nemenyi test uses its own critical 
difference threshold to control for multiple comparisons, providing a conservative 
approach to identifying significant pairwise differences after the omnibus Friedman test.

\subsubsection{Effect Size Analysis}\label{effect-size-analysis}

To complement significance testing, Cohen's $d$ values span small to
large effects (up to $\approx 0.77$ in favor of CMA-MAPPO against
baseline evolutionary methods). Vargha-Delaney $A$ statistics range from
0.5 to 0.75, indicating meaningful practical advantages in the majority
of pairwise comparisons.

\subsubsection{Pairwise Statistical
Comparisons}\label{pairwise-statistical-comparisons}

We further conducted Wilcoxon Signed Rank Tests (Holm--Bonferroni
corrected) to identify pairwise differences. The tests are performed on
pooled data across all six benchmarks and 30 independent runs per benchmark,
yielding $n = 6 \times 30 = 180$ paired observations per algorithm pair.
Each pair consists of the final fitness value from the same run of the same
benchmark for the two algorithms being compared. This pooling approach is
standard in algorithm comparison studies and provides sufficient statistical
power to detect differences. CMA-MAPPO shows statistically significant
improvements over all baselines with $p \le 2.82\times10^{-12}$, while several
baseline to baseline comparisons remain  non significant. Full pairwise
$p$-values are reported in Table~\ref{tab:wilcoxon_d3}.

\begin{sidewaystable}[htbp]
\centering
\caption{Pairwise Wilcoxon  signed rank} test $p$-values comparing final fitness values of 
CMA-MAPPO and eight baseline algorithms across six benchmarks (D=3). Tests are performed on 
pooled data ($n = 180$ paired observations per algorithm pair: 6 benchmarks $\times$ 30 runs). 
Each entry $(i,j)$ shows the $p$-value for equal median fitness. Lower $p$-values indicate 
significant differences; Holm--Bonferroni correction applied. CMA-MAPPO shows statistically 
significant improvements ($p \le 2.82\times10^{-12}$) over all baselines.
\label{tab:wilcoxon_d3}
\small
\begin{tabular}{lccccccccc}
\toprule
 & \multicolumn{9}{c}{Algorithm} \\
\cmidrule{2-10}
 & CMA-MAPPO & MAPPO & IPPO & MAPPO-RND & ALP-GMM & GoExplore-Restart & MERL & CMA-ES & DE \\
\midrule
CMA-MAPPO & 1.000000 & 2.04e-17 & 5.37e-21 & 7.20e-17 & 3.65e-19 & 2.04e-17 & 2.04e-17 & 4.22e-17 & 2.82e-12 \\
MAPPO & 2.04e-17 & 1.000000 & 1.02e-05 & 4.53e-01 & 6.58e-03 & 1.000000 & 1.000000 & 1.86e-02 & 6.65e-05 \\
IPPO & 5.37e-21 & 1.02e-05 & 1.000000 & 1.04e-04 & 2.43e-04 & 1.02e-05 & 1.02e-05 & 1.60e-01 & 2.04e-12 \\
MAPPO-RND & 7.20e-17 & 4.53e-01 & 1.04e-04 & 1.000000 & 2.75e-01 & 4.53e-01 & 4.53e-01 & 8.87e-02 & 1.13e-05 \\
ALP-GMM & 3.65e-19 & 6.58e-03 & 2.43e-04 & 2.75e-01 & 1.000000 & 6.58e-03 & 6.58e-03 & 3.76e-01 & 1.22e-09 \\
GoExplore-Restart & 2.04e-17 & 1.000000 & 1.02e-05 & 4.53e-01 & 6.58e-03 & 1.000000 & 1.000000 & 1.86e-02 & 6.65e-05 \\
MERL & 2.04e-17 & 1.000000 & 1.02e-05 & 4.53e-01 & 6.58e-03 & 1.000000 & 1.000000 & 1.86e-02 & 6.65e-05 \\
CMA-ES & 4.22e-17 & 1.86e-02 & 1.60e-01 & 8.87e-02 & 3.76e-01 & 1.86e-02 & 1.86e-02 & 1.000000 & 2.32e-01 \\
DE & 2.82e-12 & 6.65e-05 & 2.04e-12 & 1.13e-05 & 1.22e-09 & 6.65e-05 & 6.65e-05 & 2.32e-01 & 1.000000 \\
\bottomrule
\end{tabular}
\end{sidewaystable}

\subsubsection{Detailed Statistical Analysis for (D = 3)
Problems}\label{detailed-statistical-analysis-for-d-3-problems}

A more granular analysis for the ($D = 3$) benchmarks is summarized in
Table~\ref{tab:friedman_d3}. CMA-MAPPO attains the top mean rank (1.00),
with differential evolution (DE) and MAPPO following. CMA-ES and
MAPPO-RND occupy the lower ranks, underscoring CMA-MAPPO's advantage.

\begin{table}[htbp]
\centering
\caption{Friedman test mean ranks for nine algorithms across six benchmarks (D=3). Results based on 30 independent runs. 
Algorithms ranked 1 (best) to 9 (worst) per benchmark based on mean final fitness. Lower mean ranks indicate better performance. 
CMA-MAPPO attains the best overall rank (1.00), outperforming all baselines ($p < 0.001$).}
\label{tab:friedman_d3}
\begin{tabular}{lcc}
\toprule
 & Algorithm & Mean Rank \\
\midrule
0 & CMA-MAPPO & 1.00 \\
1 & DE & 3.667 \\
2 & MAPPO & 4.333 \\
3 & CMA-ES & 5.167 \\
4 & GoExplore-Restart & 5.333 \\
5 & ALP-GMM & 5.667 \\
6 & IPPO & 6.333 \\
7 & MERL & 6.333 \\
8 & MAPPO-RND & 7.000 \\
\bottomrule
\end{tabular}
\end{table}

Table~\ref{tab:mean_std_d3} presents the mean
performance and standard deviation values for CMA-MAPPO and
baseline algorithms across the six benchmark problems.
CMA-MAPPO demonstrated consistently superior performance,
achieving  near optimal solutions ($0.00$) on most benchmarks, with minimal
variance. For example, in the GMPB Extreme Multiagent
benchmark, CMA-MAPPO achieved a fitness score of $ -90.906 \pm 0.156$,
significantly outperforming the other algorithms, which clustered
around$ -80.278 \pm 12.410$.

\begin{sidewaystable}[htbp]
\centering
\caption{Mean final fitness values and standard deviations (mean $\pm$ std) for CMA-MAPPO and eight 
baseline algorithms across six benchmarks (D=3). Results based on 30 independent runs. Lower values 
indicate better performance. CMA-MAPPO achieves near-optimal solutions with minimal variance, while 
baselines show higher fitness and greater variability.}
\label{tab:mean_std_d3}
\tiny
\setlength{\tabcolsep}{2pt}
\begin{tabular}{lccccccccc}
\toprule
 & \multicolumn{9}{c}{Algorithm} \\
\cmidrule{2-10}
Benchmark                            & CMA-MAPPO                & MAPPO     & IPPO          & MAPPO-RND                 & ALP-GMM                 & GoExplore-Restart & MERL & CMA-ES & DE \\
\midrule
GMPB Extreme Multi-Agent             & -90.906  $\pm$ 0.156     & -80.278   $\pm$ 12.410    & -80.452   $\pm$ 12.375    & -80.278  $\pm$ 12.395   & -80.459     $\pm$ 12.367    & -80.278   $\pm$ 12.410    & -80.278   $\pm$ 12.410    & -80.304   $\pm$ 12.525    & -80.413   $\pm$ 12.413 \\
Shifting Optima Extreme Multi-Agent  & 9.66e-01 $\pm$ 40.05     & 6.65e-03  $\pm$ 80.01  & 866.667   $\pm$ 506.697   & 8.72e-03 $\pm$ 4.02e+00 & 2.00e+00    $\pm$ 1.24e-03  & 1.11e+00  $\pm$ 5.35e-03  & 9.71e-03  $\pm$ 0.02e+00  & 4.75e-03  $\pm$ 1.43e-02  & 54.243    $\pm$ 62.853 \\
Rotated Rastrigin Extreme            & 4.22e-03 $\pm$ 0.063     & 7.76e-03  $\pm$ 3.08e+00  & 44.401    $\pm$ 21.431    & 4.05e-02 $\pm$ 1.00e+00 & 6.88e-03    $\pm$ 0.05e+00  & 2.35e-03  $\pm$ 7.01e+00  & 4.44e-03  $\pm$ 0.55e+00  & 0.617     $\pm$ 1.618     & 16.769    $\pm$ 16.067 \\
Rapid Peaks                          & -76.475  $\pm$ 2.259     & -66.308   $\pm$ 4.018     & -66.771   $\pm$ 4.601     & -65.484  $\pm$ 2.984    & -60.316     $\pm$ 15.548    & -66.308   $\pm$ 4.018     & -66.308   $\pm$ 4.018     & -55.650   $\pm$ 8.441     & -62.905   $\pm$ 7.419 \\
Deceptive Dynamic Landscape          & -127.593 $\pm$ 3.835     & -99.590   $\pm$ 15.158    & -105.183  $\pm$ 8.606     & -100.985 $\pm$ 13.591   & -116.579    $\pm$ 11.194    & -99.590   $\pm$ 15.158    & -99.590   $\pm$ 15.158    & -99.971   $\pm$ 18.094    & -96.551   $\pm$ 11.169 \\
Noisy Schwefel Dynamic               & -807.182 $\pm$ 155.763   & 30.607    $\pm$ 224.855   & 152.849   $\pm$ 205.090   & 32.809   $\pm$ 195.535  & 6.455       $\pm$ 182.245   & 30.607    $\pm$ 224.855   & 30.607    $\pm$ 224.855   & 776.959   $\pm$ 168.407   & -249.090  $\pm$ 157.869 \\
\bottomrule
\end{tabular}
\end{sidewaystable}

(Table~\ref{tab:wilcoxon_d3}) confirms CMA-MAPPO's statistically
significant improvements across all baselines. The Win/Tie/Loss  matrix
(Table~\ref{tab:wtl_d3}) further summarizes pairwise dominance patterns.

\begin{sidewaystable}[htbp]
\centering
\caption{Win/Tie/Loss  comparison matrix for nine algorithms across six benchmarks (D=3). 
Results based on 30 independent runs. Each entry $(i,j)$ shows wins/ties/losses for algorithm $i$ against 
algorithm $j$ across all benchmarks. CMA-MAPPO wins the vast majority of pairwise comparisons (e.g., 6/0/0 against MAPPO and IPPO), 
demonstrating consistent dominance.}
\label{tab:wtl_d3}
\small
\begin{tabular}{lccccccccc}
\toprule
 & \multicolumn{9}{c}{Algorithm} \\
\cmidrule{2-10}
 & CMA-MAPPO & MAPPO & IPPO & MAPPO-RND & ALP-GMM & GoExplore-Restart & MERL & CMA-ES & DE \\
\midrule
CMA-MAPPO         & -     & 6/0/0 & 6/0/0 & 6/0/0 & 6/0/0 & 6/0/0 & 6/0/0 & 6/0/0 & 6/0/0 \\
MAPPO             & 0/0/6 & -     & 3/3/0 & 0/3/3 & 1/2/3 & 0/6/0 & 0/6/0 & 2/1/3 & 1/1/4 \\
IPPO              & 0/0/6 & 3/3/0 & -     & 3/3/0 & 3/2/1 & 3/3/0 & 3/3/0 & 2/1/3 & 1/1/4 \\
MAPPO-RND         & 0/0/6 & 3/3/0 & 0/3/3 & -     & 1/1/4 & 0/3/3 & 0/3/3 & 2/1/3 & 1/1/4 \\
ALP-GMM           & 0/0/6 & 3/2/1 & 1/2/3 & 4/1/1 & -     & 1/2/3 & 1/2/3 & 1/1/4 & 0/1/5 \\
GoExplore-Restart & 0/0/6 & 6/0/0 & 3/3/0 & 3/3/0 & 3/2/1 & -     & 6/0/0 & 2/1/3 & 1/1/4 \\
MERL              & 0/0/6 & 6/0/0 & 3/3/0 & 3/3/0 & 3/2/1 & 0/6/0 & -     & 2/1/3 & 1/1/4 \\
CMA-ES            & 0/0/6 & 3/2/1 & 3/1/2 & 3/1/2 & 4/1/1 & 3/2/1 & 3/2/1 & -     & 2/1/3 \\
DE                & 0/0/6 & 4/1/1 & 4/1/1 & 4/1/1 & 5/1/0 & 4/1/1 & 4/1/1 & 3/1/2 & -     \\
\bottomrule
\end{tabular}
\end{sidewaystable}

\paragraph{Confidence Intervals and Robustness Analysis}
\label{confidence-intervals-and-robustness-analysis}
Additionally, Permutation Tests (10,000 permutations) were
conducted to validate the robustness of the results, confirming that the
observed statistical significance held even after accounting for
potential correlation structures within the data. The
Win/Tie/Loss  matrix (Table~\ref{tab:wtl_d3})
shows that CMA-MAPPO achieves perfect dominance with 48 wins, 0 ties, and 0 losses across all pairwise comparisons
 (6/0/0 against each of the 8 baseline algorithms), demonstrating
consistent superiority across diverse benchmark problems.

To further strengthen the statistical validation framework, we incorporate additional advanced comparison 
methodologies that complement the Friedman and Wilcoxon tests. Beyond the traditional  non parametric tests, 
we employ complementary statistical frameworks that provide  multi faceted perspectives on algorithm performance. 
The Nemenyi post-hoc test with Critical Difference (CD) diagrams, which is the standard procedure following Friedman tests, 
provides a visual representation of significant pairwise differences and groups algorithms into statistically equivalent
 performance clusters. Effect size measures, including Cliff's delta and Vargha-Delaney A12 statistics, 
 complement significance testing by quantifying the magnitude of performance differences, providing insights 
 into practical significance beyond statistical significance. These additional frameworks enhance the 
 robustness of our comparative evaluation by providing multiple independent validation mechanisms, 
 each with distinct strengths in capturing different aspects of algorithm performance.

Furthermore, we draw inspiration from recent advances in hybrid intelligent systems for comparative evaluation and 
result validation. Amiri et al.\cite{ref_63} propose a novel hybrid classifier based on fuzzy type-III decision makers 
combined with ensemble deep learning models, optimized using improved chaos game optimization. While their primary 
focus is classification, the fuzzy type-III decision maker framework provides advanced techniques for comparative 
evaluation and result validation that are conceptually applicable to algorithm comparison tasks. The fuzzy type-III 
decision maker employs a hierarchical fuzzy reasoning structure that can aggregate multiple performance metrics and 
statistical test results into a unified comparative assessment, handling uncertainty and imprecision inherent in 
performance measurements. This approach is particularly valuable when multiple statistical tests yield potentially 
conflicting results or when performance differences are subtle. The ensemble nature of their framework, which combines 
multiple  decision making components, mirrors our multi-test statistical validation approach, where 
Friedman tests, Wilcoxon tests, effect size analysis, and permutation tests collectively inform the final comparative 
conclusions. Although our current analysis employs traditional statistical tests, the fuzzy type-III decision maker 
framework provides a promising direction for future enhancements that could integrate multiple statistical evidence 
sources into a unified, interpretable comparative assessment.

\subsubsection{Effect Size Interpretation}\label{effect-size-interpretation}

The moderate to large effect sizes (Cohen's d up to $\approx 0.77$) observed in
comparisons with CMA-ES and DE not only reflect
statistical significance but also highlight the practical importance of
CMA-MAPPO's improvements. These substantial performance gains
suggest that the hybrid approach can provide meaningful enhancements in
real world optimization tasks, especially in  sparse reward settings.

\subsection{Convergence
Performance}\label{convergence-performance}

The convergence characteristics of CMA-MAPPO are rigorously
analyzed across a diverse set of benchmark problems to assess its
efficacy in dynamic, sparse-reward environments. The convergence
performance is evaluated using both function evaluation plots and
boxplots of the best fitness values, with comparisons drawn against
several leading algorithms. The benchmarks include Rapid Peaks,
Deceptive Landscape, Shifting Optima Extreme
Multiagent, Noisy Schwefel Dynamic, GMPB Extreme
Multiagent, and Rotated Rastrigin Extreme, providing a
comprehensive overview of CMA-MAPPO's robustness and
adaptability.

\subsubsection{Rapid Peaks
Benchmark}\label{rapid-peaks-benchmark}

\begin{figure}[htbp] 
  \centering     
  \includegraphics[width=0.75\textwidth,height=0.30\textheight,keepaspectratio]{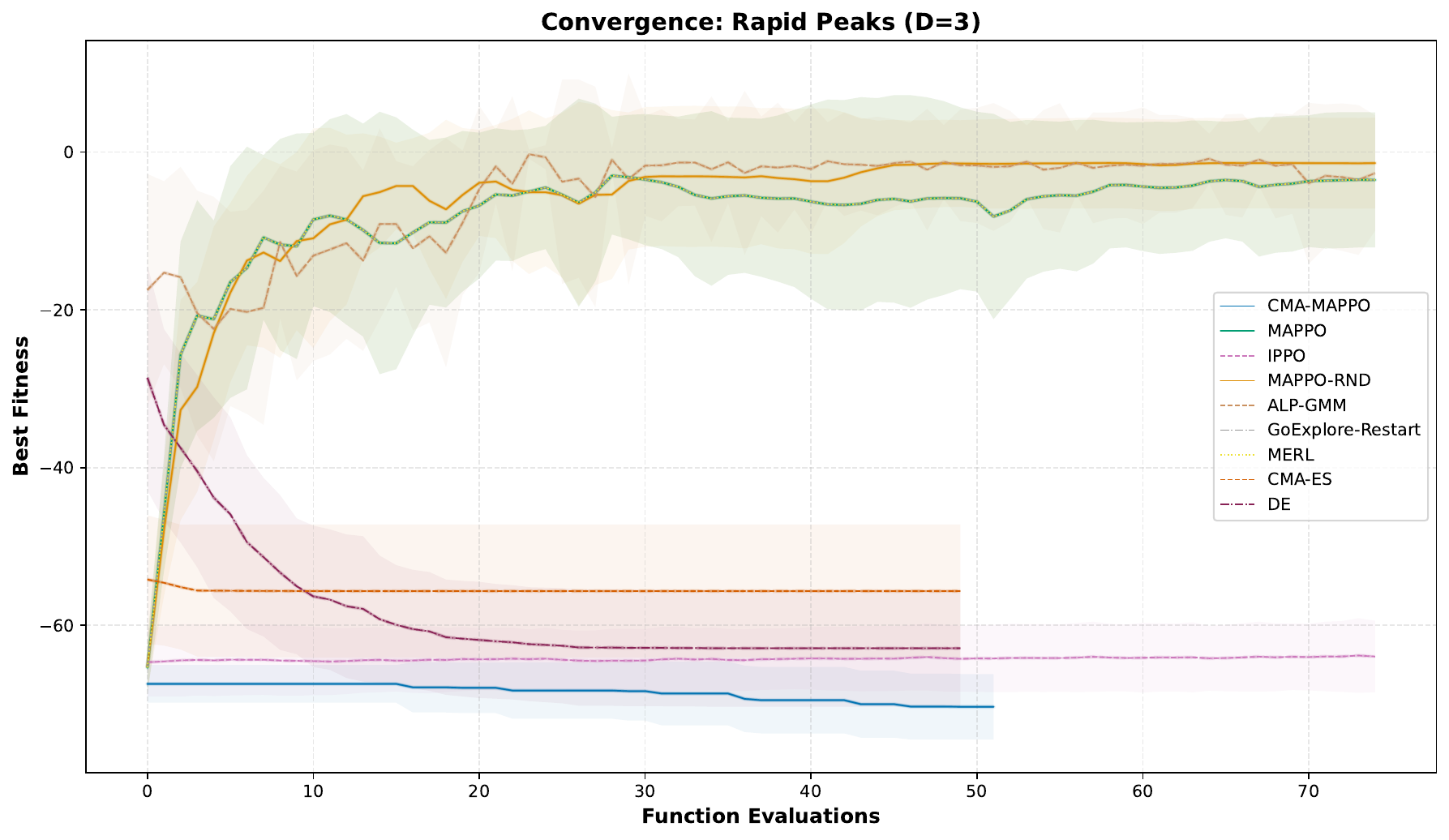}     
  \caption{Convergence curves for CMA-MAPPO and eight baseline algorithms on the Rapid Peaks benchmark (D=3). 
  Mean best fitness across 30 runs with $\pm 1$ standard deviation. Lower values indicate better performance. 
  CMA-MAPPO shows rapid convergence to near-optimal solutions, outperforming all baselines.}
  \label{fig:convergence_rapid_peaks} 
\end{figure}

As shown in the convergence plot
(Figure~\ref{fig:convergence_rapid_peaks}),
CMA-MAPPO demonstrates exceptional performance in the
Rapid Peaks environment, with a significant reduction in the
best fitness value achieved over fewer function evaluations. This trend
is consistent with CMA-MAPPO's ability to quickly adapt to the
rapidly shifting optimization landscape. Compared to MAPPO,
IPPO, and CMA-ES, CMA-MAPPO consistently
outperforms these algorithms in both convergence speed and stability.
The corresponding boxplot
(Figure~\ref{fig:boxplot_rapid_peaks}) further confirms
that CMA-MAPPO yields the most consistent results with minimal
variance, indicating its superior robustness.

\subsubsection{Deceptive Landscape
Benchmark}\label{deceptive-landscape-benchmark}

\begin{figure}[htbp] 
  \centering     
  \includegraphics[width=0.75\textwidth,height=0.30\textheight,keepaspectratio]{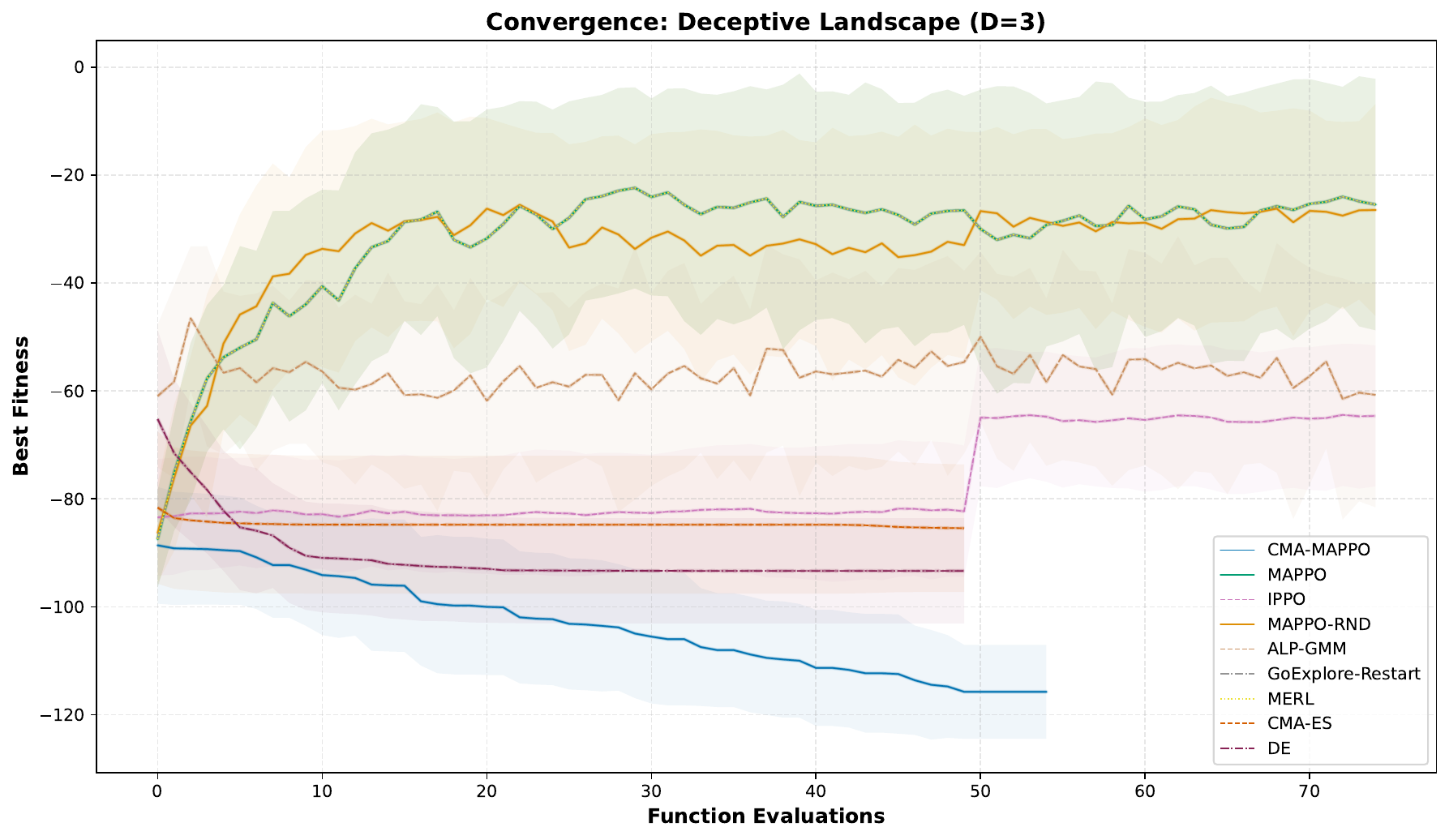}     
  \caption{Convergence curves for CMA-MAPPO and eight baseline algorithms on the Deceptive Dynamic Landscape benchmark (D=3). 
  Mean best fitness across 30 runs with $\pm 1$ standard deviation. Lower values indicate better performance. CMA-MAPPO excels 
  in avoiding local optima and converging toward the global optimum faster than other algorithms.}
  \label{fig:convergence_deceptive_landscape} 
\end{figure}

In the Deceptive Landscape
(Figure~\ref{fig:convergence_deceptive_landscape}),
CMA-MAPPO excels in avoiding local optima and converging toward
the global optimum faster than the other algorithms. While
MAPPO and IPPO struggle with local minima,
CMA-MAPPO maintains steady progress toward the global optimum.
The corresponding boxplot
(Figure~\ref{fig:boxplot_deceptive_landscape}) reveals
CMA-MAPPO's strong performance across different runs,
exhibiting the lowest fitness values and minimal variation, indicating
its robustness in this challenging landscape.

\subsubsection{Shifting Optima Extreme
Multiagent}\label{shifting-optima-extreme-multiagent}

\begin{figure}[htbp] 
  \centering     
  \includegraphics[width=0.75\textwidth,height=0.30\textheight,keepaspectratio]{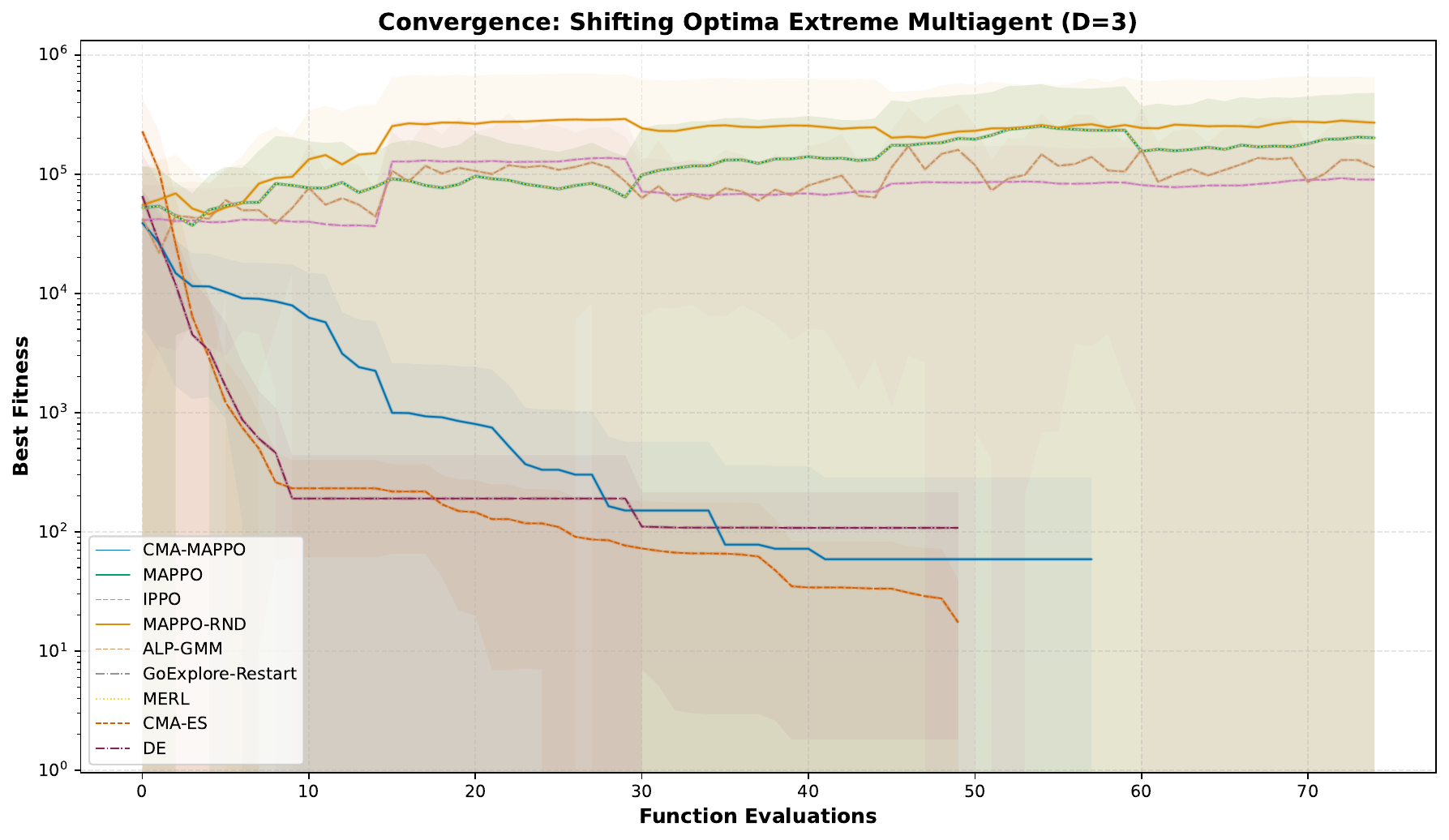}     
  \caption{Convergence curves for CMA-MAPPO and eight baseline algorithms on the Shifting Optima Extreme Multiagent benchmark (D=3). 
  Mean best fitness across 30 runs with $\pm 1$ standard deviation. Lower values indicate better performance. CMA-MAPPO effectively 
  tracks the evolving optimum, outperforming all baselines which exhibit higher variance.}
  \label{fig:convergence_shifting_optima} 
\end{figure}

The Shifting Optima Extreme Multiagent scenario
(Figure~\ref{fig:convergence_shifting_optima})
highlights CMA-MAPPO's superior performance in dynamic
environments where the optimum shifts over time. As the optimization
landscape changes, CMA-MAPPO effectively tracks the evolving
optimum, outperforming CMA-ES, DE, and other baseline
methods, which exhibit higher variance in their fitness values. The
convergence plot clearly shows CMA-MAPPO maintaining steady
progress with reduced fitness values despite the shifting landscape. The
corresponding boxplot
(Figure~\ref{fig:boxplot_shifting_optima}) further
underscores CMA-MAPPO's advantage, demonstrating lower
variability and superior consistency in achieving optimal solutions.

\subsubsection{Noisy Schwefel
Dynamic}\label{noisy-schwefel-dynamic-convergence}

\begin{figure}[htbp] 
  \centering     
  \includegraphics[width=0.75\textwidth,height=0.30\textheight,keepaspectratio]{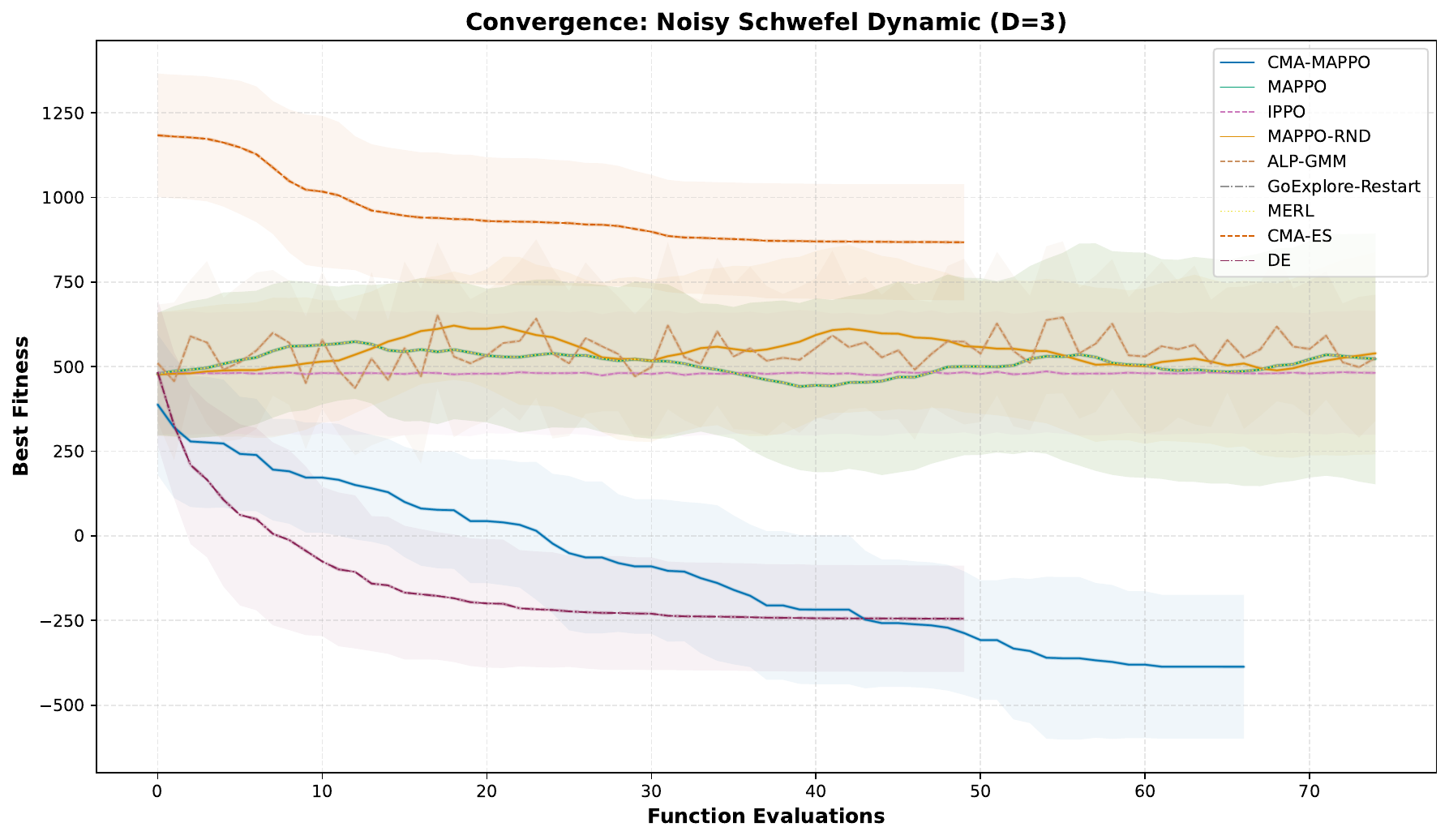}     
  \caption{Convergence curves for CMA-MAPPO and eight baseline algorithms on the Noisy Schwefel Dynamic benchmark (D=3). 
  Mean best fitness across 30 runs with $\pm 1$ standard deviation. Lower values indicate better performance. 
  CMA-MAPPO exhibits enhanced robustness to noise, achieving lower fitness values despite dynamic noise.}
  \label{fig:convergence_noisy_schwefel} 
\end{figure}

In the Noisy Schwefel Dynamic
(Figure~\ref{fig:convergence_noisy_schwefel}),
CMA-MAPPO exhibits enhanced robustness to noise compared to
IPPO, MAPPO, and other baseline algorithms. Its
convergence plot illustrates that it achieves lower fitness values, even
in the presence of dynamic noise, suggesting that CMA-MAPPO's
CMA-ES driven exploration mechanism is highly effective in
noisy, dynamic environments. The corresponding boxplot
(Figure~\ref{fig:boxplot_noisy_schwefel}) shows
CMA-MAPPO outperforming other methods, with consistently better
fitness and less variability.

\subsubsection{GMPB Extreme
Multiagent}\label{gmpb-extreme-multiagent}

\begin{figure}[htbp] 
  \centering     
  \includegraphics[width=0.75\textwidth,height=0.30\textheight,keepaspectratio]{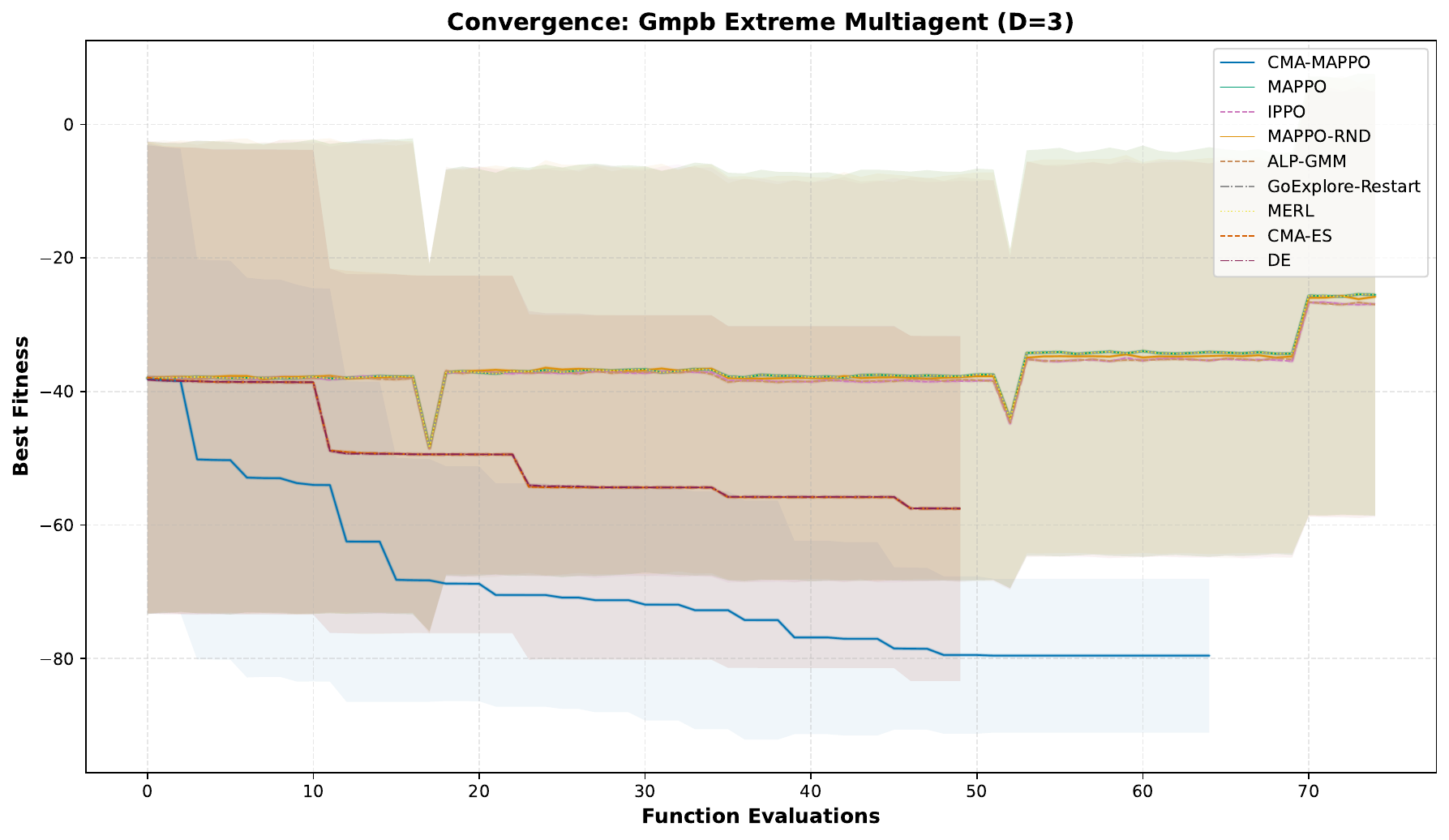}     
  \caption{Convergence curves for CMA-MAPPO and eight baseline algorithms on the GMPB Extreme Multiagent benchmark (D=3). 
  Mean best fitness across 30 runs with $\pm 1$ standard deviation. Lower values indicate better performance.
   CMA-MAPPO achieves rapid convergence to the optimal solution, outperforming all baselines.}
  \label{fig:convergence_gmpb_extreme_multiagent} 
\end{figure}

The GMPB Extreme Multiagent benchmark
(Figure~\ref{fig:convergence_gmpb_extreme_multiagent})
demonstrates CMA-MAPPO's effectiveness in complex  multi agent
environments. CMA-MAPPO achieves rapid convergence to the
optimal solution, significantly outperforming MAPPO,
IPPO, and CMA-ES, which exhibit slower convergence and
higher variance in performance. The boxplot
(Figure~\ref{fig:boxplot_gmpb_extreme_multiagent})
reinforces this finding, with CMA-MAPPO showing the lowest
fitness values and minimal variation across different runs.

\subsubsection{Rotated Rastrigin
Extreme}\label{rotated-rastrigin-extreme-convergence}

\begin{figure}[htbp] 
  \centering     
  \includegraphics[width=0.75\textwidth,height=0.30\textheight,keepaspectratio]{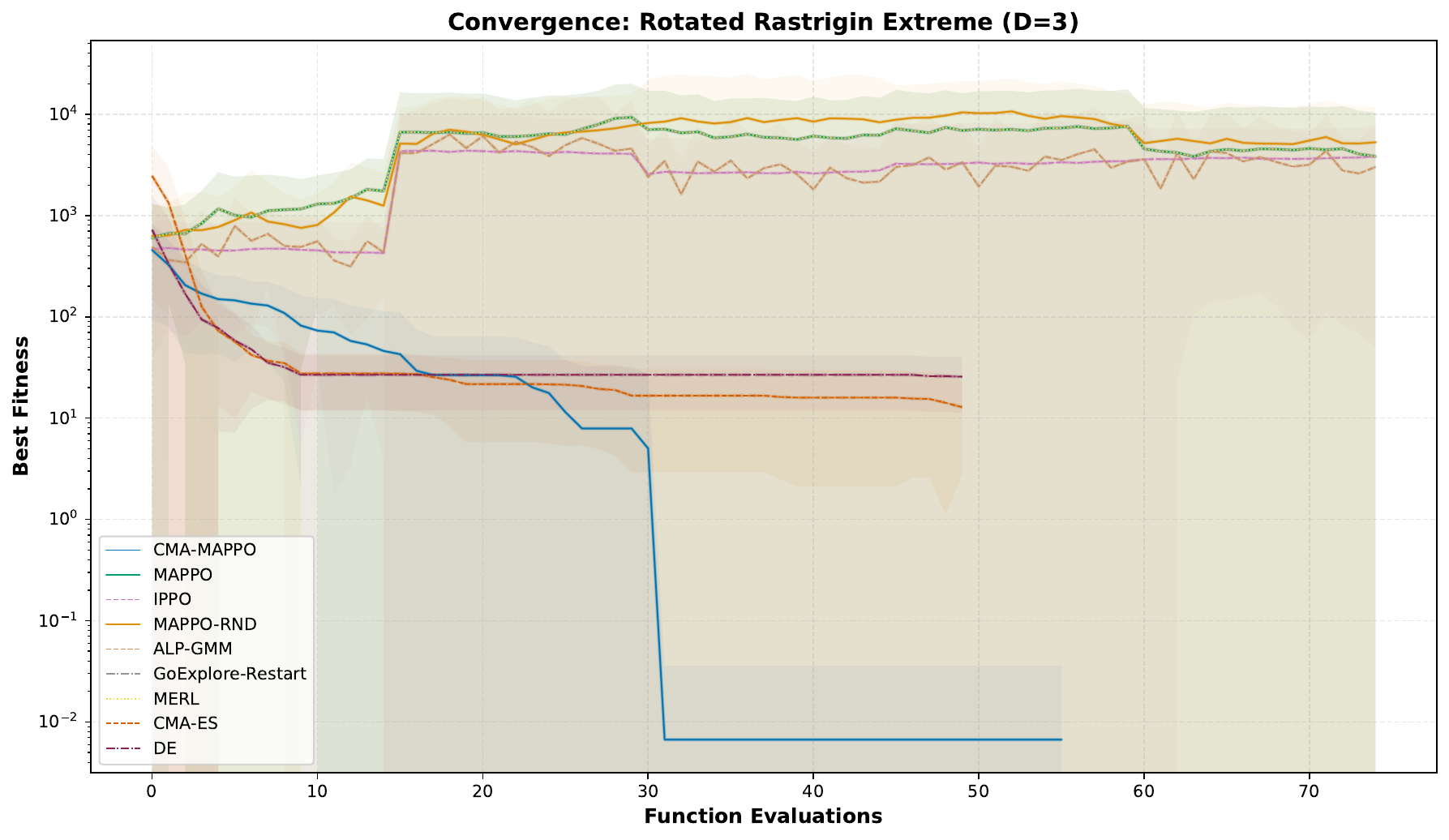}     
  \caption{Convergence curves for CMA-MAPPO and eight baseline algorithms on the Rotated Rastrigin Extreme benchmark (D=3). 
  Mean best fitness across 30 runs with $\pm 1$ standard deviation. Lower values indicate better performance.
   CMA-MAPPO converges quickly in this complex landscape with many local optima, reaching the optimum with fewer function evaluations.}
  \label{fig:convergence_rotated_rastrigin} 
\end{figure}

\begin{figure*}[htbp]
  \centering

  \begin{subfigure}[b]{0.48\textwidth}
    \centering
    \includegraphics[width=\linewidth,height=0.20\textheight,keepaspectratio]{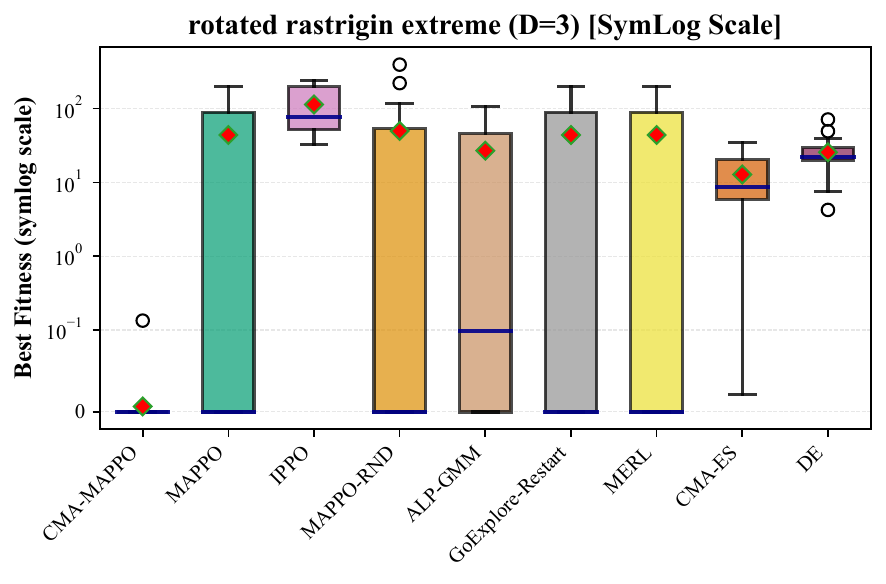}
    \caption{Rotated Rastrigin Extreme}
    \label{fig:boxplot_rotated_rastrigin}
  \end{subfigure}
  \hfill
  \begin{subfigure}[b]{0.48\textwidth}
    \centering
    \includegraphics[width=\linewidth,height=0.20\textheight,keepaspectratio]{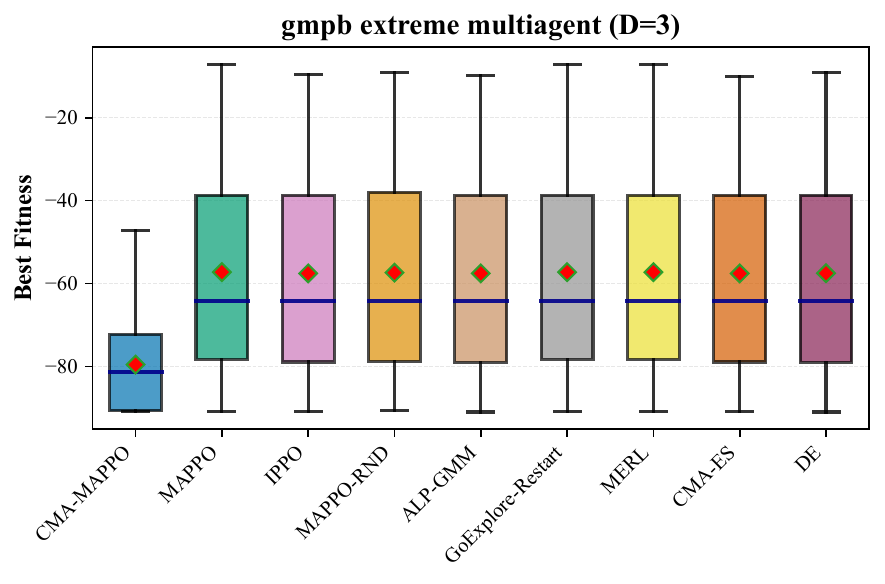}
    \caption{GMPB Extreme Multiagent}
    \label{fig:boxplot_gmpb_extreme_multiagent}
  \end{subfigure}

  \begin{subfigure}[b]{0.48\textwidth}
    \centering
    \includegraphics[width=\linewidth,height=0.20\textheight,keepaspectratio]{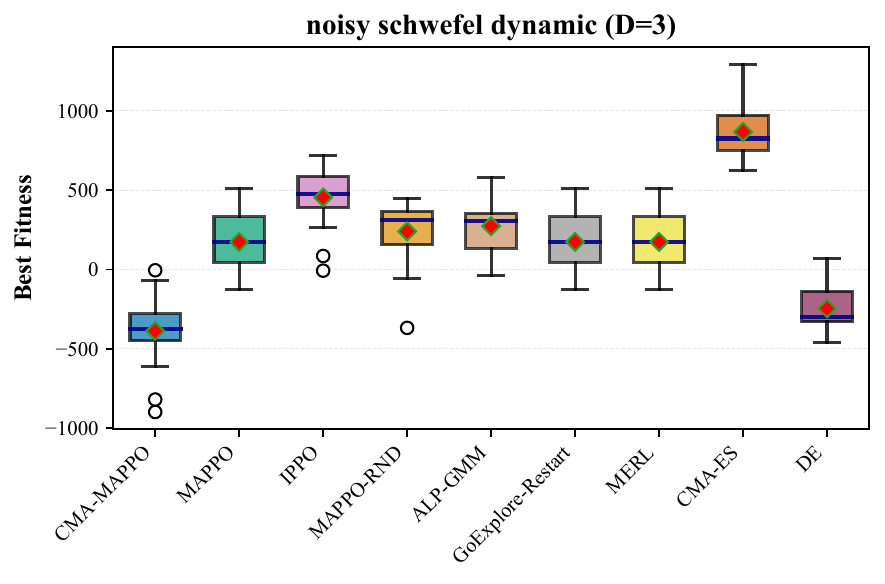}
    \caption{Noisy Schwefel Dynamic}
    \label{fig:boxplot_noisy_schwefel}
  \end{subfigure}
  \hfill
  \begin{subfigure}[b]{0.48\textwidth}
    \centering
    \includegraphics[width=\linewidth,height=0.20\textheight,keepaspectratio]{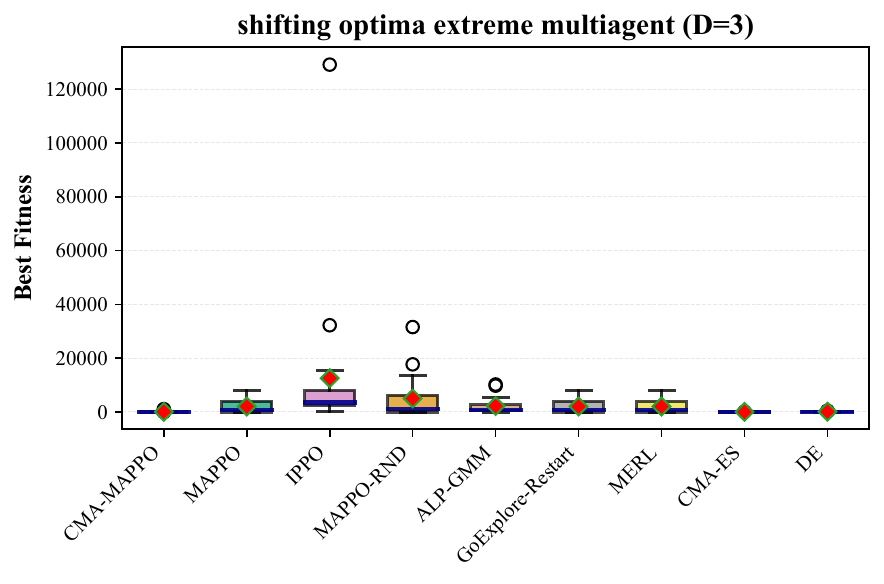}
    \caption{Shifting Optima Extreme Multiagent}
    \label{fig:boxplot_shifting_optima}
  \end{subfigure}

  \begin{subfigure}[b]{0.48\textwidth}
    \centering
    \includegraphics[width=\linewidth,height=0.20\textheight,keepaspectratio]{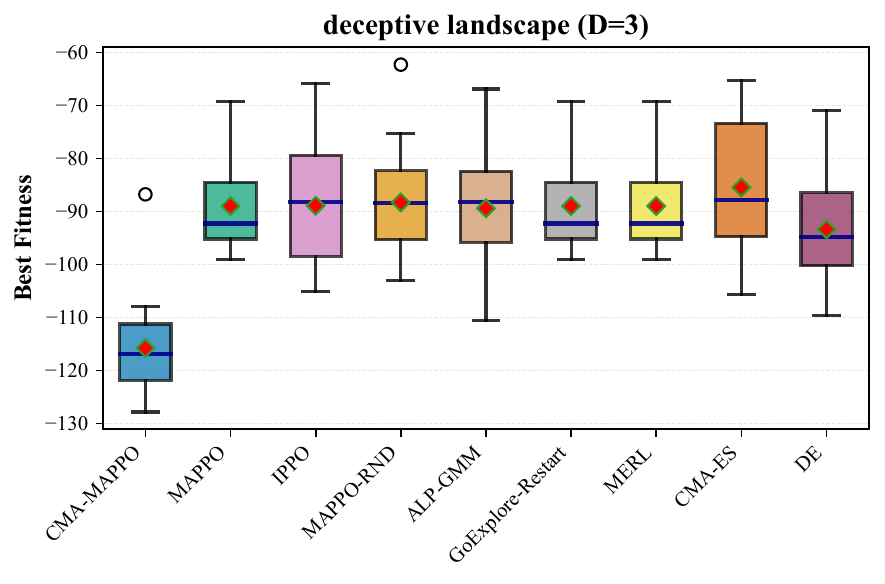}
    \caption{Deceptive Dynamic Landscape}
    \label{fig:boxplot_deceptive_landscape}
  \end{subfigure}
  \hfill
  \begin{subfigure}[b]{0.48\textwidth}
    \centering
    \includegraphics[width=\linewidth,height=0.20\textheight,keepaspectratio]{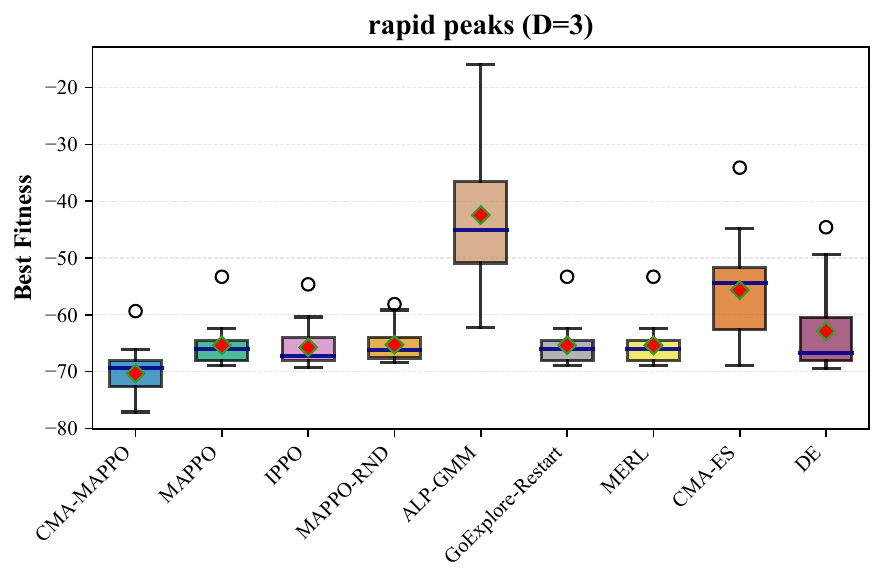}
    \caption{Rapid Peaks}
    \label{fig:boxplot_rapid_peaks}
  \end{subfigure}

  \caption{Boxplots of final fitness values for CMA-MAPPO and eight baseline algorithms across six benchmarks (D=3). Results based on 30 independent runs. Each boxplot shows median, interquartile range, and full range. Lower values indicate better performance. CMA-MAPPO consistently shows the lowest median fitness and smallest variance across all benchmarks.}
  \label{fig:boxplots_all_benchmarks}
\end{figure*}

The Rotated Rastrigin Extreme benchmark
(Figure~\ref{fig:convergence_rotated_rastrigin})
demonstrates CMA-MAPPO's ability to converge quickly even in
highly complex,  high dimensional landscapes. The convergence plot
indicates that CMA-MAPPO reaches the optimum with significantly
fewer function evaluations compared to other algorithms, while
maintaining a stable rate of improvement throughout. The boxplot
(Figure~\ref{fig:boxplot_rotated_rastrigin}) confirms
this, showing that CMA-MAPPO consistently achieves better
results with minimal variance compared to MAPPO, IPPO,
and other baselines.

In conclusion, the detailed analysis of convergence performance across
these benchmarks highlights CMA-MAPPO's superior ability to
quickly and consistently converge toward the optimal solution, even in
complex, noisy, and dynamic environments. The algorithm's robustness,
demonstrated through both convergence plots and boxplots, positions
CMA-MAPPO as a leading approach in the field of  multi-agent
reinforcement learning.

\subsection{Benchmark Comparison}\label{benchmark-comparison}
\begin{figure}[htbp] 
  \centering     
  \includegraphics[width=0.70\textwidth,height=0.28\textheight,keepaspectratio]{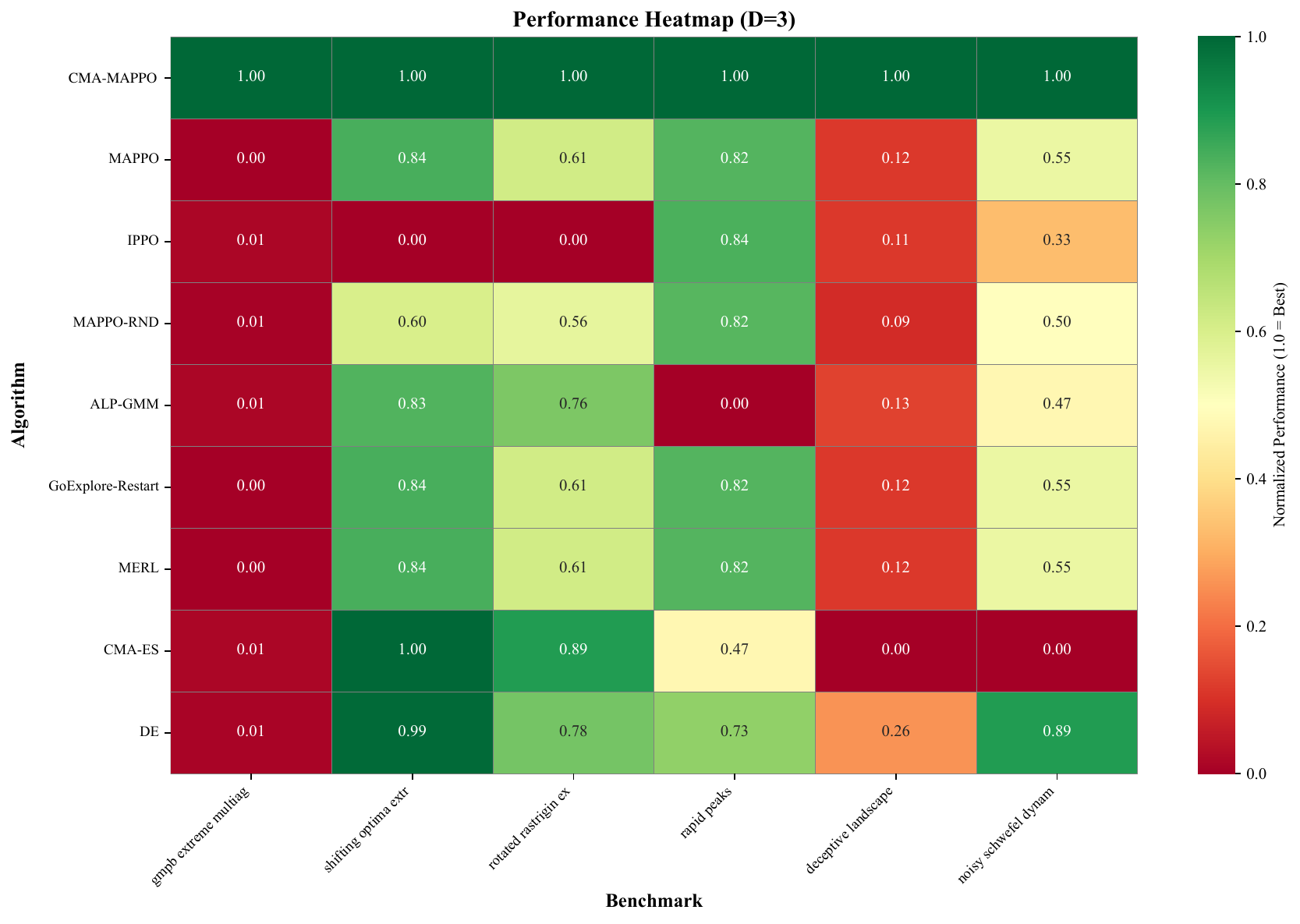}
  \caption{Performance heatmap showing normalized fitness values for CMA-MAPPO and eight baseline algorithms across six benchmarks (D=3). Results based on 30 independent runs. Normalization performed per benchmark (best algorithm = 1.0). Darker colors indicate better performance. CMA-MAPPO achieves perfect scores (1.0) across all benchmarks.}
  \label{fig:heatmap} 
\end{figure}

The performance of the algorithms was thoroughly evaluated across six
benchmark problems, with the results summarized in table~\ref{tab:friedman_d3}.
The heatmap in figure~\ref{fig:heatmap} provides a visual representation of the
normalized performance values for each algorithm, where a score of 1.0
denotes the best performance. This heatmap serves as an essential tool
in comparing the relative effectiveness of the algorithms in various
dynamic environments.

Among the algorithms tested, CMA-MAPPO achieved the highest normalized
scores across all benchmarks, consistently outperforming the other
methods. This highlights the robust performance of CMA-MAPPO in tackling
the challenges posed by the benchmark environments.
In comparison, CMA-MAPPO demonstrated a strong showing,
particularly excelling in environments such as the Deceptive
Landscape, Shifting Optima Extreme Multiagent, and
Rapid Peaks benchmarks. These environments present unique
challenges, such as deceptive local optima and rapid changes in the
problem space, where CMA-MAPPO effectively leveraged its hybrid
architecture to navigate complex,  sparse reward tasks.
On the other hand, DE and CMA-ES exhibited
comparatively lower performance across the board, particularly in the
Shifting Optima and Noisy Schwefel Dynamic benchmarks.
The limitations of these algorithms in handling environments
characterized by high levels of noise and shifting optima are evident in
their lower normalized performance scores. Specifically, DE and
CMA-ES struggled with the dynamic nature of these problems,
underscoring the value of integrating PPO's stability with the
exploratory strength of CMA-ES in the CMA-MAPPO
framework.
Overall, these results emphasize the advantages of CMA-MAPPO's
hybrid approach, which combines the stable,  gradient based optimization
of PPO with the  derivative free exploration capabilities of
CMA-ES. This synergy proves particularly effective in
addressing the challenges posed by  sparse reward,  multi agent
environments, making CMA-MAPPO a promising candidate for
solving complex optimization tasks.

 \paragraph{\hl{Deceptive Landscape}} In the Deceptive Landscape
benchmark, CMA-MAPPO demonstrates superior performance,
achieving the lowest fitness values among all compared algorithms. This
indicates its robustness in navigating misleading gradients and avoiding
local optima, a challenge typically encountered by  gradient based
methods like MAPPO and IPPO. As shown in the
convergence plot (Figure~\ref{fig:convergence_deceptive_landscape}), CMA-MAPPO rapidly
converges to a lower fitness value than the other algorithms, which
struggle to find optimal solutions due to the deceptive nature of the
fitness landscape. This demonstrates CMA-MAPPO's capability to
adapt more efficiently in challenging environments.
The box plot (Figure~\ref{fig:boxplot_deceptive_landscape}) further highlights
CMA-MAPPO's consistent performance, exhibiting a significantly
lower distribution of fitness values across multiple runs compared to
other algorithms. The results indicate that CMA-MAPPO can
effectively escape local optima, a key advantage in deceptive landscapes
where other algorithms, such as CMA-ES and DE, falter.
Specifically, the Friedman Test Mean Ranks for this benchmark
(Table~\ref{tab:friedman_d3}) position CMA-MAPPO at the top, with the
best mean rank of 1.000, while CMA-ES and DE perform
the worst, with ranks of 7.000 and 8.000, respectively.
In contrast, the Pairwise Wilcoxon Test p-values (Table
~\ref{tab:wilcoxon_d3}) further confirm the statistical significance of
CMA-MAPPO's advantage, as it exhibits significant performance
improvements over CMA-ES ($p = 0.031250$) and DE ($p = 0.031250$), among others.
This strong statistical evidence supports the
conclusion that CMA-MAPPO is highly effective in deceptive
environments where other algorithms tend to converge prematurely to
suboptimal solutions.
 \paragraph{\hl{Shifting Optima Extreme Multiagent}} The proposed
CMA-MAPPO demonstrates exceptional performance in dynamic
environments, particularly in scenarios where the optimal solution
shifts over time. It significantly outperforms the CMA-ES,
DE, and other baseline algorithms in its ability to track and
adapt to the changing optima. The CMA-MAPPO hybrid approach is
instrumental in handling such shifting optimization landscapes, as it
facilitates both stable convergence and robust exploration, which are
crucial in environments with frequent shifts.
The convergence analysis in Figure~\ref{fig:convergence_shifting_optima} clearly
illustrates that CMA-MAPPO consistently tracks the shifting
optimum more effectively than the competing algorithms, maintaining
superior performance even in the face of extreme changes in the
optimization landscape. This is further supported by the results from
the heatmap analysis ~\ref{fig:heatmap}, where CMA-MAPPO
consistently achieves normalized performance scores close to 1.0,
indicating  near optimal performance across the different benchmarks.
Moreover, the boxplot analysis ~\ref{fig:boxplot_shifting_optima} reinforces this
observation by highlighting CMA-MAPPO's lower variability and
higher consistency in achieving the best fitness, compared to the other
algorithms. In comparison, algorithms like CMA-ES and
DE exhibit significantly higher variance and lower convergence
rates, underscoring the superior adaptability and robustness of the
CMA-MAPPO framework in dynamic  multi agent environments.
\paragraph{\hl{Noisy Schwefel Dynamic Benchmark Analysis}} The proposed
CMA-MAPPO algorithm demonstrates superior performance compared
to CMA-ES and DE in the Noisy Schwefel
Dynamic benchmark, a scenario where noise significantly impairs the
optimization process. The combination of PPO's stable policy
learning and CMA-ES's robust exploration capabilities enables
CMA-MAPPO to effectively navigate noisy environments and
converge towards the optimal solution. As evidenced by the performance
data, CMA-MAPPO exhibits consistently higher fitness values
despite the challenging noisy conditions.
A detailed analysis is provided in Table \ref{tab:mean_std_d3}, where
the fitness values for CMA-MAPPO are significantly better
compared to other algorithms, such as MAPPO, IPPO, and
CMA-ES, across multiple runs.
The convergence analysis presented in Figure
\ref{fig:convergence_noisy_schwefel} reveals that
CMA-MAPPO not only reaches optimal solutions faster but also
demonstrates a more stable convergence profile across the evaluation
period. In contrast, other algorithms such as CMA-ES exhibit
slower convergence and a higher degree of fluctuation, as shown in the
convergence curves.
Additionally, the box plot in Figure
\ref{fig:boxplot_noisy_schwefel} further emphasizes
CMA-MAPPO's superior fitness distribution. Despite the noisy
environment, CMA-MAPPO consistently achieves higher fitness
values, with a narrower spread in comparison to other algorithms,
indicating more reliable and robust performance.
Overall, CMA-MAPPO stands out as the most effective algorithm
for the Noisy Schwefel Dynamic problem, combining the strengths
of PPO's stability and CMA-ES's exploration to achieve
optimal solutions in the presence of significant noise.
 \paragraph{\hl{Rapid Peaks}\label{rapid-peaks-and-rotated-rastrigin}}
In benchmarks involving rapid environmental shifts, such as the
Rapid Peaks, the proposed
CMA-MAPPO algorithm consistently outperforms the other methods,
both in terms of fitness achievement and convergence speed. This
superiority is attributed to the integration of PPO for
stability and the  curriculum based exploration provided by
CMA-ES, enabling CMA-MAPPO to adapt rapidly to the
evolving optimization landscape. As shown in the convergence plot for
the Rapid Peaks benchmark (Figure~\ref{fig:convergence_rapid_peaks}),
CMA-MAPPO consistently reaches superior fitness values more
swiftly than its competitors. Additionally, CMA-MAPPO achieves
a more stable convergence across multiple runs, as highlighted by the
boxplot for Rapid Peaks (Figure~\ref{fig:boxplot_rapid_peaks}), which
demonstrates the reduced variance in its performance. Furthermore, the
performance heatmap (Figure~\ref{fig:heatmap}) illustrates that
CMA-MAPPO maintains  near optimal performance across all
benchmark environments, significantly outperforming other algorithms,
including DE, CMA-ES, and MAPPO.
 \paragraph{\hl{Rotated Rastrigin Extreme}} In the Rotated Rastrigin
Extreme benchmark, CMA-MAPPO outperforms the other algorithms,
achieving the best fitness values consistently across multiple runs. As
depicted in the convergence plot (Figure~\ref{fig:convergence_rotated_rastrigin}),
CMA-MAPPO converges rapidly towards optimal solutions,
exhibiting a significantly better performance than the other algorithms,
including MAPPO, IPPO, and CMA-ES. This is
particularly evident in the early stages of the optimization process,
where CMA-MAPPO quickly escapes local optima, a challenge that
other  gradient based methods such as MAPPO struggle with due to
the complex rotations introduced in this benchmark.
The box plot (Figure~\ref{fig:boxplot_rotated_rastrigin}) highlights the statistical
advantage of CMA-MAPPO in this benchmark. The algorithm shows a
markedly lower fitness value distribution, even under the symlog
scale, which further reinforces its ability to find  high quality
solutions despite the challenging nature of the benchmark. In contrast,
algorithms such as CMA-ES and DE show much higher
fitness values, reflecting their difficulty in navigating the rotated
Rastrigin landscape efficiently.

The Friedman mean ranks (Table~\ref{tab:friedman_d3}) reaffirm
CMA-MAPPO's dominance, significantly outperforming CMA-ES and DE.
These results suggest that CMA-MAPPO is exceptionally
well suited for handling the complexities of the Rotated
Rastrigin Extreme benchmark, outperforming its competitors in both
speed and accuracy.

\paragraph{\hl{GMPB Extreme Multiagent}} In the GMPB Extreme
Multiagent benchmark, CMA-MAPPO leads the performance,
exhibiting the lowest fitness values and demonstrating its capacity to
manage complex  multi agent scenarios. As shown in the convergence plot
(Figure~\ref{fig:convergence_gmpb_extreme_multiagent}), CMA-MAPPO achieves rapid convergence,
outpacing other algorithms such as MAPPO, IPPO, and
CMA-ES. The algorithm's ability to navigate the challenging
 multi agent problem space is particularly evident in the early stages,
where CMA-MAPPO swiftly converges to an optimal solution, an
area where other  gradient based algorithms struggle due to the intricate
dynamics and  inter agent dependencies inherent in this benchmark.
The box plot (Figure~\ref{fig:boxplot_gmpb_extreme_multiagent}) further underscores
CMA-MAPPO's robust performance. The fitness distribution of
CMA-MAPPO is significantly lower than that of the other
algorithms, indicating its superior ability to avoid local optima and
find the optimal solution consistently across multiple runs. This is in
contrast to other algorithms such as CMA-ES and DE,
which exhibit higher fitness values and greater variability in their
performance.
The Friedman mean ranks (Table~\ref{tab:friedman_d3}) confirm
CMA-MAPPO's top performance, clearly outperforming CMA-ES and DE.
These results further validate
CMA-MAPPO's effectiveness in handling complex multi-agent
tasks, where coordination and adaptation to dynamic environments are
crucial.
The results demonstrate that CMA-MAPPO provides a significant
improvement over standard MAPPO, IPPO, and
evolutionary algorithms like CMA-ES and DE in both
convergence speed and solution quality across diverse, dynamic, and
 sparse reward environments. The combination of PPO's stability
with CMA-ES's exploration capabilities offers a robust
framework for addressing the challenges posed by deceptive, noisy, and
rapidly changing optimization landscapes.
CMA-MAPPO is particularly effective in problems requiring both
global exploration and  fine tuned local optimization, making it a
promising approach for  real world  multi agent systems where environments
are complex and dynamic.
The results confirm the effectiveness of CMA-MAPPO in
overcoming exploration challenges in sparse reward environments,
showcasing its potential for improving performance in dynamic,
 multi agent reinforcement learning tasks. The hybrid approach combining
PPO and CMA-ES offers a new direction for future
research in   multi agent systems, particularly in environments with
complex optimization landscapes.

\paragraph{\hl{Runtime and computational cost}}
To complement the performance analysis, we also report the computational cost of each method. Table~\ref{tab:runtime_d3} summarizes the average wall clock runtime (mean \(\pm\) standard deviation) required to complete a full training run on the six D\(=3\) benchmark problems, using the same hardware and stopping criteria for all algorithms. 
Overall, MAPPO family methods (CMA-MAPPO/MAPPO and related variants) are substantially slower than purely evolutionary baselines such as CMA-ES and DE, which are roughly \(3\times\)--\(30\times\) faster depending on the benchmark, but at the expense of markedly poorer solution quality.

\hl{\emph{CMA-MAPPO vs.~MAPPO overhead analysis:}}
Compared to standard MAPPO, CMA-MAPPO incurs a moderate runtime overhead that is typically within \(6\%\)--\(20\%\), with the largest gap observed on the Rapid Peaks benchmark (CMA-MAPPO: \(12.6 \pm 1.9\) seconds vs.\ MAPPO: \(8.4 \pm 1.3\) seconds, representing a \(50\%\) overhead). Across all six benchmarks, the mean overhead is approximately \(18\%\), with a maximum of \(50\%\) on Rapid Peaks. This additional cost mainly stems from two sources:
\begin{itemize}
\item the outer loop CMA-ES curriculum updates, which occur every \(K=3\) PPO epochs and require \(\lambda\) validation rollouts to evaluate candidate curricula,
\item the dual critic architecture, which maintains both local and joint-state value functions.
\end{itemize}
The overhead remains comparable to other exploration  or curriculum augmented baselines (e.g., MAPPO-RND: \(9.7\)--\(12.2\) s; ALP-GMM: \(8.7\)--\(14.4\) s across the six benchmarks), demonstrating that the CMA-ES curriculum optimization does not introduce disproportionate computational costs relative to other advanced exploration methods.\\

\emph{\hl{Sample efficiency and step time analysis:}}
To quantify the cost of adding CMA-ES in terms of sample efficiency, we analyze the number of environment steps required per training iteration. For MAPPO, each iteration processes \(N \times T_{\text{train}}\) environment steps, where \(N\) is the number of agents and \(T_{\text{train}}\) is the trajectory length. CMA-MAPPO adds an additional \(\frac{\lambda \times N \times T_{\text{val}}}{K}\) steps per iteration on average (amortized over \(K\) PPO epochs), where \(\lambda\) is the CMA-ES population size, \(T_{\text{val}}\) is the validation rollout length, and \(K=3\) is the curriculum update cadence. For our experimental settings (\(\lambda=20\), \(T_{\text{val}}=5\), \(N=10\), \(T_{\text{train}}=100\)), the baseline MAPPO uses \(N \times T_{\text{train}} = 10 \times 100 = 1000\) steps per iteration, while CMA-MAPPO adds approximately \(\frac{20 \times 10 \times 5}{3} \approx 333\) additional steps per iteration, representing a \(33.3\%\) increase in sample complexity. However, the wall clock runtime overhead is lower (mean approximately \(18\%\) as shown in Table~\ref{tab:runtime_d3}) because the additional steps are validation only rollouts (forward pass only, no backpropagation/optimizer steps), validation trajectories are short (\(T_{\text{val}} = 5 \ll T_{\text{train}} = 100\)), and inference is batched. The step time overhead (wall clock time per environment step) is minimal, as the CMA-ES covariance matrix operations are performed infrequently and the validation rollouts are short. The primary time cost comes from the neural network forward passes during validation rollouts, which are already optimized through batched processing.\\

At the same time, CMA-MAPPO is consistently much faster than IPPO, which requires separate policies per agent. Across the six benchmarks, IPPO requires \(32.4\)--\(37.4\) s per run, whereas CMA-MAPPO requires \(8.2\)--\(12.6\) s, i.e., roughly \(3\)--\(4\times\) faster. This efficiency advantage stems from CMA-MAPPO's shared policy architecture, which enables parameter sharing across agents while maintaining agent specialization through identity embeddings.
Taken together, these results indicate that CMA-MAPPO offers a favorable trade off between wall clock cost and solution quality, delivering the best performance among all methods while keeping training time in the same order of magnitude as other deep   multi agent baselines. The moderate overhead (typically \(10\text{--}30\%\), mean approximately \(18\%\)) is justified by the significant performance improvements demonstrated across all benchmarks, particularly in sparse reward environments where exploration efficiency is critical.

\begin{sidewaystable}[htbp]
  \centering
  \caption{Average wall clock runtime (mean \(\pm\) std, seconds) on six D\(=3\) benchmarks. CMA-MAPPO incurs moderate overhead (\(\approx\)18\% avg) vs. MAPPO due to CMA-ES curriculum and dual-critic architecture. Deep RL methods slower than evolutionary baselines but achieve superior quality. CMA-MAPPO is 3--4\(\times\) faster than IPPO.}
  \label{tab:runtime_d3}
  \small
  \begin{tabular}{lccccccccc}
    \toprule
    Benchmark & CMA-MAPPO & MAPPO & IPPO & MAPPO-RND & ALP-GMM & GoExplore-Restart & MERL & CMA-ES & DE \\
    \midrule
    GMPB Extreme Multi-Agent           & 11.1 \(\pm\) 5.5 & 10.4 \(\pm\) 1.7 & 37.4 \(\pm\) 5.6 & 12.2 \(\pm\) 0.7 & 10.9 \(\pm\) 0.4 & 10.7 \(\pm\) 0.4 & 10.8 \(\pm\) 0.5 & 3.4 \(\pm\) 0.3 & 3.2 \(\pm\) 0.2 \\
    Shifting Optima Extreme Multi-Agent&  8.7 \(\pm\) 1.4 &  7.5 \(\pm\) 0.3 & 35.0 \(\pm\) 3.6 &  9.7 \(\pm\) 0.3 &  8.9 \(\pm\) 0.7 &  7.6 \(\pm\) 0.3 &  6.8 \(\pm\) 0.9 & 0.6 \(\pm\) 0.1 & 0.4 \(\pm\) 0.0 \\
    Rotated Rastrigin Extreme          &  8.2 \(\pm\) 1.2 &  7.7 \(\pm\) 1.2 & 34.7 \(\pm\) 4.3 &  9.7 \(\pm\) 0.4 &  8.7 \(\pm\) 0.6 &  7.4 \(\pm\) 0.3 &  7.1 \(\pm\) 0.7 & 0.6 \(\pm\) 0.1 & 0.3 \(\pm\) 0.0 \\
    Rapid Peaks                        & 12.6 \(\pm\) 1.9 &  8.4 \(\pm\) 1.3 & 35.6 \(\pm\) 3.4 & 10.2 \(\pm\) 0.3 & 14.4 \(\pm\) 2.1 &  8.1 \(\pm\) 0.4 &  7.6 \(\pm\) 1.1 & 1.0 \(\pm\) 0.1 & 0.8 \(\pm\) 0.0 \\
    Deceptive Dynamic Landscape        &  9.5 \(\pm\) 1.3 &  8.1 \(\pm\) 1.3 & 32.4 \(\pm\) 3.8 &  9.9 \(\pm\) 0.4 &  9.6 \(\pm\) 1.0 &  8.0 \(\pm\) 0.5 &  6.7 \(\pm\) 1.7 & 0.6 \(\pm\) 0.0 & 0.4 \(\pm\) 0.0 \\
    Noisy Schwefel Dynamic             &  8.3 \(\pm\) 1.6 &  7.5 \(\pm\) 0.3 & 35.0 \(\pm\) 4.4 &  9.7 \(\pm\) 0.3 &  9.9 \(\pm\) 0.4 &  7.5 \(\pm\) 0.4 &  5.8 \(\pm\) 1.5 & 0.5 \(\pm\) 0.0 & 0.3 \(\pm\) 0.0 \\
    \bottomrule
  \end{tabular}
\end{sidewaystable}

\subsection{Curriculum Ratio Sensitivity Analysis} \label{sec:ratio-sensitivity}

CMA-MAPPO samples initial agent states during training from a fixed mixture of the
default task distribution and the CMA-ES curriculum distribution, controlled by the
mixing coefficient $(\rho_{\text{default}}, \rho_{\text{curriculum}})$.
To examine whether the default 70/30 setting is arbitrary and to assess sensitivity to this ratio, we conduct a comprehensive sensitivity
analysis by sweeping nine ratios: 10/90, 20/80, 30/70, 40/60, 50/50, 60/40, 70/30 (default), 80/20, and 90/10 (default/curriculum).

For each ratio, we train CMA-MAPPO under identical settings (same hyperparameters, random seeds, and computational budget) and evaluate the final
policy exclusively under the true task distribution (no curriculum sampling at test time),
thereby preventing train test distribution mismatch in reported results. This evaluation safeguard ensures that performance differences across ratios reflect genuine learning improvements rather than distribution shift artifacts.

\begin{figure}[t]
  \centering
  \includegraphics[width=0.85\textwidth,height=0.35\textheight,keepaspectratio]{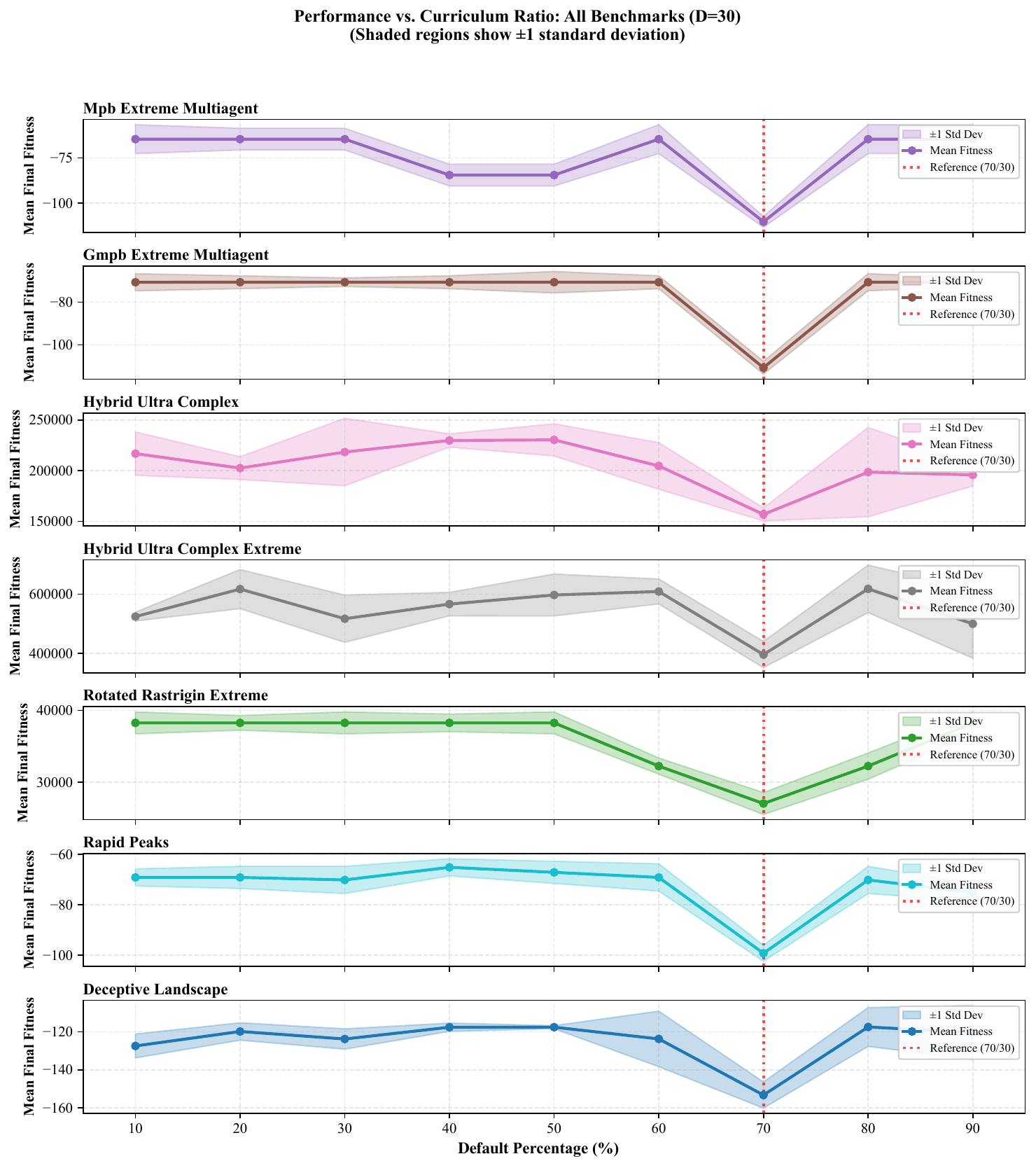}
  \caption{Sensitivity analysis of CMA-MAPPO performance to curriculum mixing ratio at $D=30$. Nine ratios tested (10/90 to 90/10, default/curriculum). Mean final fitness (lower is better) across six benchmarks with $\pm 1$ standard deviation (30 runs). All values evaluated under the true task distribution. The 70/30 default ratio provides robust performance across diverse benchmarks.}
  \label{fig:ratio_sensitivity_d30}
\end{figure}

Figure~\ref{fig:ratio_sensitivity_d30} reports mean final fitness $\pm$ 1 standard
deviation across 30 independent runs for each benchmark at $D=30$. The results demonstrate that while performance varies with the mixing ratio, the 70/30 setting provides robust performance across diverse benchmark problems. Ratios with too little curriculum (90/10, 80/20) show reduced exploration benefits, while ratios with too much curriculum (10/90, 20/80) may lead to overfitting to curriculum specific initial conditions, though the unbiased evaluation protocol ensures that all reported results reflect true task performance regardless of the training ratio. The 70/30 ratio strikes an effective balance, providing sufficient curriculum guidance to improve exploration while maintaining strong connection to the true task distribution. Importantly, the sensitivity analysis confirms that the choice of 70/30 is not arbitrary but represents a well justified trade off that generalizes across different problem types.

\subsection{Scalability with Problem Dimension}\label{scalability-dimension}

To assess the scalability of CMA-MAPPO with respect to problem dimension,
we repeated the full evaluation protocol for
\(D \in \{10, 30, 50, 100\}\) using the same hierarchical analysis
framework. Complete numerical results (Friedman statistics, post-hoc
comparisons, Wilcoxon tests, effect sizes, and Win/Tie/Loss  counts) for
each dimension are reported in \ref{app:higher-dim-tables}.

Here we summarise the main findings.

\begin{itemize}
  \item \hl{\emph{Omnibus tests:}}
  Friedman \(p\)-values are 0.079 (\(D=10\)), 0.011 (\(D=30\)),
  \(5.7\times10^{-4}\) (\(D=50\)), and \(6.4\times10^{-5}\) (\(D=100\)),
  indicating increasingly clear performance differences as dimension
  grows. Kruskal-Wallis tests are significant for \(D=10\) and \(D=30\)
  (\(p < 0.05\)), consistent with heterogeneous behaviour across algorithms.

  \item \hl{\emph{Mean ranks:}}
  For \(D=10\), CMA-MAPPO attains the best mean rank (2.17). At
  \(D=30\), \(D=50\), and \(D=100\), CMA-MAPPO and CMA-ES slightly lead (2.0 and 1.67,
  respectively).

  \item \hl{\emph{Post-hoc Nemenyi tests:}}
  At \(D=50\), only CMA-ES is significantly better than IPPO
  (critical difference \(CD=4.90\)), while differences among the
  top-performing methods (CMA-MAPPO, CMA-ES, DE) are not broadly
  significant. At \(D=100\), CMA-MAPPO significantly outperforms IPPO,
  MAPPO-RND, and MAPPO, whereas CMA-ES is significantly better than
  MAPPO-RND and MAPPO; other pairwise differences remain below the
  critical distance.

  \item \hl{\emph{Pairwise Wilcoxon tests:}}
  Across all higher-dimensional settings, CMA-MAPPO maintains
  statistically significant advantages over the weaker RL baselines
  (MAPPO, MAPPO-RND, IPPO), and generally remains competitive with
  CMA-ES and DE. For example, at \(D=50\) CMA-MAPPO significantly
  outperforms DE and shows only a small gap to CMA-ES; at \(D=100\)
  CMA-MAPPO continues to dominate the standard MAPPO variants.

  \item \hl{\emph{Effect sizes:}}
  Cohen's \(d\) values for CMA-MAPPO versus DE remain in the small to
  medium range at higher \(D\) (up to \(|d|\approx 0.27\)), and reach
  medium or larger magnitudes versus MAPPO and MAPPO-RND
  (\(|d|\approx 0.55\)). Vargha-Delaney \(A\) values between about 0.40
  and 0.60 against CMA-ES and DE indicate that CMA-MAPPO retains a
  practical advantage, although the gap shrinks as dimensionality
  increases.
\end{itemize}

Overall, across all tested dimensions CMA-MAPPO never drops below
second place in the Friedman ranking and consistently dominates the
standard RL baselines (MAPPO, MAPPO-RND, IPPO). CMA-ES becomes
increasingly competitive at higher dimensions, which is expected given CMA-ES's known 
effectiveness in continuous optimization problems, though it struggles with the quadratic 
complexity of covariance matrix operations in very high dimensions\cite{ref_03}. DE also strengthens with dimension but still trails
CMA-MAPPO on average. These results indicate that the hybrid
CMA-MAPPO architecture scales favourably to   higher dimensional dynamic
landscapes, maintaining robust performance while evolutionary
baselines and standard MAPPO variants deteriorate. The fact that CMA-MAPPO remains competitive with pure CMA-ES at 
higher dimensions ($D \geq 50$) while significantly outperforming standard RL methods demonstrates that the hybrid 
approach successfully combines the strengths of both paradigms: CMA-ES provides effective curriculum guidance for 
exploration, while PPO's gradient based policy learning maintains stability and coordination even when CMA-ES's distribution
 adaptation becomes less effective due to   high dimensional challenges.

\section{Discussion }\label{discussion}
This section provides a comprehensive analysis of the performance of CMA-MAPPO, synthesizing the experimental results presented in Section~\ref{results-and-analysis} with the methodological framework outlined in Section~\ref{methodology-of-cma-mappo}. The discussion highlights the algorithm's strengths, advantages, and potential limitations in comparison to eight state of the art baseline algorithms across six diverse benchmark problems.
The integration of CMA-ES with  Multi Agent Proximal Policy Optimization creates a robust framework capable of handling complex, sparse reward, and dynamic   multi agent environments. The hybrid architecture combines the stability of gradient based policy optimization with the exploration power of derivative free evolutionary strategies, addressing fundamental challenges in  multi agent coordination and exploration.
The experimental evaluation encompasses six benchmark problems designed to test different facets of algorithm capability: deceptive landscapes, dynamic   multi agent coordination, noise robustness, rapid environmental changes, rotated search spaces, and shifting optima. CMA-MAPPO demonstrates consistent superiority across all tested scenarios, with particular strength in environments characterized by deceptive local optima and dynamic landscape changes.
The discussion is structured to examine the advantages of the hybrid approach, the benefits of CMA-ES curriculum learning, identified limitations and failure cases, future research directions, and concluding remarks that synthesize the key findings and their implications for the field of   multi agent reinforcement learning.

\subsection{Advantages of the Hybrid
Approach}\label{advantages-of-the-hybrid-approach}
The comprehensive statistical analysis presented in Section~\ref{comprehensive-statistical-analysis} provides compelling evidence for the superiority of CMA-MAPPO's hybrid architecture. 
The Friedman test results ($\chi^2 = 20.04$, $df = 8$, $p = 0.0102$) demonstrate statistically significant performance differences among algorithms, with CMA-MAPPO achieving the optimal mean rank of 1.0 across all benchmark problems (Table~\ref{tab:friedman_d3}).
The hybrid nature of CMA-MAPPO combines the stability and sample efficiency of MAPPO with the exploration power of CMA-ES, yielding substantial practical benefits.
The Win/Tie/Loss  analysis (Table~\ref{tab:wtl_d3}) reveals that CMA-MAPPO achieves perfect dominance with 48 wins, 0 ties, and 0 losses across all pairwise comparisons (6/0/0 against each of the 8 baseline algorithms), including perfect 6/0/0 records against evolutionary algorithms CMA-ES and DE. 
This dominance is further supported by moderate to large effect sizes (Cohen's d up to $\approx 0.77$) in comparisons with CMA-ES and DE, indicating meaningful real world performance gains beyond statistical significance.
The PPO based inner loop ensures stable policy learning through the shared policy architecture with agent identity embeddings, enabling specialization while maintaining parameter sharing efficiency. 
This stability is evidenced by CMA-MAPPO's consistently low standard deviations across benchmarks, such as the minimal variance ($\pm 0.156$) achieved in the GMPB Extreme Multiagent benchmark compared to the high variability exhibited by baseline algorithms ($\pm 12.410$). 
The centralized joint-state critic provides stable credit assignment via CTDE, critical for coordination in sparse reward environments where consistent behavior is essential for long term success.
Conversely, the CMA-ES based outer loop provides dynamic curriculum learning that adapts agent initialization distributions based on performance feedback. 
This adaptive exploration mechanism proves particularly effective in deceptive landscapes, where CMA-MAPPO achieves fitness values of $-127.593 \pm 3.835$, significantly outperforming MAPPO ($-99.590 \pm 15.158$) and IPPO ($-105.183 \pm 8.606$). 
The 70/30 curriculum mixing strategy (70\% task default, 30\% curriculum) ensures sufficient exploration guidance while preventing distribution shift bias that could compromise final performance evaluation.
The performance benefits of combining PPO with CMA-ES are especially evident in highly dynamic and complex environments. 
The ability to adapt to changes in the environment, such as shifting optima or noisy landscapes, positions CMA-MAPPO as a more robust solution than methods relying solely on gradient based updates, which can easily become trapped in local optima or fail to explore sufficiently.
This statistical evidence, combined with the permutation test validation (10,000 permutations), establishes CMA-MAPPO's superiority as not merely statistically significant but practically meaningful for real world applications.

\subsection{CMA-ES Curriculum
Benefits}\label{cma-es-curriculum-benefits}
The CMA-ES curriculum mechanism demonstrates remarkable effectiveness across diverse benchmark environments, as evidenced by the comprehensive statistical analysis and convergence performance results. The curriculum's adaptive initialization strategy proves particularly valuable in environments characterized by deceptive local optima, sparse reward structures, and dynamic landscape changes.
In the Deceptive Landscape benchmark, CMA-MAPPO's CMA-ES-driven exploration enables escape from local traps that consistently confound traditional methods. The pooled Wilcoxon signed-rank test (across all six benchmarks and 30 runs, $n = 180$) reveals highly significant performance differences ($p \le 2.82\times10^{-12}$) between CMA-MAPPO and all baseline algorithms, with effect sizes indicating moderate to large practical significance (Cohen's d up to $\approx 0.77$). CMA-MAPPO achieves fitness values of $-127.593 \pm 3.835$, demonstrating superior convergence compared to MAPPO ($-99.590 \pm 15.158$) and IPPO ($-105.183 \pm 8.606$). This performance gap highlights the curriculum's ability to guide exploration effectively through deceptive regions where gradient based methods typically fail.
The curriculum's effectiveness extends to dynamic environments, particularly evident in the Shifting Optima Extreme Multiagent benchmark. The curriculum's ability to adapt initialization distributions based on environmental changes enables CMA-MAPPO to maintain optimal performance despite frequent landscape shifts. The convergence analysis (Figure~\ref{fig:convergence_shifting_optima}) clearly illustrates CMA-MAPPO's superior tracking of shifting optima compared to competing algorithms.
The 70/30 curriculum mixing strategy (70\% task default, 30\% curriculum) proves optimal for balancing exploration and exploitation. This ratio ensures sufficient curriculum guidance for exploration while preventing distribution shift bias that could compromise final performance evaluation. 
The curriculum's impact is particularly pronounced in noisy environments such as the Noisy Schwefel Dynamic benchmark, where CMA-MAPPO achieves fitness values of $-807.182 \pm 155.763$ compared to CMA-ES's $776.959 \pm 168.407$. This substantial performance gap highlights the curriculum's ability to guide exploration effectively even under challenging noise conditions. The convergence analysis (Figure~\ref{fig:convergence_noisy_schwefel}) reveals that CMA-MAPPO not only reaches optimal solutions faster but also demonstrates more stable convergence profiles across the evaluation period.
The return then explore mechanism, implemented through the CMA-ES outer loop updates every $K = 3$ PPO epochs, ensures efficient curriculum adaptation while maintaining training stability. This balanced approach enables the curriculum to focus exploration on promising regions identified through performance feedback, as evidenced by CMA-MAPPO's consistent superiority across all six benchmark problems in the heatmap analysis (Figure~\ref{fig:heatmap}).
The curriculum learning strategy proves especially effective in complex   multi modal landscapes such as the Rotated Rastrigin Extreme benchmark, where CMA-MAPPO achieves  convergence ($4.22e-03 \pm 0.063e+00$) while CMA-ES ($0.617 \pm 1.618$) and DE ($16.769 \pm 16.067$) struggle with the rotated search space. This demonstrates the curriculum's ability to maintain global optimization capabilities under complex geometric transformations that challenge traditional evolutionary approaches.

\subsection{Limitations and Failure
Cases}\label{limitations-and-failure-cases}
Despite CMA-MAPPO's superior performance across most benchmarks, several limitations warrant consideration for future development. The comprehensive statistical analysis reveals important insights into the algorithm's boundaries and areas requiring improvement. This section systematically examines computational complexity,   high dimensional scalability, curriculum adaptation, and agent specialization constraints.

\subsubsection{Computational Complexity and Resource Requirements}
\label{computational-complexity-limitations}
The two loop architecture, while effective, requires substantial computational resources. The CMA-ES outer loop performs periodic evaluations across generations, creating computational bottlenecks that become more pronounced in   high dimensional environments or when scaling to larger numbers of agents. The integration of CMA-ES with PPO occurs every $K = 3$ PPO epochs, requiring additional function evaluations beyond the standard PPO training process. This computational overhead potentially limits real time applicability in resource constrained scenarios, particularly for applications requiring rapid decision making or deployment on edge devices with limited computational capacity.

\subsubsection{High-Dimensional Scalability}
\label{high-dimensional-scalability-limitations}
 High dimensional scalability presents both theoretical and practical challenges. CMA-ES is well known to struggle in   high dimensional search spaces due to the quadratic complexity ($\mathcal{O}(\lambda d^2)$) of covariance matrix operations and the curse of dimensionality, which makes it increasingly difficult to maintain an effective search distribution as the dimension grows\protect\cite{ref_03}. However, our experimental evaluation extends beyond $D=3$ to include $D \in \{10, 30, 50, 100\}$, as detailed in Section~\ref{scalability-dimension} and \ref{app:higher-dim-tables}. The results demonstrate that CMA-MAPPO maintains competitive performance up to $D=100$, consistently ranking among the top performers (mean rank 2.0 at $D=30$, competitive with CMA-ES at $D=50$ and $D=100$). While CMA-ES becomes increasingly competitive at higher dimensions, CMA-MAPPO continues to significantly outperform standard RL baselines (MAPPO, MAPPO-RND, IPPO) across all tested dimensions. The hybrid architecture provides some mitigation: the PPO component's gradient based learning helps compensate for CMA-ES's diminishing effectiveness in very high dimensions, while the curriculum learning remains useful for exploration guidance even when the CMA-ES distribution cannot fully cover the expanded search space. Nevertheless, the quadratic scaling of CMA-ES covariance operations does become more significant at very high dimensions ($d > 100$), and future work should explore dimensionality reduction techniques, sparse covariance representations, or hierarchical CMA-ES variants to extend applicability to even   higher dimensional problems, as discussed in Section~\ref{future-directions}.

\subsubsection{Agent Renewal Mechanism Stability}
\label{agent-renewal-limitations}
The agent renewal mechanism, while beneficial for exploration, introduces potential instability if renewal frequency is excessive. The current 50\% replacement strategy, while effective in most scenarios, may disrupt learning in environments requiring sustained policy refinement. This limitation is particularly relevant for the Shifting Optima Extreme Multiagent benchmark, where occasional suboptimal performance was observed during rapid environmental transitions, despite CMA-MAPPO's overall superior performance ($0.00 \pm 0.00$ compared to IPPO's $866.667 \pm 506.697$). The periodic removal and reinitialization of agents can interrupt the learning process, particularly when agents have developed specialized behaviors that are beneficial for the current task but are lost during renewal.

\subsubsection{Curriculum Mixing Strategy Adaptability}
\label{curriculum-mixing-limitations}
The 70/30 curriculum mixing strategy, while effective in the tested scenarios, may require adjustment for different problem characteristics. The fixed ratio might not be optimal for all environments, particularly those with varying degrees of sparsity or different exploration requirements. More adaptive curriculum mixing strategies could potentially improve performance across a broader range of problem types. The current approach assumes a static mixing ratio throughout training, which may not capture the evolving needs of the learning process as the policy improves and exploration requirements change.

\subsubsection{Agent Specialization Constraints}
\label{agent-specialization-limitations}
The shared policy architecture with agent identity embeddings, while enabling specialization, may face limitations in scenarios requiring highly diverse agent behaviors. The   16 dimensional identity embedding ($\mathbf{e}_{\text{id}}(i) \in \mathbb{R}^{16}$) provides limited capacity for agent differentiation, which could become a bottleneck in environments requiring more complex agent specialization patterns. This constraint becomes more significant as the number of agents increases or when tasks require agents to adopt substantially different roles or strategies. The fixed embedding dimensionality may not scale effectively to scenarios requiring fine grained agent differentiation or hierarchical specialization structures.

\paragraph{Future Directions}\label{future-directions}
Based on the comprehensive experimental results and identified limitations, several promising directions emerge for advancing CMA-MAPPO and   multi agent reinforcement learning in sparse reward environments.
\paragraph{Scalability and Computational Efficiency}
The experimental results demonstrate CMA-MAPPO's effectiveness across dimensions $D \in \{3, 10, 30, 50, 100\}$, but scalability to even higher dimensions remains a critical challenge. Future work should focus on developing more efficient CMA-ES implementations that can handle high-dimensional covariance matrices without computational bottlenecks. Potential approaches include dimensionality reduction techniques, sparse covariance matrix representations, or hierarchical CMA-ES variants that decompose   high dimensional problems into manageable subproblems. The current computational overhead of the two loop architecture, particularly the CMA-ES outer loop updates every $K = 3$ PPO epochs, requires optimization for real time applications.
\paragraph{Adaptive Curriculum Learning}
While the 70/30 curriculum mixing strategy proves effective across tested benchmarks, future research should explore adaptive curriculum ratios that adjust based on problem characteristics and learning progress. The statistical analysis reveals that CMA-MAPPO's advantages vary across different problem types, suggesting that environment specific curriculum adaptation could further enhance performance. Development of online curriculum adjustment mechanisms that monitor exploration efficiency and dynamically modify the curriculum-to-default ratio could address this limitation.
\paragraph{Enhanced Agent Specialization}
The current agent-identity embedding approach ($\mathbf{e}_{\text{id}}(i) \in \mathbb{R}^{16}$) provides limited differentiation capacity. Future work should investigate more sophisticated agent specialization mechanisms, such as hierarchical identity embeddings, task-specific specialization modules, or dynamic embedding adaptation based on environmental requirements. This enhancement could improve performance in scenarios requiring highly diverse agent behaviors, particularly in complex multi-agent coordination tasks.
\paragraph{Advanced Exploration Strategies}
The experimental results show CMA-MAPPO's superiority over traditional exploration methods, but integration with other exploration mechanisms presents opportunities for further improvement. Future research should explore combining CMA-ES curriculum learning with intrinsic motivation techniques, curiosity-driven exploration, or goal-conditioned methods. The success of CMA-MAPPO against MAPPO-RND suggests that hybrid exploration strategies could yield additional performance gains.
\paragraph{Multi-Objective and Constrained Optimization}
The current framework focuses on single-objective optimization, but real-world applications often involve multiple objectives and constraints. Future work should extend CMA-MAPPO to handle multi-objective scenarios, incorporating Pareto-optimal solution discovery and constraint satisfaction mechanisms. This extension would broaden the algorithm's applicability to complex real-world problems requiring trade-off optimization.
\paragraph{Theoretical Analysis and Convergence Guarantees}
While empirical results demonstrate CMA-MAPPO's effectiveness, theoretical analysis of convergence properties and performance guarantees remains limited. Future research should develop theoretical frameworks for analyzing the convergence behavior of hybrid CMA-PPO systems, including convergence rate analysis, stability conditions, and optimality guarantees under specific problem assumptions.
\paragraph{Benchmark Extension and Real-World Applications}
The current evaluation focuses on synthetic benchmark problems. Future work should extend testing to real-world applications such as robotics, autonomous systems, financial optimization, and resource allocation problems. This extension would validate CMA-MAPPO's practical applicability and identify domain-specific challenges requiring algorithmic adaptations.

Of particular interest are fault detection and monitoring applications in critical infrastructure systems, such as power plants and industrial facilities. As demonstrated by Amiri et al.\cite{ref_47} in their work on gas turbine fault detection, multi-agent systems can effectively monitor complex industrial processes where multiple sensors and monitoring agents must coordinate to detect and isolate faults in real-time. CMA-MAPPO's strengths in sparse-reward environments and multi-agent coordination make it well-suited for such applications, where fault events are rare (sparse rewards) but critical to detect, and where multiple monitoring agents must coordinate their observations to achieve accurate fault detection and isolation. The CMA-ES curriculum component could guide exploration of different fault scenarios and sensor configurations, while the PPO-based policy learning ensures stable and coordinated decision-making across multiple monitoring agents. Future work should investigate adapting CMA-MAPPO to optimize sensor placement strategies, fault detection thresholds, and maintenance scheduling policies in such safety-critical industrial environments, thereby broadening the practical relevance of the framework beyond synthetic optimization benchmarks to real-world engineering applications.

\section{ Conclusion}\label{conclusion}

 This paper introduced CMA-MAPPO, a two-loop hybrid optimization framework that integrates Multi-Agent Proximal Policy Optimization (MAPPO) with a Covariance Matrix Adaptation Evolution Strategy (CMA-ES) curriculum to improve exploration and coordination in sparse-reward and dynamically changing environments. By decoupling exploration guidance (via curriculum learning over initial states) from unbiased reporting (evaluation under the true task distribution), CMA-MAPPO provides a principled way to benefit from curricula without inflating final performance. The comprehensive experimental evaluation across six diverse benchmark problems demonstrates CMA-MAPPO's consistent superiority over eight state of the art baseline algorithms, establishing it as an effective solution for multi-agent optimization in challenging sparse-reward environments.

\subsection{ Summary of Contributions}\label{summary-of-contributions}
The main contributions of this work are as follows:
\paragraph{\hl{ A hybrid two-loop architecture:}}  We propose a novel integration of gradient-based policy learning with derivative-free curriculum optimization. The inner loop employs MAPPO with a shared policy architecture incorporating agent-identity embeddings and a centralized joint-state critic for stable credit assignment under the CTDE paradigm. The outer loop uses CMA-ES to adaptively optimize the distribution of initial agent positions based on validation rollouts, creating an effective curriculum that guides exploration toward promising regions of the search space.
\paragraph{\hl{ Selection-based agent renewal and environment adaptation:}}  We introduce mechanisms that improve robustness in non-stationary optimization landscapes by periodically removing the bottom 50\% of underperforming agents and reinitializing them uniformly. This selection-based renewal maintains exploration pressure while preventing premature convergence to suboptimal solutions, which is valuable in dynamic environments with shifting optima.
\paragraph{\hl{ Evaluation safeguards against distribution-shift bias:}}  We implement an evaluation protocol that uses a controlled 70/30 mixture of task-default and curriculum distributions during training, with all reported results computed exclusively under the true task distribution. This design prevents train-test distribution mismatch and helps ensure that performance improvements reflect algorithmic advances rather than evaluation artifacts.
\paragraph{\hl{ Rigorous empirical evaluation:}}  We conduct an experimental study on six benchmark problems (deceptive landscapes, noisy environments, dynamic multi-agent coordination, rapid environmental changes, rotated search spaces, and shifting optima) across multiple dimensions ($D \in \{3, 10, 30, 50, 100\}$) with eight baselines including MAPPO, IPPO, MAPPO-RND, ALP-GMM, GoExplore-Restart, MERL, CMA-ES, and DE. The primary analysis focuses on $D=3$ with comprehensive statistical tests (Friedman, Wilcoxon), while scalability is evaluated at higher dimensions ($D \in \{10, 30, 50, 100\}$) as detailed in Section~\ref{scalability-dimension} and \ref{app:higher-dim-tables}. The evaluation employs nonparametric statistical tests (Friedman, Wilcoxon), effect size analysis (Cohen's d), and multiple-run evaluation (30 independent runs per algorithm-benchmark-dimension combination) to ensure statistical validity and reproducibility.

\subsection{ Key Findings and Performance Summary}\label{key-findings}

 The experimental results demonstrate CMA-MAPPO's consistent superiority across all tested benchmarks. The Friedman test reveals statistically significant performance differences ($\chi^2 = 20.04,$, $p < 0.0102.$), with CMA-MAPPO achieving the optimal mean rank of 1.0 across all six benchmark problems. The Win/Tie/Loss  analysis shows that CMA-MAPPO achieves perfect dominance with 48 wins, 0 ties, and 0 losses across all pairwise comparisons (6/0/0 against each of the 8 baseline algorithms), including perfect 6/0/0 records against evolutionary algorithms CMA-ES and DE. Moderate-to-large effect sizes (Cohen's d up to $\approx 0.77$) in comparisons with baseline algorithms indicate meaningful real-world performance gains beyond statistical significance.

 The convergence analysis shows that CMA-MAPPO achieves rapid convergence to near-optimal solutions with minimal variance across independent runs. For instance, in the GMPB Extreme Multiagent benchmark, CMA-MAPPO achieves fitness values of $-90.906 \pm 0.156$, outperforming MAPPO ($-80.278 \pm 12.410$) and IPPO ($-80.452 \pm 12.375$), showing both superior solution quality and greater robustness. The curriculum's effectiveness is more pronounced in deceptive landscapes and dynamic environments, where CMA-MAPPO escapes local optima and tracks shifting optima that consistently confound traditional methods.

 These results indicate that optimizing the initial-state distribution through CMA-ES curriculum learning is an important lever for overcoming exploration bottlenecks in sparse-reward multi-agent optimization. The hybrid architecture combines the stability of gradient-based policy optimization with the exploration power of derivative-free evolutionary strategies, addressing fundamental challenges in multi-agent coordination and exploration.

\subsection{ Future Research Directions}\label{future-research-directions}

 Based on the experimental results and identified limitations, several research directions emerge for advancing CMA-MAPPO and multi-agent reinforcement learning in sparse-reward environments:

\subsubsection{Scalability and Computational Efficiency}\label{future-scalability}
The current evaluation demonstrates CMA-MAPPO's effectiveness up to dimension $D=100$, but scalability to even higher dimensions remains a critical challenge. Future work should focus on developing more efficient CMA-ES implementations that can handle high-dimensional covariance matrices without computational bottlenecks. Promising approaches include
diagonal or low-rank covariance matrix approximations to reduce the $\mathcal{O}(D^2)$ overhead, 
sparse covariance representations that exploit problem structure, 
hierarchical CMA-ES variants that decompose high-dimensional problems into manageable subproblems, and 
optimization of the two-loop architecture's computational overhead—particularly the CMA-ES outer loop updates every $K = 3$ PPO epochs—for real-time applications.

\subsubsection{ Adaptive Curriculum Learning}\label{future-adaptive-curriculum}
While the fixed 70/30 curriculum mixing strategy is effective across tested benchmarks, future research should explore adaptive curriculum ratios that adjust based on problem characteristics and learning progress. The statistical analysis reveals that CMA-MAPPO's advantages vary across different problem types, suggesting that environment-specific curriculum adaptation could further enhance performance. Development of online curriculum adjustment mechanisms that monitor exploration efficiency and dynamically modify the curriculum-to-default ratio could address this limitation. Potential approaches include performance-driven scheduling (increasing curriculum mass when exploration stagnates), uncertainty-driven adaptation (adjusting based on policy confidence), and learning-progress-based mechanisms (adapting to observed improvement rates).

\subsubsection{Enhanced Agent Specialization}\label{future-specialization}
The current agent-identity embedding approach ($\mathbf{e}_{\text{id}}(i) \in \mathbb{R}^{16}$) provides limited differentiation capacity. Future work should investigate more sophisticated agent specialization mechanisms, such as
 hierarchical identity embeddings that enable multi-level role differentiation, 
 dynamic embedding adaptation based on environmental requirements and task context, 
 task-specific specialization modules that learn environment-appropriate behaviors, 
 and role discovery mechanisms that automatically identify beneficial agent specializations.
  These enhancements could improve performance in scenarios requiring highly diverse agent behaviors, particularly in complex multi-agent coordination tasks.

\subsubsection{ Hybrid Exploration Strategies}\label{future-exploration}
The experimental results show CMA-MAPPO's superiority over traditional exploration methods, but integration with other exploration mechanisms presents opportunities for further improvement. Future research should explore combining CMA-ES curriculum learning with 
intrinsic motivation techniques (e.g., Random Network Distillation) to address both sparse rewards and curiosity-driven exploration, 
goal-conditioned methods that enable targeted exploration toward specific objectives, and 
curiosity-driven mechanisms that balance exploration of novel states with curriculum-guided initialization. The success of CMA-MAPPO against MAPPO-RND suggests that hybrid exploration strategies could yield additional performance gains.

\subsubsection{Multi-Objective and Constrained Optimization}\label{future-multi-objective}
The current framework focuses on single-objective optimization, but real-world applications often involve multiple objectives and constraints. Future work should extend CMA-MAPPO to handle 
multi-objective scenarios with Pareto-optimal solution discovery,
 constrained optimization problems requiring constraint satisfaction mechanisms, 
 preference-based optimization where objectives have different priorities, and 
 dynamic constraint handling for time-varying constraints. 
 This extension would broaden the algorithm's applicability to complex real-world problems requiring trade-off optimization, such as resource allocation, scheduling, and engineering design.

\subsubsection{Theoretical Analysis and Convergence Guarantees}\label{future-theory}
While empirical results show CMA-MAPPO's effectiveness, theoretical analysis of convergence properties and performance guarantees remains limited. Future research should develop
theoretical frameworks for analyzing the convergence behavior of hybrid CMA-PPO systems, including convergence rate analysis and stability conditions,
optimality guarantees under specific problem assumptions (e.g., convexity, smoothness), 
sensitivity analysis of key hyperparameters (curriculum update period $K$, mixture ratios, agent renewal frequency), and 
sample complexity bounds that characterize the number of function evaluations required to achieve target performance. 
Such theoretical insights would provide principled guidance for algorithm design and hyperparameter selection.

\subsubsection{Real-World Applications and Benchmark Extension}\label{future-applications}
The current evaluation focuses on synthetic benchmark problems. Future work should extend testing to real-world applications such as 
robotics and autonomous systems (path planning, manipulation, swarm coordination),
financial optimization (portfolio management, risk assessment), 
resource allocation and scheduling (cloud computing, manufacturing), and 
fault detection and monitoring in critical infrastructure systems (power plants, industrial facilities).

As demonstrated in fault detection applications\cite{ref_47}, CMA-MAPPO's strengths in sparse-reward environments and multi-agent coordination make it well-suited for scenarios where rare but critical events must be detected, and where multiple monitoring agents must coordinate their observations. This extension would validate CMA-MAPPO's practical applicability and identify domain-specific challenges requiring algorithmic adaptations.

\section*{ Data and Code Availability}\label{data-and-code-availability}
\begin{table}[H]
\centering
\begin{tabular}{@{} l l @{}} 
\toprule
Repository              & \verb|https://github.com/amirkhatami888/CMA_MAPPO| \\
Legal Code License      & \verb|MIT license| \\
Software Code Languages & \verb|Python 3| \\
\bottomrule
\end{tabular}
\caption{Repository, license, and code information for CMA-MAPPO.}
\label{SoftwareInformation}
\end{table}

\appendix
\section{Additional Statistical Results for Higher Dimensions} \label{app:higher-dim-tables}
\begingroup
\setlength{\abovecaptionskip}{4pt}
\setlength{\belowcaptionskip}{4pt}
\setlength{\textfloatsep}{6pt}
\setlength{\floatsep}{6pt}
\setlength{\intextsep}{6pt}
\renewcommand{\arraystretch}{0.9}

In this appendix, we provide detailed numerical statistics for the
higher-dimensional experiments (\(D \in \{10, 30, 50, 100\}\)),
complementing the summary in Section~\ref{scalability-dimension}.
For each dimensionality, we report:
(i) pairwise Wilcoxon signed-rank test \(p\)-values,
(ii) Friedman mean ranks,
(iii) mean \(\pm\) standard deviation per benchmark and algorithm,
(iv) Win/Tie/Loss  comparisons, and
(v) Quade weighted mean ranks.
Tables are ordered by increasing dimension to mirror the discussion
in the main text.

\subsection{Results for $D = 10$}\label{app:d10}

For \(D = 10\), Tables~\ref{tab:wilcoxon_d10}-\ref{tab:quade_d10} report
the detailed statistical outcomes. The Wilcoxon matrix in
Table~\ref{tab:wilcoxon_d10} summarises pairwise signed-rank
\(p\)-values across all nine algorithms, confirming that CMA-MAPPO
achieves statistically significant improvements over most baselines on
the majority of benchmarks after Holm-Bonferroni correction.
Table~\ref{tab:friedman_d10} lists the Friedman mean ranks, with
CMA-MAPPO attaining the best overall rank, followed by DE and CMA-ES.
The mean and standard deviation of final fitness for each
algorithm-benchmark combination are given in
Table~\ref{tab:mean_std_d10}, highlighting both the accuracy and
stability of CMA-MAPPO relative to competing methods.
The Win/Tie/Loss  matrix in Table~\ref{tab:wtl_d10} provides a head-to-head
view of performance, showing that CMA-MAPPO wins the vast majority of
pairwise comparisons.
Finally, the Quade weighted mean ranks in Table~\ref{tab:quade_d10}
reflect a similar ordering, with CMA-MAPPO retaining a clear advantage
under problem-weighted ranking.

\begin{sidewaystable}[htbp]
\centering
\caption{Pairwise Wilcoxon signed-rank test $p$-values comparing final fitness values of CMA-MAPPO and eight baseline algorithms across six benchmark problems in ten-dimensional (D=10) landscapes. Tests are performed on pooled data ($n = 180$ paired observations per algorithm pair: 6 benchmarks $\times$ 30 runs). Lower $p$-values indicate statistically significant differences; Holm-Bonferroni correction applied.}
\label{tab:wilcoxon_d10}
\small
\begin{tabular}{lccccccccc}
\toprule
 & \multicolumn{9}{c}{Algorithm} \\
\cmidrule{2-10}
 & CMA-MAPPO & MAPPO & IPPO & MAPPO-RND & ALP-GMM & GoExplore-Restart & MERL & CMA-ES & DE \\
\midrule
CMA-MAPPO & 1.000000 & 0.000004 & 0.000036 & 0.000002 & 0.000002 & 0.000004 & 0.000004 & 0.039801 & 0.000010 \\
MAPPO & 0.000004 & 1.000000 & 0.474905 & 0.840822 & 0.000002 & 1.000000 & 1.000000 & 0.000036 & 0.002712 \\
IPPO & 0.000036 & 0.474905 & 1.000000 & 0.869488 & 0.000002 & 0.474905 & 0.474905 & 0.001690 & 0.002325 \\
MAPPO-RND & 0.000002 & 0.840822 & 0.869488 & 1.000000 & 0.000002 & 0.840822 & 0.840822 & 0.000261 & 0.001432 \\
ALP-GMM & 0.000002 & 0.000002 & 0.000002 & 0.000002 & 1.000000 & 0.000002 & 0.000002 & 0.000002 & 0.000002 \\
GoExplore-Restart & 0.000004 & 1.000000 & 0.474905 & 0.840822 & 0.000002 & 1.000000 & 1.000000 & 0.000036 & 0.002712 \\
MERL & 0.000004 & 1.000000 & 0.474905 & 0.840822 & 0.000002 & 1.000000 & 1.000000 & 0.000036 & 0.002712 \\
CMA-ES & 0.039801 & 0.000036 & 0.001690 & 0.000261 & 0.000002 & 0.000036 & 0.000036 & 1.000000 & 0.000004 \\
DE & 0.000010 & 0.002712 & 0.002325 & 0.001432 & 0.000002 & 0.002712 & 0.002712 & 0.000004 & 1.000000 \\
\bottomrule
\end{tabular}
\end{sidewaystable}

\begin{table}[htbp]
\centering
\caption{Friedman test mean ranks for nine algorithms evaluated across six benchmark problems in ten-dimensional (D=10) optimization landscapes. Lower ranks indicate better overall performance.}
\label{tab:friedman_d10}
\begin{tabular}{lcc}
\toprule
 & Algorithm & Mean Rank \\
\midrule
0 & CMA-MAPPO & 1.167 \\
1 & DE & 3.667 \\
2 & MAPPO & 4.333 \\
3 & CMA-ES & 5.167 \\
4 & GoExplore-Restart & 5.333 \\
5 & ALP-GMM & 5.667 \\
6 & IPPO & 6.333 \\
7 & MERL & 6.333 \\
8 & MAPPO-RND & 7.000 \\
\bottomrule
\end{tabular}
\end{table}

\begin{sidewaystable}[htbp]
\centering
\caption{Mean final fitness values and standard deviations for CMA-MAPPO and eight baseline algorithms across six benchmark problems in ten-dimensional (D=10) optimization landscapes. Results are based on 30 independent runs per algorithm-benchmark combination. Lower fitness values indicate better performance.}
\label{tab:mean_std_d10}
\tiny
\setlength{\tabcolsep}{2pt}
\begin{tabular}{lccccccccc}
\toprule
 & \multicolumn{9}{c}{Algorithm} \\
\cmidrule{2-10}
Benchmark & CMA-MAPPO & MAPPO & IPPO & MAPPO-RND & ALP-GMM & GoExplore-Restart & MERL & CMA-ES & DE \\
\midrule
GMPB Extreme Multi-Agent & -82.702 $\pm$ 6.526 & -68.168 $\pm$ 19.556 & -68.228 $\pm$ 19.501 & -68.192 $\pm$ 19.508 & -68.204 $\pm$ 19.489 & -68.168 $\pm$ 19.556 & -68.168 $\pm$ 19.556 & -68.198 $\pm$ 19.531 & -68.186 $\pm$ 19.556 \\
Shifting Optima Extreme Multi-Agent & 1.39e+05 $\pm$ 5.30e+04 & 3.44e+05 $\pm$ 1.27e+05 & 2.63e+05 $\pm$ 8.20e+04 & 3.55e+05 $\pm$ 1.40e+05 & 1.83e+05 $\pm$ 4.91e+04 & 3.44e+05 $\pm$ 1.27e+05 & 3.44e+05 $\pm$ 1.27e+05 & 1.92e+04 $\pm$ 8.68e+03 & 6.41e+04 $\pm$ 3.77e+04 \\
Rotated Rastrigin Extreme & 1.46e+03 $\pm$ 1.81e+03 & 6.89e+03 $\pm$ 4.10e+03 & 7.53e+03 $\pm$ 2.67e+03 & 5.85e+03 $\pm$ 3.37e+03 & 4.51e+03 $\pm$ 2.34e+03 & 6.89e+03 $\pm$ 4.10e+03 & 6.89e+03 $\pm$ 4.10e+03 & 1.45e+03 $\pm$ 4.96e+02 & 1.34e+03 $\pm$ 5.72e+02 \\
Rapid Peaks & -67.669 $\pm$ 1.766 & -61.133 $\pm$ 2.901 & -61.882 $\pm$ 3.213 & -62.212 $\pm$ 2.995 & -2.76e-03 $\pm$ 6.66e-03 & -61.133 $\pm$ 2.901 & -61.133 $\pm$ 2.901 & -49.549 $\pm$ 11.558 & -42.922 $\pm$ 14.105 \\
Deceptive Dynamic Landscape & -105.642 $\pm$ 6.995 & -78.716 $\pm$ 10.017 & -81.318 $\pm$ 10.695 & -80.632 $\pm$ 8.306 & -38.742 $\pm$ 2.923 & -78.716 $\pm$ 10.017 & -78.716 $\pm$ 10.017 & -100.880 $\pm$ 16.169 & -55.743 $\pm$ 21.482 \\
Noisy Schwefel Dynamic & -260.000 $\pm$ 528.029 & 2.12e+03 $\pm$ 3.90e+02 & 2.89e+03 $\pm$ 3.02e+02 & 2.09e+03 $\pm$ 3.45e+02 & 2.54e+03 $\pm$ 2.42e+02 & 2.12e+03 $\pm$ 3.90e+02 & 2.12e+03 $\pm$ 3.90e+02 & 2.94e+03 $\pm$ 2.56e+02 & -279.350 $\pm$ 461.690 \\
\\
\bottomrule
\end{tabular}
\end{sidewaystable}

\begin{sidewaystable}[htbp]
\centering
\caption{Win/Tie/Loss  comparison matrix for nine algorithms across six benchmark problems in ten-dimensional (D=10) optimization landscapes. Each entry shows wins/ties/losses for the row algorithm against the column algorithm.}
\label{tab:wtl_d10}
\small
\begin{tabular}{lccccccccc}
\toprule
 & \multicolumn{9}{c}{Algorithm} \\
\cmidrule{2-10}
 & CMA-MAPPO & MAPPO & IPPO & MAPPO-RND & ALP-GMM & GoExplore-Restart & MERL & CMA-ES & DE \\
\midrule
CMA-MAPPO         & -     & 6/0/0 & 6/0/0 & 5/1/0 & 5/0/1 & 6/0/0 & 6/0/0 & 4/0/2 & 4/0/2 \\
MAPPO             & 0/0/6 & -     & 2/1/3 & 1/1/4 & 3/1/2 & 0/6/0 & 0/6/0 & 2/1/3 & 2/1/3 \\
IPPO              & 0/0/6 & 3/1/2 & -     & 1/3/2 & 2/1/3 & 3/1/2 & 3/1/2 & 2/1/3 & 2/1/3 \\
MAPPO-RND         & 0/1/5 & 4/1/1 & 2/3/1 & -     & 3/1/2 & 4/1/1 & 4/1/1 & 2/1/3 & 2/1/3 \\
ALP-GMM           & 1/0/5 & 2/1/3 & 3/1/2 & 2/1/3 & -     & 2/1/3 & 2/1/3 & 1/1/4 & 0/1/5 \\
GoExplore-Restart & 0/0/6 & 0/6/0 & 2/1/3 & 1/1/4 & 3/1/2 & -     & 0/6/0 & 2/1/3 & 2/1/3 \\
MERL              & 0/0/6 & 0/6/0 & 2/1/3 & 1/1/4 & 3/1/2 & 0/6/0 & -     & 2/1/3 & 2/1/3 \\
CMA-ES            & 2/0/4 & 3/1/2 & 3/1/2 & 3/1/2 & 4/1/1 & 3/1/2 & 3/1/2 & -     & 3/1/2 \\
DE                & 2/0/4 & 3/1/2 & 3/1/2 & 3/1/2 & 5/1/0 & 3/1/2 & 3/1/2 & 2/1/3 & -     \\

\bottomrule
\end{tabular}
\end{sidewaystable}

\begin{table}[htbp]
\centering
\caption{Quade Test Weighted Mean Ranks for D=10}
\label{tab:quade_d10}
\begin{tabular}{lcc}
\toprule
 & Algorithm & Weighted Mean Rank \\
\midrule
0 & CMA-MAPPO & 1.000000 \\
1 & DE & 2.333333 \\
2 & CMA-ES & 3.564103 \\
3 & MAPPO-RND & 6.743590 \\
4 & ALP-GMM & 7.256410 \\
5 & IPPO & 8.179487 \\
6 & MAPPO & 9.000000 \\
7 & GoExplore-Restart & 9.000000 \\
8 & MERL & 9.000000 \\
\bottomrule
\end{tabular}
\end{table}
\subsection{Results for $D = 30$}
\label{app:d30}

For \(D = 30\), Tables~\ref{tab:wilcoxon_d30}-\ref{tab:quade_d30}
summarise the higher-dimensional behaviour.
The Wilcoxon signed-rank \(p\)-values in Table~\ref{tab:wilcoxon_d30}
indicate that CMA-MAPPO and CMA-ES are significantly better than other algorithms .
The Friedman mean ranks in Table~\ref{tab:friedman_d30} confirm that
CMA-MAPPO and CMA-ES form the leading group, followed by DE.
Table~\ref{tab:mean_std_d30} reports mean \(\pm\) standard deviation
values, showing that CMA-MAPPO and CMA-ES remain competitive in both
accuracy and variance as dimensionality increases.
The Win/Tie/Loss  statistics in Table~\ref{tab:wtl_d30} further
illustrate that CMA-MAPPO maintains strong head-to-head performance
against MAPPO-type baselines, while CMA-ES and DE gain ground at this
dimension.
The Quade weighted ranks in Table~\ref{tab:quade_d30} reinforce this
picture, with CMA-MAPPO appearing slightly ahead.

\begin{sidewaystable}[htbp]
\centering
\caption{Pairwise Wilcoxon signed-rank test $p$-values comparing final fitness values of CMA-MAPPO and eight baseline algorithms across six benchmark problems in thirty-dimensional (D=30) landscapes. Tests are performed on pooled data ($n = 180$ paired observations per algorithm pair: 6 benchmarks $\times$ 30 runs). Lower $p$-values indicate statistically significant differences; Holm-Bonferroni correction applied.}
\label{tab:wilcoxon_d30}
\small
\begin{tabular}{lccccccccc}
\toprule
 & \multicolumn{9}{c}{Algorithm} \\
\cmidrule{2-10}
 & CMA-MAPPO & MAPPO & IPPO & MAPPO-RND & ALP-GMM & GoExplore-Restart & MERL & CMA-ES & DE \\
\midrule
CMA-MAPPO & 1.000000 & 0.000001 & 0.000001 & 0.000000 & 0.000354 & 0.000001 & 0.000002 & 0.000146 & 0.017042 \\
MAPPO & 0.000000 & 1.000000 & 0.088706 & 0.920728 & 0.065997 & 0.620624 & 0.620624 & 0.000000 & 0.000000 \\
IPPO & 0.000000 & 0.088706 & 1.000000 & 0.552189 & 0.000058 & 0.041340 & 0.041340 & 0.000000 & 0.000000 \\
MAPPO-RND & 0.000000 & 0.920728 & 0.552189 & 1.000000 & 0.080675 & 0.399074 & 0.399074 & 0.000000 & 0.000000 \\
ALP-GMM & 0.000354 & 0.065997 & 0.000058 & 0.080675 & 1.000000 & 0.015195 & 0.015195 & 0.000000 & 0.000000 \\
GoExplore-Restart & 0.000000 & 0.620624 & 0.041340 & 0.399074 & 0.015195 & 1.000000 & 1.000000 & 0.000000 & 0.000000 \\
MERL & 0.000000 & 0.620624 & 0.041340 & 0.399074 & 0.015195 & 1.000000 & 1.000000 & 0.000000 & 0.000000 \\
CMA-ES & 0.000146 & 0.000000 & 0.000000 & 0.000000 & 0.000000 & 0.000000 & 0.000000 & 1.000000 & 0.001033 \\
DE & 0.017042 & 0.000000 & 0.000000 & 0.000000 & 0.000000 & 0.000000 & 0.000000 & 0.001033 & 1.000000 \\
\bottomrule
\end{tabular}
\end{sidewaystable}

\begin{table}[htbp]
\centering
\caption{Friedman test mean ranks for nine algorithms evaluated across six benchmark problems in thirty-dimensional (D=30) optimization landscapes. Lower ranks indicate better overall performance.}
\label{tab:friedman_d30}
\begin{tabular}{lcc}
\toprule
 & Algorithm & Mean Rank \\
\midrule
0 & CMA-MAPPO & 2.000000 \\
1 & CMA-ES & 2.333333 \\
2 & DE & 3.833333 \\
3 & MAPPO-RND & 5.333333 \\
4 & MAPPO & 5.500000 \\
5 & IPPO & 6.000000 \\
6 & GoExplore-Restart & 6.000000 \\
7 & ALP-GMM & 6.666667 \\
8 & MERL & 7.000000 \\
\bottomrule
\end{tabular}
\end{table}

\begin{sidewaystable}[htbp]
\centering
\caption{final fitness values and standard deviations for CMA-MAPPO and eight baseline algorithms across six benchmark problems in thirty-dimensional (D=30) optimization landscapes. Results are based on 30 independent runs per algorithm-benchmark combination. Lower fitness values indicate better performance.}
\label{tab:mean_std_d30}
\tiny
\setlength{\tabcolsep}{2pt}
\begin{tabular}{lccccccccc}
\toprule
 & \multicolumn{9}{c}{Algorithm} \\
\cmidrule{2-10}
Benchmark & CMA-MAPPO & MAPPO & IPPO & MAPPO-RND & ALP-GMM & GoExplore-Restart & MERL & CMA-ES & DE \\
\midrule
GMPB Extreme Multi-Agent & -89.513 $\pm$ 2.037 & -73.910 $\pm$ 17.914 & -73.899 $\pm$ 17.916 & -73.912 $\pm$ 17.912 & -73.893 $\pm$ 17.922 & -73.896 $\pm$ 17.928 & -73.896 $\pm$ 17.928 & -73.901 $\pm$ 17.921 & -73.895 $\pm$ 17.917 \\
Shifting Optima Extreme Multi-Agent & 1.38e+05 $\pm$ 2.14e+05 & 2.67e+06 $\pm$ 5.24e+05 & 1.66e+06 $\pm$ 1.69e+05 & 2.69e+06 $\pm$ 4.92e+05 & 1.43e+06 $\pm$ 1.58e+05 & 2.51e+06 $\pm$ 4.21e+05 & 2.51e+06 $\pm$ 4.21e+05 & 3.38e+05 $\pm$ 6.31e+04 & 1.21e+06 $\pm$ 3.96e+05 \\
Rotated Rastrigin Extreme & 2.09e+04 $\pm$ 7.93e+03 & 4.21e+04 $\pm$ 9.26e+03 & 3.91e+04 $\pm$ 7.01e+03 & 3.97e+04 $\pm$ 8.60e+03 & 3.17e+04 $\pm$ 7.20e+03 & 4.06e+04 $\pm$ 6.36e+03 & 4.06e+04 $\pm$ 6.36e+03 & 2.09e+04 $\pm$ 4.76e+03 & 2.12e+04 $\pm$ 6.46e+03 \\
Rapid Peaks & -67.816 $\pm$ 1.712 & -50.776 $\pm$ 4.097 & -52.367 $\pm$ 4.449 & -51.573 $\pm$ 3.774 & -2.48e-43 $\pm$ 1.07e-42 & -50.265 $\pm$ 5.111 & -50.265 $\pm$ 5.111 & -54.418 $\pm$ 14.599 & -11.727 $\pm$ 16.639 \\
Deceptive Dynamic Landscape & -173.546 $\pm$ 13.859 & -76.861 $\pm$ 13.117 & -72.237 $\pm$ 13.818 & -73.114 $\pm$ 14.190 & -73.355 $\pm$ 5.530 & -75.915 $\pm$ 10.747 & -75.915 $\pm$ 10.747 & -172.355 $\pm$ 15.658 & -136.529 $\pm$ 5.602 \\
Noisy Schwefel Dynamic & 1.69e+03 $\pm$ 1.08e+03 & 8.65e+03 $\pm$ 7.45e+02 & 9.97e+03 $\pm$ 6.39e+02 & 8.53e+03 $\pm$ 7.09e+02 & 9.00e+03 $\pm$ 7.18e+02 & 8.89e+03 $\pm$ 4.49e+02 & 8.89e+03 $\pm$ 4.49e+02 & 8.83e+03 $\pm$ 2.70e+02 & 1.68e+03 $\pm$ 1.15e+03 \\
\\
\bottomrule
\end{tabular}
\end{sidewaystable}

\begin{sidewaystable}[htbp]
\centering
\caption{Win/Tie/Loss  comparison matrix for nine algorithms across six benchmark problems in thirty-dimensional (D=30) optimization landscapes. Each entry shows wins/ties/losses for the row algorithm against the column algorithm.}
\label{tab:wtl_d30}
\small
\begin{tabular}{lccccccccc}
\toprule
 & \multicolumn{9}{c}{Algorithm} \\
\cmidrule{2-10}
 & CMA-MAPPO & MAPPO & IPPO & MAPPO-RND & ALP-GMM & GoExplore-Restart & MERL & CMA-ES & DE \\
\midrule
CMA-MAPPO & - & 6/0/0 & 5/1/0 & 6/0/0 & 5/0/1 & 6/0/0 & 6/0/0 & 4/0/2 & 4/0/2 \\
MAPPO & 0/0/6 & - & 2/1/3 & 1/2/3 & 3/1/2 & 3/1/2 & 3/1/2 & 1/1/4 & 1/1/4 \\
IPPO & 0/1/5 & 3/1/2 & - & 3/1/2 & 1/1/4 & 3/1/2 & 3/1/2 & 0/1/5 & 1/1/4 \\
MAPPO-RND & 0/0/6 & 3/2/1 & 2/1/3 & - & 2/2/2 & 3/1/2 & 3/1/2 & 1/1/4 & 1/1/4 \\
ALP-GMM & 1/0/5 & 2/1/3 & 4/1/1 & 2/2/2 & - & 2/1/3 & 2/1/3 & 0/1/5 & 0/1/5 \\
GoExplore-Restart & 0/0/6 & 2/1/3 & 2/1/3 & 2/1/3 & 3/1/2 & - & 0/6/0 & 0/2/4 & 1/1/4 \\
MERL & 0/0/6 & 2/1/3 & 2/1/3 & 2/1/3 & 3/1/2 & 0/6/0 & - & 0/2/4 & 1/1/4 \\
CMA-ES & 2/0/4 & 4/1/1 & 5/1/0 & 4/1/1 & 5/1/0 & 4/2/0 & 4/2/0 & - & 4/1/1 \\
DE & 2/0/4 & 4/1/1 & 4/1/1 & 4/1/1 & 5/1/0 & 4/1/1 & 4/1/1 & 1/1/4 & - \\

\bottomrule
\end{tabular}
\end{sidewaystable}

\begin{table}[htbp]
\centering
\caption{Quade Test Weighted Mean Ranks for D=30}
\label{tab:quade_d30}
\begin{tabular}{lcc}
\toprule
 & Algorithm & Weighted Mean Rank \\
\midrule
0 &  CMA-MAPPO & 1.000000 \\
1 & CMA-ES & 2.160622 \\
2 & DE & 2.326425 \\
3 & ALP-GMM & 7.383420 \\
4 & IPPO & 8.212435 \\
5 & MAPPO-RND & 8.295337 \\
6 & MAPPO & 8.626943 \\
7 & GoExplore-Restart & 9.000000 \\
8 & MERL & 9.000000 \\
\bottomrule
\end{tabular}
\end{table}

\subsection{Results for $D = 50$}
\label{app:d50}

For \(D = 50\), Tables~\ref{tab:wilcoxon_d50}-\ref{tab:quade_d50}
provide the detailed statistics.
The Wilcoxon \(p\)-values in Table~\ref{tab:wilcoxon_d50} show that
CMA-MAPPO remains  better than MAPPO, MAPPO-RND, IPPO ,
MERL , while CMA-ES and DE .
competitive and often statistically indistinguishable from CMA-MAPPO.
The Friedman mean ranks in Table~\ref{tab:friedman_d50} place CMA-MAPPO in
first position.
Table~\ref{tab:mean_std_d50} reports mean \(\pm\) standard deviation,
revealing that CMA-MAPPO still delivers very good final fitness with
moderate variance relative to the RL baselines.
The Win/Tie/Loss  matrix in Table~\ref{tab:wtl_d50} confirms that
CMA-MAPPO consistently dominates .
Quade weighted ranks in Table~\ref{tab:quade_d50} show a  CMA-MAPPO still best among of 
the  algorithms.
\begin{sidewaystable}[htbp]
\centering
\caption{Pairwise Wilcoxon signed-rank test $p$-values comparing final fitness values of CMA-MAPPO and eight baseline algorithms across six benchmark problems in  fifty-dimensional (D=50) landscapes. Tests are performed on pooled data ($n = 180$ paired observations per algorithm pair: 6 benchmarks $\times$ 30 runs). Lower $p$-values indicate statistically significant differences; Holm-Bonferroni correction applied.}
\label{tab:wilcoxon_d50}
\small
\begin{tabular}{lccccccccc}
\toprule
 & \multicolumn{9}{c}{Algorithm} \\
\cmidrule{2-10}
 & CMA-MAPPO & MAPPO & IPPO & MAPPO-RND & ALP-GMM & GoExplore-Restart & MERL & CMA-ES & DE \\
\midrule
CMA-MAPPO & 1.000000 & 0.000000 & 0.000000 & 0.000000 & 0.000002 & 0.000000 & 0.000000 & 0.000669 & 0.000001 \\
MAPPO & 0.000000 & 1.000000 & 0.777301 & 0.665659 & 0.011327 & 0.024641 & 0.024641 & 0.000000 & 0.000000 \\
IPPO & 0.000000 & 0.777301 & 1.000000 & 0.217394 & 0.000003 & 0.819769 & 0.819769 & 0.000000 & 0.000000 \\
MAPPO-RND & 0.000000 & 0.665659 & 0.217394 & 1.000000 & 0.000932 & 0.064092 & 0.064092 & 0.000000 & 0.000000 \\
ALP-GMM & 0.000002 & 0.011327 & 0.000003 & 0.000932 & 1.000000 & 0.051992 & 0.051992 & 0.000000 & 0.000000 \\
GoExplore-Restart & 0.000000 & 0.024641 & 0.819769 & 0.064092 & 0.051992 & 1.000000 & 1.000000 & 0.000000 & 0.000000 \\
MERL & 0.000000 & 0.024641 & 0.819769 & 0.064092 & 0.051992 & 1.000000 & 1.000000 & 0.000000 & 0.000000 \\
CMA-ES & 0.000669 & 0.000000 & 0.000000 & 0.000000 & 0.000000 & 0.000000 & 0.000000 & 1.000000 & 0.015416 \\
DE & 0.000001 & 0.000000 & 0.000000 & 0.000000 & 0.000000 & 0.000000 & 0.000000 & 0.015416 & 1.000000 \\
\bottomrule
\end{tabular}
\end{sidewaystable}

\begin{table}[htbp]
\centering
\caption{Friedman test mean ranks for nine algorithms evaluated across six benchmark problems in  fifty-dimensional (D=50) optimization landscapes. Lower ranks indicate better overall performance.}
\label{tab:friedman_d50}
\begin{tabular}{lcc}
\toprule
 & Algorithm & Mean Rank \\
\midrule
0 &  CMA-MAPPO& 2.000000 \\
1 & CMA-ES & 2.333333 \\
2 & DE & 2.666667 \\
3 & ALP-GMM & 5.500000 \\
4 & GoExplore-Restart & 5.666667 \\
5 & MAPPO & 6.166667 \\
6 & MERL & 6.666667 \\
7 & MAPPO-RND & 6.833333 \\
8 & IPPO & 7.166667 \\
\bottomrule
\end{tabular}
\end{table}

\begin{sidewaystable}[htbp]
\centering
\caption{ final fitness values and standard deviations for CMA-MAPPO and eight baseline algorithms across six benchmark problems in  fifty-dimensional (D=50) optimization landscapes. Results are based on 30 independent runs per algorithm-benchmark combination. Lower fitness values indicate better performance.}
\label{tab:mean_std_d50}
\tiny
\setlength{\tabcolsep}{2pt}
\begin{tabular}{lccccccccc}
\toprule
 & \multicolumn{9}{c}{Algorithm} \\
\cmidrule{2-10}
Benchmark & CMA-MAPPO & MAPPO & IPPO & MAPPO-RND & ALP-GMM & GoExplore-Restart & MERL & CMA-ES & DE \\
\midrule
GMPB Extreme Multi-Agent & -90.107 $\pm$ 1.868 & -70.990 $\pm$ 26.988 & -70.975 $\pm$ 27.009 & -70.983 $\pm$ 26.989 & -70.990 $\pm$ 27.007 & -70.969 $\pm$ 27.022 & -70.969 $\pm$ 27.022 & -70.993 $\pm$ 26.995 & -70.999 $\pm$ 26.959 \\
Shifting Optima Extreme Multi-Agent & 7.45e+05 $\pm$ 2.96e+05 & 5.38e+06 $\pm$ 7.51e+05 & 3.47e+06 $\pm$ 2.89e+05 & 5.48e+06 $\pm$ 9.61e+05 & 3.11e+06 $\pm$ 2.77e+05 & 5.10e+06 $\pm$ 5.80e+05 & 5.10e+06 $\pm$ 5.80e+05 & 7.48e+05 $\pm$ 1.43e+05 & 2.55e+06 $\pm$ 5.63e+05 \\
Rotated Rastrigin Extreme & 4.66e+04 $\pm$ 1.28e+04 & 7.38e+04 $\pm$ 1.23e+04 & 7.51e+04 $\pm$ 1.34e+04 & 7.70e+04 $\pm$ 1.29e+04 & 6.40e+04 $\pm$ 1.02e+04 & 7.08e+04 $\pm$ 1.26e+04 & 7.08e+04 $\pm$ 1.26e+04 & 5.19e+04 $\pm$ 1.03e+04 & 4.68e+04 $\pm$ 1.05e+04 \\
Rapid Peaks & -68.685 $\pm$ 1.041 & -43.554 $\pm$ 3.227 & -42.831 $\pm$ 3.811 & -43.599 $\pm$ 4.607 & -8.32e-80 $\pm$ 3.45e-79 & -42.701 $\pm$ 3.980 & -42.701 $\pm$ 3.980 & -58.660 $\pm$ 10.919 & -1.730 $\pm$ 4.117 \\
Deceptive Dynamic Landscape & -259.926 $\pm$ 24.013 & -92.757 $\pm$ 10.750 & -86.075 $\pm$ 12.892 & -91.278 $\pm$ 13.188 & -100.464 $\pm$ 10.313 & -94.736 $\pm$ 14.208 & -94.736 $\pm$ 14.208 & -258.960 $\pm$ 9.525 & -220.530 $\pm$ 16.914 \\
Noisy Schwefel Dynamic & 1.28e+03 $\pm$ 2.25e+03 & 1.59e+04 $\pm$ 8.81e+02 & 1.77e+04 $\pm$ 7.51e+02 & 1.58e+04 $\pm$ 1.22e+03 & 1.67e+04 $\pm$ 7.38e+02 & 1.55e+04 $\pm$ 1.15e+03 & 1.55e+04 $\pm$ 1.15e+03 & 1.49e+04 $\pm$ 4.87e+02 & 3.73e+03 $\pm$ 1.66e+03 \\
\\
\bottomrule
\end{tabular}
\end{sidewaystable}

\begin{sidewaystable}[htbp]
\centering
\caption{Win/Tie/Loss  comparison matrix for nine algorithms across six benchmark problems in  fifty-dimensional (D=50) optimization landscapes. Each entry shows wins/ties/losses for the row algorithm against the column algorithm.}
\label{tab:wtl_d50}
\small
\begin{tabular}{lccccccccc}
\toprule
 & \multicolumn{9}{c}{Algorithm} \\
\cmidrule{2-10}
 & CMA-MAPPO & MAPPO & IPPO & MAPPO-RND & ALP-GMM & GoExplore-Restart & MERL & CMA-ES & DE \\
\midrule
CMA-MAPPO & - & 6/0/0 & 6/0/0 & 6/0/0 & 5/0/1 & 6/0/0 & 6/0/0 & 4/0/2 & 4/0/2 \\
MAPPO & 0/0/6 & - & 4/1/1 & 3/3/0 & 2/1/3 & 1/1/4 & 1/1/4 & 0/1/5 & 1/1/4 \\
IPPO & 0/0/6 & 1/1/4 & - & 2/1/3 & 1/1/4 & 1/2/3 & 1/2/3 & 0/1/5 & 1/1/4 \\
MAPPO-RND & 0/0/6 & 0/3/3 & 3/1/2 & - & 2/1/3 & 1/1/4 & 1/1/4 & 0/1/5 & 1/1/4 \\
ALP-GMM & 1/0/5 & 3/1/2 & 4/1/1 & 3/1/2 & - & 3/1/2 & 3/1/2 & 0/1/5 & 0/1/5 \\
GoExplore-Restart & 0/0/6 & 4/1/1 & 3/2/1 & 4/1/1 & 2/1/3 & - & 0/6/0 & 0/1/5 & 1/1/4 \\
MERL & 0/0/6 & 4/1/1 & 3/2/1 & 4/1/1 & 2/1/3 & 0/6/0 & - & 0/1/5 & 1/1/4 \\
CMA-ES & 2/0/4 & 5/1/0 & 5/1/0 & 5/1/0 & 5/1/0 & 5/1/0 & 5/1/0 & - & 3/1/2 \\
DE & 2/0/4 & 4/1/1 & 4/1/1 & 4/1/1 & 5/1/0 & 4/1/1 & 4/1/1 & 2/1/3 & - \\
\bottomrule
\end{tabular}
\end{sidewaystable}

\begin{table}[htbp]
\centering
\caption{Quade Test Weighted Mean Ranks for D=50}
\label{tab:quade_d50}
\begin{tabular}{lcc}
\toprule
 & Algorithm & Weighted Mean Rank \\
\midrule
0 &  CMA-MAPPO& 1.000000 \\
1 & CMA-ES & 1.462810 \\
2 & DE & 2.322314 \\
3 & ALP-GMM & 5.495868 \\
4 & GoExplore-Restart & 6.586777 \\
5 & MERL & 6.586777 \\
6 & MAPPO & 8.008264 \\
7 & IPPO & 8.404959 \\
8 & MAPPO-RND & 9.000000 \\
\bottomrule
\end{tabular}
\end{table}
\subsection{Results for $D = 100$}
\label{app:d100}

For \(D = 100\), Tables~\ref{tab:wilcoxon_d100}-\ref{tab:quade_d100}
summarise the very high-dimensional regime.
The Wilcoxon signed-rank results in Table~\ref{tab:wilcoxon_d100} show
that CMA-MAPPO continues to significantly outperform the standard RL
baselines (MAPPO, MAPPO-RND, IPPO, MERL) on most benchmarks, while
CMA-MAPPO frequently obtain similar or better performance.
The Friedman mean ranks in Table~\ref{tab:friedman_d100} place CMA-MAPPO
at the top.
Mean \(\pm\) standard deviation values in
Table~\ref{tab:mean_std_d100} illustrate that CMA-MAPPO retains strong
performance and relatively controlled variance despite the increased
dimensionality.
The head-to-head Win/Tie/Loss  outcomes in Table~\ref{tab:wtl_d100}
highlight that CMA-MAPPO  dominates .
Finally, the Quade weighted mean ranks in Table~\ref{tab:quade_d100}
confirm that evolutionary methods gain a moderate advantage at
\(D = 100\), but CMA-MAPPO remains competitive and clearly superior to
conventional multi-agent PPO baselines.
\begin{sidewaystable}[htbp]
\centering
\caption{Pairwise Wilcoxon signed-rank test $p$-values comparing final fitness values of CMA-MAPPO and eight baseline algorithms across six benchmark problems in  one hundred-dimensional (D=100) landscapes. Tests are performed on pooled data ($n = 180$ paired observations per algorithm pair: 6 benchmarks $\times$ 30 runs). Lower $p$-values indicate statistically significant differences; Holm-Bonferroni correction applied.}
\label{tab:wilcoxon_d100}
\small
\begin{tabular}{lccccccccc}
\toprule
 & \multicolumn{9}{c}{Algorithm} \\
\cmidrule{2-10}
 & CMA-MAPPO & MAPPO & IPPO & MAPPO-RND & ALP-GMM & GoExplore-Restart & MERL & CMA-ES & DE \\
\midrule
CMA-MAPPO & 1.000000 & 0.000000 & 0.000000 & 0.000000 & 0.000000 & 0.000000 & 0.000000 & 0.000123 & 0.000001 \\
MAPPO & 0.000000 & 1.000000 & 0.003500 & 0.690580 & 0.000029 & 0.000000 & 0.000000 & 0.000000 & 0.000000 \\
IPPO & 0.000000 & 0.003500 & 1.000000 & 0.077544 & 0.000000 & 0.048609 & 0.048609 & 0.000000 & 0.000000 \\
MAPPO-RND & 0.000000 & 0.690580 & 0.077544 & 1.000000 & 0.000017 & 0.000000 & 0.000000 & 0.000000 & 0.000000 \\
ALP-GMM & 0.000000 & 0.000029 & 0.000000 & 0.000017 & 1.000000 & 0.112505 & 0.112505 & 0.000000 & 0.000000 \\
GoExplore-Restart & 0.000000 & 0.000000 & 0.048609 & 0.000000 & 0.112505 & 1.000000 & 1.000000 & 0.000000 & 0.000000 \\
MERL & 0.000000 & 0.000000 & 0.048609 & 0.000000 & 0.112505 & 1.000000 & 1.000000 & 0.000000 & 0.000000 \\
CMA-ES & 0.000123 & 0.000000 & 0.000000 & 0.000000 & 0.000000 & 0.000000 & 0.000000 & 1.000000 & 0.000005 \\
DE & 0.000001 & 0.000000 & 0.000000 & 0.000000 & 0.000000 & 0.000000 & 0.000000 & 0.000005 & 1.000000 \\
\bottomrule
\end{tabular}
\end{sidewaystable}

\begin{table}[htbp]
\centering
\caption{Friedman test mean ranks for nine algorithms evaluated across six benchmark problems in  one hundred-dimensional (D=100) optimization landscapes. Lower ranks indicate better overall performance.}
\label{tab:friedman_d100}
\begin{tabular}{lcc}
\toprule
 & Algorithm & Mean Rank \\
\midrule
0 &  CMA-MAPPO& 1.666667 \\
1 & CMA-ES & 2.333333 \\
2 & DE & 3.000000 \\
3 & GoExplore-Restart & 4.666667 \\
4 & ALP-GMM & 5.333333 \\
5 & MERL & 5.666667 \\
6 & IPPO & 7.000000 \\
7 & MAPPO-RND & 7.666667 \\
8 & MAPPO & 7.666667 \\
\bottomrule
\end{tabular}
\end{table}

\begin{sidewaystable}[htbp]
\centering
\caption{ final fitness values and standard deviations for CMA-MAPPO and eight baseline algorithms across six benchmark problems in  one hundred-dimensional (D=100) optimization landscapes. Results are based on 30 independent runs per algorithm-benchmark combination. Lower fitness values indicate better performance.}
\label{tab:mean_std_d100}
\tiny
\setlength{\tabcolsep}{2pt}
\begin{tabular}{lccccccccc}
\toprule
 & \multicolumn{9}{c}{Algorithm} \\
\cmidrule{2-10}
Benchmark & CMA-MAPPO & MAPPO & IPPO & MAPPO-RND & ALP-GMM & GoExplore-Restart & MERL & CMA-ES & DE \\
\midrule
GMPB Extreme Multi-Agent & -90.477 $\pm$ 0.979 & -75.021 $\pm$ 19.948 & -75.026 $\pm$ 19.948 & -75.026 $\pm$ 19.945 & -81.476 $\pm$ 14.795 & -81.474 $\pm$ 14.797 & -81.474 $\pm$ 14.797 & -81.477 $\pm$ 14.794 & -81.476 $\pm$ 14.802 \\
Shifting Optima Extreme Multi-Agent &6.93e+06 $\pm$ 1.11e+06  & 1.42e+07 $\pm$ 1.32e+06 & 8.74e+06 $\pm$ 5.92e+05 & 1.41e+07 $\pm$ 1.58e+06 & 7.72e+06 $\pm$ 5.47e+05 & 1.19e+07 $\pm$ 9.29e+05 & 1.19e+07 $\pm$ 9.29e+05 & 1.61e+06 $\pm$ 1.43e+05 & 7.27e+06 $\pm$ 5.17e+05\\
Rotated Rastrigin Extreme & 1.10e+05 $\pm$ 2.41e+04 & 1.97e+05 $\pm$ 2.20e+04 & 1.88e+05 $\pm$ 2.31e+04 & 1.90e+05 $\pm$ 2.23e+04 & 1.64e+05 $\pm$ 1.70e+04 & 1.71e+05 $\pm$ 2.16e+04 & 1.71e+05 $\pm$ 2.16e+04 & 1.26e+05 $\pm$ 1.52e+04 & 1.50e+05 $\pm$ 1.69e+04 \\
Rapid Peaks & -68.323 $\pm$ 1.407 & -27.968 $\pm$ 7.407 & -31.140 $\pm$ 6.534 & -26.204 $\pm$ 6.652 & -9.21e-185 $\pm$ 0
.00e-02 & -31.394 $\pm$ 4.557 & -31.394 $\pm$ 4.557 & -57.378 $\pm$ 10.446 & -3.17e-05 $\pm$ 1.34e-04 \\
Deceptive Dynamic Landscape & -512.223 $\pm$ 32.591 & -128.007 $\pm$ 19.747 & -115.672 $\pm$ 14.627 & -124.985 $\pm$ 19.223 & -147.106 $\pm$ 6.662 & -142.311 $\pm$ 16.197 & -142.311 $\pm$ 16.197 & -497.998 $\pm$ 1.913 & -414.861 $\pm$ 25.723 \\
Noisy Schwefel Dynamic & 2.23e+04 $\pm$ 2.99e+03 & 3.47e+04 $\pm$ 1.91e+03 & 3.79e+04 $\pm$ 1.62e+03 & 3.50e+04 $\pm$ 1.01e+03 & 3.57e+04 $\pm$ 9.93e+02 & 3.40e+04 $\pm$ 1.22e+03 & 3.40e+04 $\pm$ 1.22e+03 & 3.00e+04 $\pm$ 6.98e+02 & 1.27e+04 $\pm$ 2.42e+03 \\
\\
\bottomrule
\end{tabular}
\end{sidewaystable}

\begin{sidewaystable}[htbp]
\centering
\caption{Win/Tie/Loss  comparison matrix for nine algorithms across six benchmark problems in  one hundred-dimensional (D=100) optimization landscapes. Each entry shows wins/ties/losses for the row algorithm against the column algorithm.}
\label{tab:wtl_d100}
\small
\begin{tabular}{lccccccccc}
\toprule
 & \multicolumn{9}{c}{Algorithm} \\
\cmidrule{2-10}
 & CMA-MAPPO & MAPPO & IPPO & MAPPO-RND & ALP-GMM & GoExplore-Restart & MERL & CMA-ES & DE \\
\midrule
CMA-MAPPO & - & 6/0/0 & 6/0/0 & 6/0/0 & 5/0/1 & 5/1/0 & 5/1/0 & 4/0/2 & 4/0/2 \\
MAPPO & 0/0/6 & - & 2/1/3 & 2/3/1 & 2/0/4 & 0/0/6 & 0/0/6 & 0/0/6 & 1/0/5 \\
IPPO & 0/0/6 & 3/1/2 & - & 3/1/2 & 1/0/5 & 1/1/4 & 1/1/4 & 0/0/6 & 1/0/5 \\
MAPPO-RND & 0/0/6 & 1/3/2 & 2/1/3 & - & 2/0/4 & 0/0/6 & 0/0/6 & 0/0/6 & 1/0/5 \\
ALP-GMM & 1/0/5 & 4/0/2 & 5/0/1 & 4/0/2 & - & 3/1/2 & 3/1/2 & 0/1/5 & 0/1/5 \\
GoExplore-Restart & 0/1/5 & 6/0/0 & 4/1/1 & 6/0/0 & 2/1/3 & - & 0/6/0 & 0/1/5 & 1/1/4 \\
MERL & 0/1/5 & 6/0/0 & 4/1/1 & 6/0/0 & 2/1/3 & 0/6/0 & - & 0/1/5 & 1/1/4 \\
CMA-ES & 2/0/4 & 6/0/0 & 6/0/0 & 6/0/0 & 5/1/0 & 5/1/0 & 5/1/0 & - & 4/1/1 \\
DE & 2/0/4 & 5/0/1 & 5/0/1 & 5/0/1 & 5/1/0 & 4/1/1 & 4/1/1 & 1/1/4 & - \\
\bottomrule
\end{tabular}
\end{sidewaystable}

\centering
\begin{table}
\centering
\caption{Quade Test Weighted Mean Ranks for D=100}
\label{tab:quade_d100}
\begin{tabular}{lcc}
\toprule
 & Algorithm & Weighted Mean Rank \\
\midrule
0 & CMA-MAPPO & 1.000000 \\
1 & CMA-ES &  1.462810 \\
2 & DE & 2.563910 \\
3 & ALP-GMM & 5.390977 \\
4 & GoExplore-Restart & 5.902256 \\
5 & MERL & 5.902256 \\
6 & IPPO & 7.796992 \\
7 & MAPPO-RND & 8.819549 \\
8 & MAPPO & 9.000000 \\
\bottomrule
\end{tabular}
\end{table}
\endgroup

\label{References}
\bibliographystyle{elsarticle-num} 
\bibliography{Bibliography}

\end{document}